\documentclass[10pt,twocolumn]{article}
\ifdefined\XeTeXversion\else\pdfoutput=1\fi

\newif\ifanonymous
\anonymousfalse

\usepackage[letterpaper,top=1.0in,bottom=1.0in,left=0.875in,right=0.875in,columnsep=0.25in,headheight=14pt,headsep=16pt,footskip=26pt]{geometry}
\usepackage[T1]{fontenc}
\usepackage{iftex}
\ifPDFTeX\usepackage[utf8]{inputenc}\fi
\usepackage{mathptmx}
\usepackage{microtype}
\usepackage{amsmath,amssymb,amsthm}
\usepackage{booktabs}
\usepackage{multirow}
\usepackage{array}
\usepackage{graphicx}
\usepackage[table]{xcolor}
\usepackage{titlesec}
\usepackage{caption}
\usepackage{placeins}
\usepackage{enumitem}
\setlist{itemsep=2.0pt,parsep=0pt,topsep=3.0pt,leftmargin=1.25em}
\usepackage{algorithm}
\usepackage{algpseudocode}
\algrenewcommand\algorithmicrequire{\textbf{Input:}}
\algrenewcommand\algorithmicensure{\textbf{Output:}}
\usepackage{hyperref}
\usepackage[authoryear,round]{natbib}

\makeatletter
\def\ps@icml{%
  \def\@oddhead{\vbox{\hbox to \textwidth{\hfil{\small\bfseries The Precision Trap in Continual Low-Precision Adaptation}\hfil}\vskip 3pt\hrule height 0.5pt}}%
  \let\@evenhead\@oddhead
  \def\@oddfoot{\hfil{\small\thepage}\hfil}%
  \let\@evenfoot\@oddfoot
}
\makeatother
\AtBeginDocument{%
  \setlength{\abovedisplayskip}{7.5pt plus 2pt minus 1.5pt}%
  \setlength{\belowdisplayskip}{7.5pt plus 2pt minus 1.5pt}%
  \setlength{\abovedisplayshortskip}{4.5pt plus 1.5pt minus 1pt}%
  \setlength{\belowdisplayshortskip}{5.5pt plus 1.5pt minus 1pt}%
}

\definecolor{icmlblue}{HTML}{0F4C81}
\definecolor{icmlslate}{HTML}{334155}
\definecolor{unfoldtint}{HTML}{ECFDF5}
\definecolor{headergray}{HTML}{F1F5F9}

\hypersetup{
  colorlinks=true,
  linkcolor=icmlblue,
  citecolor=icmlblue,
  urlcolor=icmlblue,
  hypertexnames=false
}

\titleformat{\section}{\large\bfseries}{\thesection.}{0.5em}{}
\titleformat{\subsection}{\normalsize\bfseries}{\thesubsection.}{0.5em}{}
\titlespacing*{\section}{0pt}{7.5pt plus 1.5pt minus 1pt}{1.5pt plus 0.5pt}
\titlespacing*{\subsection}{0pt}{6.0pt plus 1pt minus 0.5pt}{1.5pt plus 0.5pt}
\titlespacing*{\paragraph}{0pt}{0pt}{0.5em}
\newtheoremstyle{icmlthm}{6pt}{6pt}{\itshape}{}{\bfseries}{.}{.5em}{}
\newtheoremstyle{icmlrem}{5.5pt}{5.5pt}{\normalfont}{}{\bfseries}{.}{.5em}{}
\theoremstyle{icmlthm}
\newtheorem{theorem}{Theorem}
\newtheorem{proposition}[theorem]{Proposition}

\theoremstyle{icmlrem}
\newtheorem{remark}{Remark}
\newtheorem{example}{Example}

\newcommand{\R}{\mathbb{R}}
\newcommand{\E}{\mathbb{E}}
\newcommand{\KL}{D_{\mathrm{KL}}}
\newcommand{\ulp}{\mathrm{ULP}}

\begin{document}

% Title block.
\twocolumn[{%
\begin{center}
\setlength{\parskip}{0pt}
\rule{\linewidth}{1.6pt}\par\vspace{0.42em}
{\Large\bfseries The Precision Trap in Continual Low-Precision Adaptation}\par\vspace{0.42em}
\rule{\linewidth}{0.6pt}\par\vspace{0.48em}
\ifanonymous
  {\normalsize\bfseries Anonymous Authors}\par\vspace{0.18em}
  {\small Anonymous Institution \quad\textbar\quad Anonymous Preprint}\par\vspace{0.18em}
  {\small\color{icmlslate} Code, Lean~4 proofs, and raw data: Anonymous companion archive}
\else
  {\normalsize\bfseries Igor Svoboda}\par\vspace{0.18em}
  {\small Igor Sikorsky Kyiv Polytechnic Institute (KPI) \quad\textbar\quad ORCID: \texttt{0009-0001-1709-2904}}\par\vspace{0.18em}
  {\small\color{icmlslate} Code, Lean~4 proofs, and raw data: \url{https://github.com/i-svoboda/precision-trap} \quad\textbar\quad Preprint (December 2026)}
\fi
\end{center}
\vspace{0.55em}
}]
\thispagestyle{plain}

% Abstract and main text.
\begin{center}{\large\bfseries Abstract}\end{center}
\noindent\ignorespaces
Orthogonal continual learning protects prior tasks by keeping new weight updates orthogonal to a protected activation subspace.
That guarantee holds before rounding, yet breaks on deployed hardware: on production bf16 and FP8 grids, typical continual updates are tens to hundreds of times smaller than one unit in the last place (ULP).
Folding sub-ULP updates onto the base weight grid forces a two-sided precision trap: we prove this tradeoff for coarse rounding rules and confirm it across 858 linear layers from four open-weight language models and on AdamW LoRA updates.
Nearest rounding zeroes updates with magnitude below half a grid step at a rate set by a parameter-free curve, whereas unbiased stochastic rounding (SR) preserves the expected update only by jumping to adjacent grid points and injecting variance into the protected subspace.
Block-correlated rounding across independent full-rank blocks still leaks error into the protected subspace whenever the block width is at most the subspace rank.
Evaluating with fp32 activations removes bf16 activation noise: over 100 synthetic steps, FP8 master exports inflate output Kullback--Leibler (KL) divergence to $9.7\text{--}12.4\times$ the unfolded fp32 baseline under SR and up to $15.7\times$ under error feedback or dithering.
To escape base-grid folding, we freeze quantized base weights, keep updates in an unfolded fp32 bank of fixed rank, and consolidate tasks via low-rank QR singular value decomposition (QR-SVD).
At rank 16, this bank holds protected-subspace leakage near $10^{-15}$, adds ${\sim}1.2\%$ serving memory over adapted bf16 linear weights, and preserves continual plasticity\ifanonymous.\else~(\url{https://github.com/i-svoboda/precision-trap}).\fi

% ============================================================================
% 1. INTRODUCTION
% ============================================================================
\section{Introduction}
\label{sec:intro}

Orthogonal continual learning adapts large language models (LLMs) to new tasks while protecting prior behavior.
Without rounding, constraining an update to satisfy $\Delta W U_0 = 0$ for an orthonormal basis $U_0$ of the protected subspace leaves layer outputs unchanged across $\mathrm{span}(U_0)$.

Quantizing adapted weights breaks this guarantee even after training satisfies it.
Production inference engines store weights on coarse floating-point grids, typically bf16 \citep{kalamkar2019bfloat16} or Open Compute Project FP8-E4M3, hereafter FP8 \citep{micikevicius2022fp8,rouhani2023mxfp,deepseek2024v3}.
To keep serving GPU memory (VRAM) constant across tasks, practitioners fold each task update into the base weights.
Quantization replaces $\Delta W$ with $\widehat{\Delta W} = \Delta W + E$, and the rounding error $E$ breaks orthogonality: $\widehat{\Delta W} U_0 = E U_0$.

\begin{figure*}[t]
  \centering
  \includegraphics[width=6.70in]{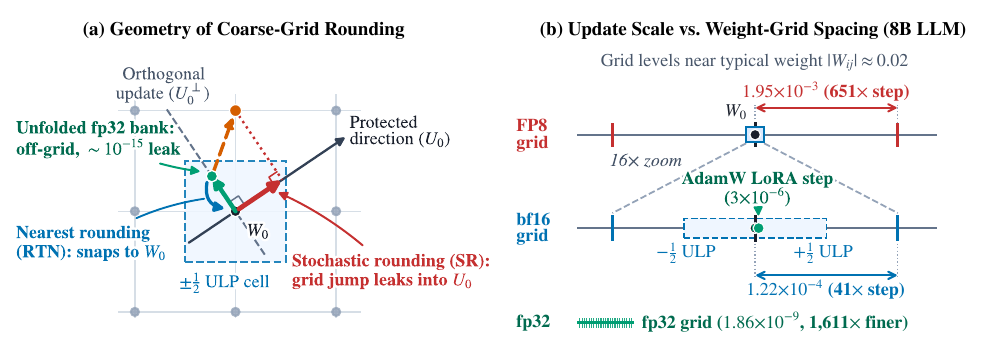}
  \caption{\textbf{Coarse-grid folding trades update erasure for leakage into the protected subspace, whereas an unfolded fp32 bank avoids both.} (a) Around frozen base weight $W_0$ on a coarse grid, nearest rounding (RTN) snaps a sub-half-ULP update to $W_0$, stochastic rounding (SR) jumps to a neighboring point and leaks $E U_0$ into $U_0$, and an unfolded fp32 bank moves along $U_0^\perp$ with ${\sim}10^{-15}$ leakage. (b) At $|W_{ij}| \approx 0.02$ in an 8B model, an AdamW LoRA step ($3{\times}10^{-6}$) is ${\sim}41\times$ smaller than the bf16 grid step and ${\sim}651\times$ smaller than the FP8 step, whereas the fp32 grid is ${\sim}1{,}611\times$ finer than the step itself.}
  \label{fig:hero}
\end{figure*}

\paragraph{Why continual steps collide with serving grids.}
In an 8B transformer, an AdamW low-rank adaptation (LoRA) step is dozens of times smaller than a bf16 grid step and hundreds of times smaller than an FP8 step (Figure~\ref{fig:hero}b).
Because it lies inside the rounding dead zone, any base-grid quantizer must snap it to zero or jump a full step.

\paragraph{The two-sided precision trap.}
Quantizing sub-ULP updates onto the base grid creates the \textbf{precision trap} shown in Figure~\ref{fig:hero}a.
This barrier hits direct low-precision training, task-boundary LoRA merging \citep{hu2022lora,wang2023olora}, and persistent-master exports from an fp32 host copy \citep{gao2026faircast,karnieli2026frozendither}.
Under round-to-nearest (RTN), entries smaller in magnitude than half a ULP round to zero at a rate set by a parameter-free Benford--Cauchy law.
Unbiased stochastic rounding (SR) \citep{gupta2015limited,connolly2021sr} preserves the expected update via discrete jumps, but independent jumps inject uncorrelated noise directly into $U_0$.
Persistent-master exports, error feedback, and dithering obey this same variance law; relative leakage grows inversely with step size (linearly in the grid-to-update ratio).
Block-correlated rounding across independent full-rank blocks still obeys a positive leakage floor whenever the block width is at most the subspace rank \citep{chee2025discquant}.

\paragraph{An unfolded fp32 escape.}
Keeping updates off the serving grid escapes this trap without cross-block coupling.
We freeze the quantized base weights and hold updates in a parallel \textbf{unfolded fp32 bank} \citep{dettmers2023qlora}, a fixed-rank 32-bit adapter consolidated across tasks via low-rank QR-SVD \citep{yu2026pmlora,qiao2026mergebeforeforget}.
Because adapter factors are never folded into $W_0$, orthogonality is independent of base-grid spacing.
Storing updates in fp32 also prevents erasure and the $9.7\text{--}15.7\times$ Kullback--Leibler (KL) inflation that distorts token probabilities under FP8 master exports before top-1 accuracy drops.

\paragraph{Contributions.}
\begin{enumerate}
  \item \textbf{Theory and Lean~4 proofs (Section~\ref{sec:theory}).} We prove coordinate erasure--variance tradeoffs, inverse-step SR leakage, finite-precision block floors, and algebraic conservation in unfolded banks (Theorems~\ref{thm:precision}--\ref{thm:block_floor}, 35 Lean~4 declarations), alongside a Benford--Cauchy erasure law (Proposition~\ref{prop:bc}).
  \item \textbf{858-layer validation (Section~\ref{sec:weight_law}).} Across 858 linear layers from four open-weight LLMs and on AdamW LoRA updates, we confirm Benford--Cauchy erasure, inverse-step SR leakage, and positive block floors; practical correlated samplers still retain over half of SR variance.
  \item \textbf{Activation isolation and FP8 drift (Section~\ref{sec:isolation}).} Evaluating with fp32 activations removes bf16 activation noise and reveals uniform bf16 drift, FP8 exponent-boundary oscillation, and $9.7\text{--}15.7\times$ KL inflation across non-stalled FP8 exports over 100 synthetic steps.
  \item \textbf{Constant-memory adaptation (Section~\ref{sec:continual}).} Fixed-rank unfolded fp32 banks with low-rank QR-SVD preserve plasticity on eight-task Dolly-15k and four-task classification (3 seeds, bf16 and FP8) at ${\sim}10^{-15}$ $U_0$ leakage and ${\sim}1.2\%$ extra serving memory over adapted bf16 linear weights.
\end{enumerate}

% ============================================================================
% 2. THEORY
% ============================================================================
\section{Theory: Precision Dissipation and Unfolded Decoupling}
\label{sec:theory}

Full proofs and the Lean~4 ledger appear in Appendix~\ref{app:proofs}.

\subsection{Setup and the Precision-Dissipation Tradeoff}
\label{sec:theory_core}

Floating-point formats with $p$ mantissa bits ($p = 7$ in bf16, $3$ in FP8, $10$ in fp16) split positive values into power-of-two intervals $[2^e, 2^{e+1})$ (\emph{binades}) of $2^p$ uniform steps, with local spacing $u_{ij} = \ulp_p(W_{ij}) = 2^{\lfloor\log_2|W_{ij}|\rfloor - p}$.
When $|\Delta W_{ij}|$ falls far below half a ULP, any grid quantizer must either snap the update to zero or jump a full grid step.

Let frozen weights $W$ lie on a grid with $p$ mantissa bits ($\epsilon_p = 2^{-p}$), and let $U_0 \in \R^{d_{\mathrm{in}}\times k_0}$ be an orthonormal basis of the protected subspace.
A rank-$r$ update $\Delta W = s B A$ (scale $s$) with $\Delta W U_0 = 0$ quantizes to $\widehat{\Delta W} = \Delta W + E$.
With root-mean-square (RMS) norms $\sigma_W, \sigma_\Delta$ of $W$ and $\Delta W$, we define the \textbf{ULP-to-signal} (\emph{grid-to-update}) \textbf{ratio} $\tau_p$ and \textbf{update retention} $\alpha$:
\begin{equation}
  \tau_p := \frac{2^{-p}\sigma_W}{\sigma_\Delta},
  \qquad
  \alpha := \frac{\langle \widehat{\Delta W}, \Delta W \rangle_F}{\|\Delta W\|_F^2}.
  \label{eq:tau_alpha}
\end{equation}
When $\tau_p \gg 1$, typical entries fall far below half a ULP and enter the regime of Theorem~\ref{thm:precision}.

\begin{theorem}[Precision-Dissipation Tradeoff and Unfolded Conservation]
\label{thm:precision}
Assume $0 < |\Delta W_{ij}| \le u_{ij}$ and $E_{ij} = \widehat{\Delta W}_{ij} - \Delta W_{ij}$.
For any \emph{memoryless local-cell quantizer} that jumps to $\mathrm{sgn}(\Delta W_{ij})u_{ij}$ with probability $q_{ij}\in[0,1]$ and to $0$ otherwise, set $\alpha_{ij} = q_{ij}u_{ij}/|\Delta W_{ij}|$:
\begin{enumerate}[label=\textbf{(\alph*)},leftmargin=*]
  \item \textbf{Coordinate Pareto identity:}
  \begin{equation}
    \E[E_{ij}^2] = \Delta W_{ij}^2\!\left[1 + \alpha_{ij}\!\left(\frac{u_{ij}}{|\Delta W_{ij}|}-2\right)\right].
    \label{eq:pareto}
  \end{equation}
  For $|\Delta W_{ij}| \le u_{ij}/2$, no $q_{ij} \ge 0$ lowers mean squared error (MSE) below $\Delta W_{ij}^2$.
  RTN ($q_{ij} = 0$) erases the update, whereas unbiased SR ($q_{ij} = |\Delta W_{ij}|/u_{ij}$) incurs variance $|\Delta W_{ij}|(u_{ij}-|\Delta W_{ij}|)$, the minimum over all unbiased grid quantizers (Appendix~\ref{app:proof_thm1}).

  \item \textbf{Independent SR leakage:} If $\Delta W U_0 = 0$ and coordinate rounding decisions are mutually independent with unbiased SR marginals, then
  \begingroup\small
  \begin{equation}
    \E[\|\widehat{\Delta W}_{\scriptscriptstyle\mathrm{SR}} U_0\|_F^2]
    = \sum_{i,j}|\Delta W_{ij}|(u_{ij}-|\Delta W_{ij}|)\|(U_0)_{j,:}\|_2^2.
    \label{eq:sr_leak}
  \end{equation}
  \endgroup
  If $u_{ij} \ge \kappa|\Delta W_{ij}|$ and each row of $U_0$ has squared norm at least $\ell_{\min}$, expected leakage is at least $(\kappa-1)\ell_{\min}\|\Delta W\|_F^2$; since $\sum_j \|(U_0)_{j,:}\|_2^2 = k_0$, the average squared row norm $k_0/d_{\mathrm{in}}$ sets the typical scale of Eq.~\eqref{eq:sr_leak} even when $\ell_{\min}$ is small (Appendix Remark~\ref{rem:hardware}).

  \item \textbf{Unfolded conservation:} Under outer rounding $\mathrm{fl}_p$ with $\mathrm{fl}_p(0)=0$ and relative error at most $\epsilon_p/2$, the separate branch $y_\Delta = \mathrm{fl}_p(sB(Ax))$ (with exact inner products) vanishes on $x = U_0 c$ whenever $AU_0 = 0$, so $Wx + y_\Delta = Wx$ holds identically.
  Under residual $\|(AU_0)c\|_2 \le \delta_{\mathrm{num}}\|c\|_2$, the branch output satisfies $\|y_\Delta\|_2 \le (1 + \epsilon_p/2)|s|\|B\|_2\delta_{\mathrm{num}}\|c\|_2$ for spectral norm $\|B\|_2$, independent of $\tau_p$ (fp32 dot-product roundoff adds ${\sim}10^{-15}$ squared leakage; Appendix~\ref{app:proof_thm1}).
\end{enumerate}
\end{theorem}

A two-coordinate example illustrates the geometry: take $U_0 = \frac{1}{\sqrt{2}}(1,1)^\top$, grid spacing $u$, and orthogonal update $\Delta W = (d,-d)$ with $0 < d < u/2$.
Nearest rounding snaps both entries to zero, whereas independent SR rounds each coordinate to $\pm u$ with probability $d/u$ and often shifts one entry while leaving the other fixed.
These asymmetric jumps leak expected energy $d(u-d)$ into $U_0$ ($24.5\times$ the update energy at $u/d = 50$); by contrast, coupling both entries raises the block width to $2 > k_0 = 1$ (above the subspace rank) and eliminates leakage.

Below half a ULP, any nonzero jump probability adds jump energy $q_{ij}u_{ij}^2$ faster than the cross-term $2q_{ij}u_{ij}|\Delta W_{ij}|$ reduces error; MSE therefore rises above the erasure baseline $\Delta W_{ij}^2$.
Because independent rounding decisions have zero off-diagonal covariance, each coordinate's variance adds to $U_0$ leakage with weight $\|(U_0)_{j,:}\|_2^2$.
Along any fixed direction that overlaps $U_0$'s row support, leakage scales linearly with step size while signal energy scales quadratically:
\begin{equation}
  \frac{\E\big[\|\widehat{\Delta W}_{\mathrm{SR}} U_0\|_F^2\big]}{\|\Delta W\|_F^2}
  = \Theta(\tau_p)
  \qquad (\sigma_\Delta \to 0).
  \label{eq:snr_blowup}
\end{equation}
Because unbiased rounding preserves only the first moment while orthogonality depends on the second, smaller step sizes \citep{li2026palora} amplify protected-subspace noise relative to the signal.

\subsection{Block-Correlated Rounding Below Subspace Rank}
\label{sec:theory_block}

Can correlating rounding across adjacent weights cancel $U_0$ leakage on the base grid?
An independent block partition of width $B_{\mathrm{corr}}$ per row imposes $k_0$ orthogonality constraints on $B_{\mathrm{corr}}$ errors per block.
When $B_{\mathrm{corr}} \le k_0$ and block slice $U_{0,b}$ has full row rank, no nonzero block error is orthogonal to $U_0$.
Prior discrepancy analyses assume continuous bases, whereas stored bases lie on a finite-precision grid; because our proof uses only block row rank, Theorem~\ref{thm:block_floor} still yields a positive floor on finite binary-grid bases.

\begin{theorem}[Block-Correlated Spectral Floor on Finite-Precision Bases]
\label{thm:block_floor}
Let $\Delta W U_0 = 0$, and partition the $d_{\mathrm{in}}$ input coordinates into $m$ blocks of width $B_{\mathrm{corr}}$, with block slice $U_{0,b}\in\R^{B_{\mathrm{corr}}\times k_0}$ and $\lambda_b = \lambda_{\min}(U_{0,b}U_{0,b}^\top)$.
For any finite joint rounding law with zero cross-block second moments (automatic for independent unbiased blocks),
\begin{equation}
  \E\big[\|(\Delta W + E) U_0\|_F^2\big]
  \;\ge\; \sum_{i=1}^{d_{\mathrm{out}}}\sum_{b=1}^{m} \lambda_b \sum_{j \in b} \E[E_{ij}^2].
  \label{eq:block_lb}
\end{equation}
Here $\lambda_b > 0$ holds if and only if $U_{0,b}$ has full row rank $B_{\mathrm{corr}}$. On full-rank blocks ($B_{\mathrm{corr}} \le k_0$), any unbiased quantizer applied to a non-grid update satisfies $\E[E_{ij}^2] > 0$ and therefore cannot achieve zero-leakage coupling.
\end{theorem}

Zero cross-block covariance splits projected error into block terms bounded below by $\lambda_b$ times each block's variance.
Normalized by independent-SR leakage, this floor equals $1$ at $B_{\mathrm{corr}} = 1$ and tracks the Mar\v{c}enko--Pastur edge $(1 - \sqrt{B_{\mathrm{corr}}/k_0})^2$ \citep{marchenko1967mp} on isotropic bases.
Correlation width $B_{\mathrm{corr}}$ differs from block-scale size $B_{\mathrm{scale}}$ in MXFP8 \citep{rouhani2023mxfp,deepseek2024v3}; discrepancy quantizers \citep{chee2025discquant,sao2026prodaware} require $B_{\mathrm{corr}} > k_0$ for zero leakage, a necessary condition on discrete grids.

\subsection{Parameter-Free RTN Erasure and Master-Weight Exports}
\label{sec:theory_bc}

Because spacing doubles across each power-of-two interval, nearest rounding erases entry $(i,j)$ whenever $|\Delta W_{ij}| / |W_{ij}| < 2^{-p-1}/(1+m)$ for mantissa $1+m \in [1,2)$.
When weights span several intervals, the fractional parts of their base-2 log magnitudes distribute nearly uniformly over $[0,1)$, so mantissas concentrate near $1$ by Benford's law.
Paired with the half-Cauchy magnitude ratio of two independent Gaussians, this yields an explicit erasure curve with zero fitted parameters.

\begin{proposition}[Phase-Averaged Benford--Cauchy Law]
\label{prop:bc}
Let $W_{ij} \sim \mathcal{N}(0, \sigma_W^2)$ and $\Delta W_{ij} \sim \mathcal{N}(0, \sigma_\Delta^2)$ be independent, and measure local spacing $\ulp_p(W_{ij})$ on an idealized floating-point grid without exponent bounds or subnormals.
Averaging the fractional log-scale $\phi = \{\log_2 \sigma_W\}$ uniformly over $[0,1)$ induces Benford's density $\frac{1}{(1+m)\ln 2}$ on the mantissa $1+m$ \citep{benford1938anomalous,dacosta2026benford}, independently of the magnitude ratio.
This yields the zero-parameter erasure probability under RTN:
\begin{equation}
  p_{\mathrm{zero}}^{\mathrm{BC}}(\tau_p)
  = \frac{1}{\ln 2}\!\int_0^1\! \frac{2}{\pi}\arctan\!\left(\frac{\tau_p}{2(1+m)}\right)\frac{dm}{1+m}.
  \label{eq:bc_exact}
\end{equation}
\end{proposition}

Zeroing sub-half-ULP entries while letting larger tails survive also breaks $\Delta W U_0 = 0$ and leaks into $U_0$ (Table~\ref{tab:paradigm_taxonomy}).
Power-of-two E8M0 scales multiply weights and spacings equally, so normal-range erasure matches across per-tensor, per-row, and microscaling FP8 (MXFP8) grids.

Layers of width $d$ do not escape this barrier: $\mu$P \citep{yang2022mup} and u-$\mu$P \citep{blake2024umup} shrink updates faster than weight RMS ($\sigma_\Delta/\sigma_W \propto d^{-1/2}$), so $\tau_p = \Theta(2^{-p}\sqrt{d})$.
Under fixed-rank LoRA, $\tau_p$ stays at least $\Theta(2^{-p})$ per layer and variance accumulates across depth.

\begin{table}[t]
\centering
\setlength{\aboverulesep}{0pt}
\setlength{\belowrulesep}{0pt}
\renewcommand{\arraystretch}{1.05}
\caption{\textbf{Only an unfolded fp32 bank avoids update erasure and $U_0$ leakage at $O(1)$ memory.} Percentages report extra serving VRAM over adapted bf16 linear weights.}
\label{tab:paradigm_taxonomy}
\footnotesize
\setlength{\tabcolsep}{2.8pt}
\begin{tabular}{@{}lccl@{}}
\toprule
\multirow{2}{*}{\textbf{Paradigm}} & \textbf{No} & \textbf{No} & \textbf{Extra VRAM /} \\
 & \textbf{Erasure} & \textbf{Leakage} & \textbf{Mechanism} \\
\midrule
Per-step RTN & $\times$ & $\times$ & 0\%; erasure, tail leak \\
Per-step SR & \checkmark & $\times$ & 0\%; variance blowup \\
Task-boundary RTN & bf16 only & $\times$ & 0\%; FP8 stalls \\
PM-RTN & $\times$ & $\times$ & 0\%; rounding dead zone \\
PM-SR / EF / Dither & \checkmark & $\times$ & 0\%; export / grid noise \\
Unbounded LoRA & \checkmark & \checkmark & $O(T{\cdot}r)$; linear growth \\
\rowcolor{unfoldtint}Unfolded $r{=}16$ SVD & \checkmark & \checkmark & 1.2\%; $O(1)$ fp32 bank \\
\bottomrule
\end{tabular}
\end{table}

\paragraph{Persistent-master exports and FP8 exponent-boundary oscillation.}
\label{sec:theory_exports}
A persistent-master trainer keeps a dense fp32 host copy \citep{micikevicius2018mixed} and exports quantized serving snapshots.
This copy adds $200\%$ trainer memory in bf16 or $400\%$ in FP8 ($800\%$ with an error buffer); although errors do not compound across steps, each exported snapshot obeys Theorem~\ref{thm:precision}.
Deterministic export (\textbf{PM-RTN}) traps small offsets in the rounding dead zone and stalls learning.
Non-stalled exports---unbiased master SR (\textbf{PM-SR}, Fair Cast), Frozen Dither (\textbf{PM-Dither}) \citep{karnieli2026frozendither}, and cycle-unbiased residual error feedback (\textbf{PM-EF}) \citep{gao2026faircast}---trade dead-zone stalling for snapshot variance on interior cells.
Worse, roughly $14\%$ of FP8 weights sit on power-of-two exponent boundaries, where inward spacing halves and narrows the ties-to-even cell asymmetrically.
Crossing that boundary biases PM-Dither outward and drives PM-EF's residual into a limit-cycle oscillation ($1.29\times$ uniform-grid SR variance for PM-Dither and $2.66\times$ for PM-EF; Appendix~\ref{app:proof_ex2}, Appendix Figure~\ref{fig:pareto_binade}).

\subsection{Constant-Memory Unfolded Adapter Bank}
\label{sec:theory_bank}

\begin{algorithm}[t]
\caption{Constant-Memory Unfolded fp32 Bank}
\label{alg:unfolded_bank}
\small
\begin{algorithmic}[1]
\Require Frozen $W_0$, basis $U_0$, rank cap $r_{\mathrm{cap}}$, tasks $\{\mathcal{D}_t\}_{t=1}^T$, rank $r$, scale $s$.
\State Initialize fp32 $(B_{\mathrm{bank}}, A_{\mathrm{bank}}) \leftarrow (0, 0)$.
\For{$t = 1, \dots, T$}
  \State Train fp32 $(B_t, A_t)$ on $\mathcal{D}_t$ with $A_t U_0 = 0$.
  \State Concatenate $B_{\mathrm{bank}} \leftarrow [B_{\mathrm{bank}} \mid B_t]$ and $A_{\mathrm{bank}} \leftarrow [A_{\mathrm{bank}}; A_t]$.
  \If{$\mathrm{rank}(B_{\mathrm{bank}}) > r_{\mathrm{cap}}$}
    \State Thin QR: $B_{\mathrm{bank}} = Q_B R_B$ and $A_{\mathrm{bank}}^\top = Q_A R_A$.
    \State $U_r S_r V_r^\top \leftarrow \mathrm{Top}\text{-}r_{\mathrm{cap}}\text{-}\mathrm{SVD}(R_B R_A^\top)$.
    \State $B_{\mathrm{bank}} \leftarrow Q_B U_r S_r$,\quad $A_{\mathrm{bank}} \leftarrow V_r^\top Q_A^\top$ (re-orthogonalize vs.\ $U_0$).
  \EndIf
\EndFor
\Ensure Fixed-rank fp32 bank $(B_{\mathrm{bank}}, A_{\mathrm{bank}})$ with $A_{\mathrm{bank}} U_0 = 0$.
\end{algorithmic}
\end{algorithm}

By Theorem~\ref{thm:precision}(c), freezing $W_0$ on its coarse grid and keeping updates in a parallel \textbf{unfolded fp32 bank} $(B_{\mathrm{bank}}, A_{\mathrm{bank}})$ capped at rank $r_{\mathrm{cap}}$ escapes folding.
For task $t$, we initialize $(B_t, A_t)$ at $B_t = 0$ and train it with $A_t U_0 = 0$.
The layer evaluates $W_0 x + s B_{\mathrm{bank}}(A_{\mathrm{bank}} x) + s B_t(A_t x)$ in fp32.
Because factors stay unfolded, orthogonality is independent of $\tau_p$: on $x = U_0 c$, both branches vanish up to fp32 roundoff, and fp32 accumulation prevents bf16 outer addition from erasing small outputs ($88.1\%$ at $\tau_7{=}15$; Appendix Remark~\ref{rem:hardware}).

To keep serving memory constant across tasks, Algorithm~\ref{alg:unfolded_bank} appends each finished branch and compresses the bank to rank $r_{\mathrm{cap}}$ via low-rank QR-SVD without forming full matrices \citep{yu2026pmlora,qiao2026mergebeforeforget}.
Thin QR reduces truncation to a tiny core SVD on the combined rank.
Because the concatenated right factor is orthogonal to $U_0$, its QR basis inherits that null space; truncation preserves orthogonality before two-pass Gram--Schmidt removes fp32 roundoff drift.
Acting on the combined product also keeps consolidation invariant to invertible LoRA basis changes \citep{karuturi2026gauge} without offline curvature caches.

Table~\ref{tab:paradigm_taxonomy} compares all seven paradigms on erasure, leakage, and memory.
Relative bank memory scales as $O(r_{\mathrm{cap}}/d)$ and drops from ${\sim}1.2\%$ of adapted bf16 linear weights at 8B to ${\sim}0.6\%$ at 70B and ${\sim}0.3\%$ at 405B.
Appendix~\ref{app:proof_thm3} gives the schematic (Appendix Figure~\ref{fig:method_bank}) and analyzes curvature-weighted (K-FAC) consolidation; Appendix~\ref{app:deployment_guide} lists deployment defaults (Appendix Table~\ref{tab:deployment_guide}).

% ============================================================================
% 3. WEIGHT-LEVEL PRECISION LAWS ACROSS 858 TRANSFORMER LAYERS
% ============================================================================
\section{Weight-Level Precision Laws Across 858 Transformer Layers}
\label{sec:weight_law}

\begin{figure*}[t]
  \centering
  \includegraphics[width=6.70in]{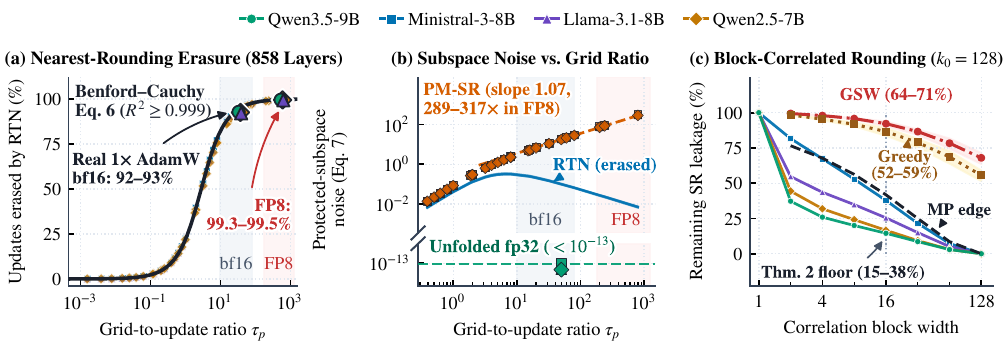}
  \caption{\textbf{All three precision laws hold across 858 pretrained transformer layers and AdamW LoRA updates.} (a) Nearest-rounding erasure collapses onto the parameter-free curve in Eq.~\eqref{eq:bc_exact} ($R^2 \ge 0.999$ for $p \le 14$, $R^2 \ge 0.9906$ on E8M0 FP8); unscaled AdamW LoRA updates lose $92.0\text{--}92.8\%$ of entries in bf16 and $99.3\text{--}99.5\%$ in FP8. (b) On a broken vertical scale, normalized leakage $D_{\mathrm{raw}}$ (Eq.~\ref{eq:draw}) grows linearly in $\tau_p$ under PM-SR (slope $1.07$; up to $289\text{--}317\times$ the isotropic baseline in FP8) while an unfolded fp32 bank stays below $10^{-13}$. (c) The spectral floors of Theorem~\ref{thm:block_floor} remain positive through block width 64, while Gram--Schmidt Walk ($64\text{--}71\%$) and a greedy sampler ($52\text{--}59\%$) still retain over half of independent SR variance at width 128.}
  \label{fig:weight_law}
\end{figure*}

Do our erasure, leakage, and block-floor laws hold on empirical pretrained transformer weights rather than idealized Gaussians?
We test all three across 858 adapted linear layers (the attention and MLP projections in every text block) of Qwen3.5-9B, Ministral-3-8B, Llama-3.1-8B, and Qwen2.5-7B; Ministral-3-8B broadens the layer sweeps, while the other three models are evaluated across all continual benchmarks.
We estimate a rank-128 subspace $U_0$ on each layer from decontaminated FineWeb-Edu activations, then evaluate synthetic orthogonal updates across all 858 layers on idealized grids ($p \le 14$) and per-row E8M0 FP8 alongside AdamW LoRA steps on strided layers in bf16 and FP8 (Appendix~\ref{app:protocol_diag}, Appendix Table~\ref{tab:weight_law}).

\subsection{Benford--Cauchy Collapse and AdamW Erasure}
\label{sec:weight_setup}
\label{sec:weight_bc}

Pretrained weights span several power-of-two intervals smoothly, so their mantissas track Benford's density closely and RTN erasure collapses onto Eq.~\eqref{eq:bc_exact} across four models ($R^2 \ge 0.999$ for $p \le 14$; $R^2 \ge 0.9906$ on E8M0 FP8; Figure~\ref{fig:weight_law}a).

AdamW LoRA updates confirm this without synthetic probes and land directly on Eq.~\eqref{eq:bc_exact} (Figure~\ref{fig:weight_law}a): nearest rounding erases over $92\%$ of entries in bf16 and over $99\%$ in FP8, within $1\text{--}2$\,pp of theory.
Across a $64\times$ step-size sweep, Eq.~\eqref{eq:bc_exact} predicts total erasure with $R^2 = 0.956\text{--}0.999$ (Appendix Figure~\ref{fig:app_adamw_bc}); heavy AdamW tails shift only the tiny surviving fraction ($5\text{--}27\%$ relative shift in bf16, $7\text{--}46\%$ in FP8) without altering the dead-zone regime.

\subsection{Linear SR Leakage and Block-Correlated Floors}
\label{sec:weight_sr}
\label{sec:weight_block}

To compare leakage across varying layer widths, we normalize null-space error against isotropic projection:
\begin{equation}
  D_{\mathrm{raw}} := \frac{\|\widehat{\Delta W} U_0\|_F^2}{(k_0/d_{\mathrm{in}})\|\Delta W\|_F^2}.
  \label{eq:draw}
\end{equation}
Across all 858 layers in Figure~\ref{fig:weight_law}b, normalized leakage $D_{\mathrm{raw}}$ under PM-SR follows a near-linear power law in $\tau_p$ (log--log slope $1.07$, $R^2 = 0.998$), slightly above $1$ because sub-ULP entries cross exponent boundaries.
Relative leakage jumps $16\times$ from bf16 to FP8 (Appendix Table~\ref{tab:weight_law}), whereas the unfolded fp32 bank stays below $10^{-13}$.

Block correlation does not rescue on-grid updates at practical widths.
On real bf16 spacings (Figure~\ref{fig:weight_law}c), Theorem~\ref{thm:block_floor}'s floor remains $3.0\text{--}7.3\%$ at width 64 and drops below $0.01\%$ only at subspace rank $k_0 = 128$ (Appendix Table~\ref{tab:weight_law}).
Even at width $128$---where that floor is negligible---practical unbiased samplers stay far above it on $U_0^\perp$ updates: Gram--Schmidt Walk \citep{bansal2018gsw,harshaw2024gsw} and greedy coupling still retain over half of independent SR variance.

% ============================================================================
% 4. ISOLATING WEIGHT-FOLDING DRIFT IN BF16 AND FP8
% ============================================================================
\section{Isolating Weight-Folding Drift in bf16 and FP8}
\label{sec:isolation}

Weight-folding noise matters in deployment when it shifts token distributions.
Across Qwen2.5-7B, Llama-3.1-8B, and Qwen3.5-9B on MMLU and WikiText-2, we pair retention $\alpha$ with full-vocabulary KL, $\KL^{\mathrm{voc}} = \KL(P_{\mathrm{base}}\|P_{\mathrm{model}})$, normalized to the unfolded fp32 bank ($\alpha{=}1$) to separate stalling from drift (Appendix~\ref{app:stress_tables}).

\begin{figure*}[t]
  \centering
  \includegraphics[width=6.70in]{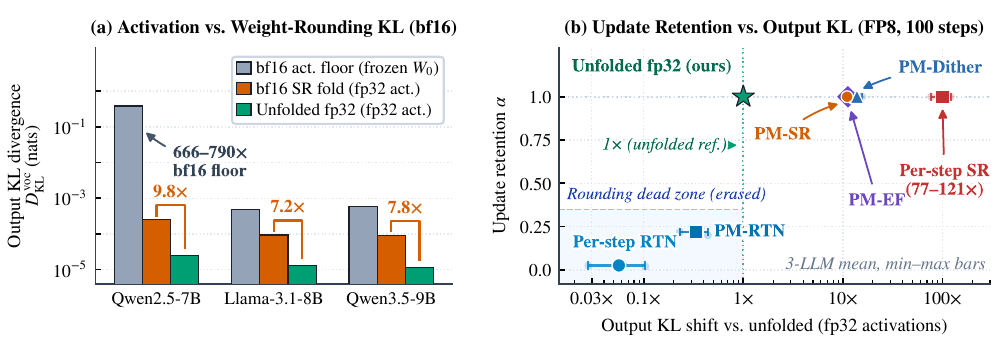}
  \caption{\textbf{Evaluating models with fp32 activations isolates uniform bf16 drift and separates all six FP8 folding and export rules.} (a) At 10 bf16 folds, fp32 activations remove Qwen2.5-7B's bf16 activation floor ($666\text{--}790\times$ higher than on Llama-3.1-8B and Qwen3.5-9B) and reveal a uniform $7.2\text{--}9.8\times$ KL increase under Per-step SR. (b) Under simulated W8A16 FP8 (100 steps, fp32 activations), bold markers show 3-model means with min--max bars (faint points: individual models): Per-step RTN and PM-RTN stall in the dead zone, master exports inflate KL to $9.7\text{--}12.4\times$ baseline under PM-SR and up to $15.7\times$ under PM-EF and PM-Dither, Per-step SR hits $77\text{--}121\times$, and only the unfolded fp32 bank keeps full retention at baseline KL.}
  \label{fig:isolation_fp8}
\end{figure*}

\subsection{Separating bf16 Folding from Activation Noise}
\label{sec:isolation_act}
\label{sec:isolation_bf16}

Evaluating frozen bf16 weights under bf16 activations introduces a large confound (Appendix Table~\ref{tab:actfp32_diagnostic}).
Activation rounding creates a frozen-weight KL floor $666\text{--}790\times$ higher on Qwen2.5-7B than on Llama-3.1-8B and Qwen3.5-9B; on Qwen2.5-7B it flips five of $1{,}000$ MMLU items and raises WikiText-2 perplexity before any weight update.
Under bf16 activations, activation rounding masks 10-step stochastic weight drift on Llama-3.1-8B and Qwen3.5-9B ($1.06\text{--}1.21\times$ vs.\ $3.85\times$ on Qwen2.5-7B), so a uniform grid effect looks model-specific.
Evaluating models with fp32 activations removes the confound and reveals a uniform \textbf{$7.2\text{--}9.8\times$} KL increase under bf16 Per-step SR (Figure~\ref{fig:isolation_fp8}a).

Over 500 bf16 steps (Appendix Table~\ref{tab:isolation_fp8}, Appendix Figure~\ref{fig:app_bf16_horizon}), errors compound: Per-step RTN erases roughly two-thirds of the cumulative update, while Per-step SR pushes bf16-activation $\KL^{\mathrm{voc}}$ to $3.3\text{--}8.1\times$ baseline.
A 10-step fp32 buffer restores most RTN retention and cuts SR leakage fourfold, whereas PM-SR cuts Per-step SR leakage by two orders of magnitude at the cost of $200\%$ extra trainer memory.

\subsection{FP8 Export Regimes and Margin Buffering}
\label{sec:isolation_fp8}
\label{sec:isolation_margins}

Simulated per-row FP8 weights for 16-bit-activation serving (W8A16) widen spacing $16\times$ and separate all six folding and export rules after 100 steps under fp32 activations (Figure~\ref{fig:isolation_fp8}b, Appendix Table~\ref{tab:isolation_fp8}).
Both deterministic rules stall in the rounding dead zone: Per-step RTN erases nearly the whole update, and PM-RTN \citep{gao2026faircast} keeps KL low only by zeroing three-quarters of the update.
Non-stalled master exports restore retention yet inflate $\KL^{\mathrm{voc}}$: unbiased PM-SR hits \textbf{$9.7\text{--}12.4\times$} baseline, while PM-EF \citep{gao2026faircast} and boundary-biased PM-Dither \citep{karnieli2026frozendither} reach \textbf{$15.7\times$}.
As Section~\ref{sec:theory_exports} predicts, FP8 exponent-boundary oscillation pushes error-feedback weight leakage above PM-SR's, even though its residual buffer doubles host memory to $800\%$.
Compounding Per-step SR drives KL to \textbf{$77\text{--}121\times$}; only the unfolded fp32 bank preserves full retention at baseline KL.

\paragraph{Why predictive distributions shift before top-1 accuracy.}
A second-order softmax expansion gives $\KL \approx \frac{1}{2}\mathrm{Var}_{P_{\mathrm{base}}}(\delta z)$, with RMS logit spread $\sigma_{\delta z} \approx \sqrt{2\,\KL}$ under $P_{\mathrm{base}}$.
Because multiple-choice items often carry wide margins between the top two logits, moderate spread rarely flips argmax choices.
Under these FP8 exports on Qwen2.5-7B, $\sigma_{\delta z}$ more than triples over the unfolded bank, yet wide margins absorb those shifts, so only a few MMLU items flip (Appendix Table~\ref{tab:actfp32_diagnostic}).
Hard accuracy and perplexity degrade visibly only once compounding Per-step SR exceeds those margins: it cuts Llama-3.1-8B MMLU accuracy and raises WikiText-2 perplexity on Llama-3.1-8B and Qwen3.5-9B.
Token probabilities and long-horizon stability therefore drift as soon as folding variance enters the logits, even while margins mask top-1 drops.
Because per-row E8M0 FP8 weights embed losslessly in bf16 for fp32-activation isolation---whereas quantized activations add their own rounding floor---extending this isolation to native 8-bit-activation (W8A8) kernels remains an open problem.

% ============================================================================
% 5. CONTINUAL FINE-TUNING AND SERVING OVERHEAD
% ============================================================================
\section{Continual Adaptation and Serving}
\label{sec:continual}

\begin{figure*}[t]
  \centering
  \includegraphics[width=6.70in]{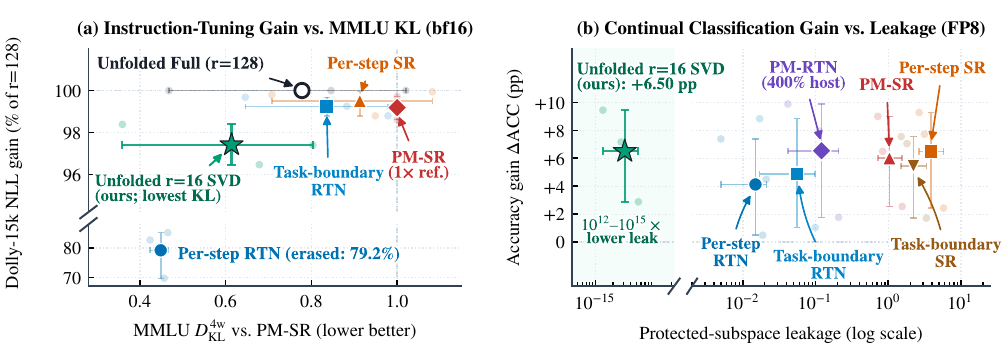}
  \caption{\textbf{A constant-memory unfolded fp32 bank tracks the Dolly-15k frontier and eliminates $U_0$ leakage in FP8 continual classification without a master copy.} Bold markers show 3-model means with min--max bars (faint points: individual models). (a) On eight-task Dolly-15k, Unfolded $r{=}16$ SVD retains $96.5\text{--}98.4\%$ of the uncompressed $r{=}128$ NLL gain (broken vertical scale) at the lowest answer-choice MMLU $\KL^{4\mathrm{w}}$ among non-stalled methods (relative to PM-SR). (b) On four-task W8A16 FP8 classification (CL4; $\Delta\mathrm{ACC}$ over three seeds above the $82.44\%$ base, Table~\ref{tab:main_continual_summary}, broken log axis), Unfolded $r{=}16$ SVD gains $+6.50$\,pp ($88.94\%$) with $10^{13}\text{--}10^{15}\times$ lower cumulative $U_0$ leakage than stochastic exports.}
  \label{fig:dolly_cl4}
\end{figure*}

\subsection{Eight-Task Dolly-15k Instruction Tuning}
\label{sec:continual_setup}
\label{sec:continual_dolly}

Do these laws hold in continual AdamW fine-tuning, and can a fixed-rank unfolded bank consolidate tasks without losing plasticity?
We compare Algorithm~\ref{alg:unfolded_bank} against folded and persistent-master baselines for rank-16 orthogonal LoRA across Qwen2.5-7B, Llama-3.1-8B, and Qwen3.5-9B on two suites (Table~\ref{tab:main_continual_summary}): eight-task Dolly-15k instruction tuning (bf16), and four-task continual classification over three seeds (CL4: ARC-Challenge, BoolQ, SST-2, AG-News) in bf16 and W8A16 FP8 (Appendix~\ref{app:pertask}).
Alongside accuracy and backward transfer \citep{lopezpaz2017gem}, we track negative log-likelihood (NLL) gain $\Delta\mathrm{NLL}$, $U_0$ leakage, full-vocabulary $\KL^{\mathrm{voc}}$, and answer-choice MMLU $\KL^{4\mathrm{w}}$ (over options A--D).
In CL4, because the first three tasks start near zero-shot ceilings and the final task (AG-News) carries the widest headroom, backward transfer stays near zero; continuous NLL, MMLU $\KL^{4\mathrm{w}}$, and $U_0$ leakage give sharper interference signals.

Dolly-15k probes token likelihood directly (Figure~\ref{fig:dolly_cl4}a, Table~\ref{tab:main_continual_summary}).
Per-step RTN erases small AdamW steps and loses up to a third of the uncompressed rank-128 gain, whereas Per-step SR recovers likelihood with heavy $U_0$ leakage and wider MMLU drift.
Accumulating updates across a task lets Task-boundary RTN exceed half a bf16 ULP without extra serving VRAM, yet folding still leaks into $U_0$ and increases MMLU drift.
Unfolded $r{=}16$ SVD retains over $96\%$ of the uncompressed gain at ${\sim}10^{-15}$ $U_0$ leakage and attains the lowest MMLU $\KL^{4\mathrm{w}}$ among non-stalled Dolly methods (Table~\ref{tab:main_continual_summary}); only Per-step RTN shifts less, because nearest rounding discards most updates.

\subsection{Continual Classification in bf16 and FP8}
\label{sec:continual_cl4}

On CL4, Task-boundary RTN survives in bf16, whereas $16\times$ wider FP8 spacing breaks nearest rounding at both step and task boundaries (Figure~\ref{fig:dolly_cl4}b, Table~\ref{tab:main_continual_summary}).
Per-step RTN erases over $99\%$ of update coordinates, stalls Qwen2.5-7B on AG-News, and trails Unfolded $r{=}16$ SVD by $>2$\,pp on every model; even Task-boundary RTN loses over $90\%$ of entries and trails by $1.61$\,pp.

Unfolded $r{=}16$ SVD reaches $88.94\%$ mean accuracy ($+6.50$\,pp over the FP8 base, ahead of PM-SR on all three models) with lower MMLU $\KL^{4\mathrm{w}}$ than every stochastic baseline and ${\sim}10^{-15}$ $U_0$ leakage, over $10^{12}\times$ below all folded and persistent-master methods.
Unlike stochastic baselines, deterministic PM-RTN reaches $88.98\%$ accuracy and lower MMLU $\KL^{4\mathrm{w}}$ ($0.0867$) once cumulative AG-News updates cross the FP8 dead zone---zeroing $85\text{--}87\%$ of small steps damps off-subspace drift---yet it stalls on sub-threshold tasks (Section~\ref{sec:isolation_fp8}), leaks $0.121$ into $U_0$, and requires $400\%$ extra trainer memory.
Curvature-weighted (K-FAC) consolidation \citep{martens2015kfac} shifts mean CL4 accuracy by $+0.06$\,pp across six model--precision pairs, because its rank-128 input factor acts along $U_0$ and is isotropic on $U_0^\perp$ (Appendix~\ref{app:pertask}).

\subsection{Serving Memory and Compiled A100 Latency}
\label{sec:continual_systems}

Whereas dense persistent masters require $200\text{--}800\%$ of adapted linear weights in trainer memory, Unfolded $r{=}16$ SVD uses $153\text{--}160$\,MiB (${\sim}1.2\%$ in bf16, ${\sim}2.4\%$ in FP8) regardless of task count (Table~\ref{tab:main_continual_summary}).
On A100 bf16 backbones, \texttt{torch.compile} cuts single-token backbone overhead to $+21.8\text{--}24.9\%$ ($15.9\text{--}17.2$\,ms vs.\ $13.1\text{--}13.8$\,ms for the base model on Qwen2.5-7B and Llama-3.1-8B; eager, prefill, and Qwen3.5-9B unfused-convolution timings are in Appendix Table~\ref{tab:systems_latency}).
Because narrow low-rank products are bandwidth bound, latency barely shifts at rank 32, and epilogue-fused LoRA kernels \citep{epilora2026tran} cut single-token decode overhead while keeping full fp32 accumulation.

\begin{table*}[t]
\centering
\setlength{\aboverulesep}{0pt}
\setlength{\belowrulesep}{0pt}
\renewcommand{\arraystretch}{1.08}
\caption{\textbf{An unfolded fp32 bank ($r{=}16$) matches the strongest persistent-master baselines in continual gain while cutting $U_0$ leakage by over $10^{12}\times$ without a master copy.} Dolly NLL Gain reports 3-model min--max ranges; all other metrics report 3-model means (per-model spreads in Appendix~\ref{app:continual_tables}; bold marks the lowest $U_0$ leakage among adapted models).}
\label{tab:main_continual_summary}
\footnotesize
\setlength{\tabcolsep}{3.6pt}
\begin{tabular}{@{}lccccccc@{}}
\toprule
 & \multicolumn{3}{c}{\textbf{Eight-Task Dolly-15k (bf16)}} & \multicolumn{3}{c}{\textbf{Four-Task CL4 (W8A16 FP8)}} & \\
\cmidrule(lr){2-4}\cmidrule(lr){5-7}
\textbf{Regime} & \textbf{NLL Gain} & \textbf{$U_0$ Leak} & \textbf{$\KL^{4\text{w}}$} & \textbf{ACC} & \textbf{$U_0$ Leak} & \textbf{$\KL^{4\text{w}}$} & \textbf{VRAM (T/S)} \\
 & \textbf{(\% of $r{=}128$, $\uparrow$)} & \textbf{(mean, $\downarrow$)} & \textbf{(MMLU, $\downarrow$)} & \textbf{(mean, $\Delta$\,pp, $\uparrow$)} & \textbf{(mean, $\downarrow$)} & \textbf{(MMLU, $\downarrow$)} & \textbf{(\% adapted, $\downarrow$)} \\
\midrule
Zero-shot FP8 base & --- & --- & --- & 82.44\% (0.00) & $0$ & $0$ & 0 / 0\% \\
Per-step RTN & 69.7--85.2\% & $3.64{\times}10^{-2}$ & 0.0105 & 86.57\% ($+$4.13) & $1.49{\times}10^{-2}$ & 0.0078 & 0 / 0\% \\
Per-step SR & 98.8--99.9\% & $3.45{\times}10^{-1}$ & 0.0190 & 88.93\% ($+$6.48) & 3.85 & 0.1484 & 0 / 0\% \\
Task-boundary RTN & 98.8--99.7\% & $4.09{\times}10^{-2}$ & 0.0175 & 87.33\% ($+$4.89) & $5.51{\times}10^{-2}$ & 0.0235 & 0 / 0\% \\
Task-boundary SR & 98.8--99.6\% & $1.06{\times}10^{-1}$ & 0.0252 & 87.89\% ($+$5.44) & 2.22 & 0.1500 & 0 / 0\% \\
PM-RTN (FP8) & --- & --- & --- & 88.98\% ($+$6.54) & $1.21{\times}10^{-1}$ & 0.0867 & 400 / 0\% \\
PM-SR (Fair Cast) & 98.6--99.7\% & $1.68{\times}10^{-2}$ & 0.0240 & 88.46\% ($+$6.02) & 1.04 & 0.1434 & 200--400 / 0\% \\
Unfolded Full ($r{=}128$) & 100.0\% & $3.04{\times}10^{-14}$ & 0.0144 & --- & --- & --- & 9.6 / 9.6\% \\
\rowcolor{unfoldtint}\textbf{Unfolded $r{=}16$ SVD (ours)} & 96.5--98.4\% & $\mathbf{1.88{\times}10^{-15}}$ & 0.0119 & 88.94\% ($+$6.50) & $\mathbf{3.16{\times}10^{-15}}$ & 0.1124 & 1.2--2.4 / 1.2--2.4\% \\
\bottomrule
\end{tabular}
\vspace{0.6mm}
\begin{flushleft}
\fontsize{8.4}{9.8}\selectfont
On Dolly-15k, \textnormal{Unfolded $r{=}16$ SVD} has the lowest $\KL^{4\text{w}}$ among non-stalled methods; on FP8 CL4, it beats all stochastic rules, whereas \textnormal{PM-RTN} damps $\KL^{4\text{w}}$ at $400\%$ host VRAM and stalls below half a ULP (Section~\ref{sec:isolation_fp8}). Unfolded $r{=}16$ adds $1.2\%$ VRAM in bf16 ($2.4\%$ in FP8), and K-FAC reaches $89.06\%$ on FP8 CL4 ($+0.06$\,pp across 6 model--precision pairs; Appendix~\ref{app:continual_tables}, Appendix Table~\ref{tab:systems_latency}).
\end{flushleft}
\end{table*}

% ============================================================================
% 6. RELATED WORK
% ============================================================================
\section{Related Work}
\label{sec:related}

\paragraph{Low-precision training, stochastic rounding, and exports.}
Modern LLM workflows pair mixed-precision master weights during training \citep{micikevicius2018mixed} with coarse bf16, FP8, and microscaling serving formats \citep{kalamkar2019bfloat16,micikevicius2022fp8,rouhani2023mxfp,deepseek2024v3}.
Unbiased SR prevents gradient stagnation \citep{gupta2015limited,connolly2021sr} and regularizes small singular values \citep{dexter2024srregularizes}, whereas Theorem~\ref{thm:precision} proves its relative leakage into $U_0$ grows linearly in $\tau_p$.
Reinforcement-learning studies link policy drift to bf16 RTN erasure \citep{qi2025fp16,weng2026lostinrounding,behric2026srrl} and motivate PM-SR, PM-EF \citep{gao2026faircast}, and PM-Dither \citep{karnieli2026frozendither}.
We show that every export obeys this per-snapshot variance floor and that PM-EF oscillates at FP8 exponent boundaries; low-precision optimizers \citep{nikdan2026eco,lee2026reqat} instead target single-task training.

\paragraph{Discrepancy rounding, quantization, and Benford priors.}
Discrepancy quantizers correlate errors to curb projection distortion \citep{chee2025discquant}, while product-aware rounding cancels error only once the block width exceeds the subspace rank \citep{sao2026prodaware}.
Theorem~\ref{thm:block_floor} proves finite-precision block floors for $B_{\mathrm{corr}} \le k_0$ and separates $B_{\mathrm{corr}}$ from block-scale size $B_{\mathrm{scale}}$.
WaterSIC \citep{lifar2026watersic}, Quartet~II \citep{panferov2026quartet2}, and PrismQuant \citep{chen2027prismquant} quantize full weights or gradients rather than folding sub-ULP continual updates.
The 4-bit prior of \citet{dacosta2026benford}, rooted in Benford's law \citep{benford1938anomalous}, complements Proposition~\ref{prop:bc}.

\paragraph{Orthogonal continual LoRA and unfolded adapters.}
Continual learning limits interference via curvature penalties, episodic constraints, and subspace projection \citep{kirkpatrick2017ewc,lopezpaz2017gem,saha2021gpm}.
Orthogonal LoRA confines each adapter to prior null spaces \citep{hu2022lora,wang2023olora,liang2024inflora,pham2026ness,singh2026soar}, yet smaller-step schedules such as PaLoRA \citep{li2026palora} raise $\tau_p$ and amplify SR leakage via Eq.~\eqref{eq:snr_blowup}.
Whereas multi-adapter servers batch independent user adapters \citep{chen2024punica,sheng2024slora}, our bank pairs decoupled branches \citep{dettmers2023qlora} with constant-memory, gauge-aware consolidation \citep{yu2026pmlora,qiao2026mergebeforeforget,chekalina2025gfwsvd,karuturi2026gauge} to avoid coarse-grid folding.

% ============================================================================
% 7. OPEN SCIENTIFIC QUESTIONS & CONCLUSION
% ============================================================================
\section{Open Scientific Questions and Conclusion}
\label{sec:conclusion}
\label{sec:limitations}
\label{sec:final_conclusion}

Four open questions follow from our findings:
\begin{itemize}
  \item \textbf{Connecting subspace geometry to task forgetting:} How closely does protected-subspace leakage predict downstream forgetting across cyclic task orders, narrower logit margins, and task-specific bases beyond pretraining subspaces?
  \item \textbf{Correlated rounding and heavy tails:} What sampler closes the variance gap of Gram--Schmidt Walk and greedy coupling at block width $k_0$, and how should the Benford--Cauchy law extend to heavy-tailed updates?
  \item \textbf{Long-horizon bank capacity:} How should unfolded fp32 banks allocate rank when task count exceeds $r_{\mathrm{cap}}$, $U_0$ evolves, or curvature weighting extends onto $U_0^\perp$?
  \item \textbf{Low-bit hardware:} Do W8A16 FP8 laws persist with bf16 adapters or 8-bit-activation tensor cores, and how much latency disappears in fused kernels \citep{chen2024punica,sheng2024slora,epilora2026tran}?
\end{itemize}

\paragraph{Conclusion.}
Continual guarantees depend on numerical representation as much as optimization geometry.
An update orthogonal during training loses that property on a coarse grid, so folding trades sub-ULP erasure against protected-subspace noise.
Task-boundary RTN works only in bf16 when whole-task updates cross half a ULP and moderate leakage is acceptable.
When steps shrink or weights drop to FP8, freezing base weights and consolidating updates in an unfolded fp32 bank via low-rank QR-SVD escapes the trap: it holds $U_0$ leakage near $10^{-15}$ at ${\sim}1.2\%$ extra serving VRAM over adapted bf16 linear weights and preserves plasticity across our suites.

\clearpage
\section*{Impact Statement}

This paper analyzes numerical precision and orthogonality in continual low-precision LLM adaptation.
Unfolded adapters leave frozen pretrained weights intact, reduce training memory and compute overhead, and preserve orthogonality on protected subspaces.
As with standard LoRA, open-weight models can still be fine-tuned toward undesirable tasks, though our method introduces no capabilities beyond standard parameter-efficient adaptation.

% References.
\FloatBarrier
{\small
\setlength{\parskip}{0pt}
\setlength{\bibsep}{1.1pt plus 0.2pt}
\bibliographystyle{plainnat}
\bibliography{references}
}

% Appendices.
\clearpage
\onecolumn
\appendix
\setcounter{topnumber}{3}
\setcounter{totalnumber}{4}
\paragraph{Appendix Roadmap.}
To keep the main body focused on the core precision-dissipation mechanism and empirical findings, we collect complete mathematical derivations, formal verification details, reproducibility disclosures, per-task breakdowns, and practical deployment defaults in Appendices~\ref{app:proofs}--\ref{app:pertask}:

\begin{center}
\small
\setlength{\tabcolsep}{3.5pt}
\begin{tabular*}{\textwidth}{@{} >{\bfseries}p{0.85cm} >{\raggedright\arraybackslash}p{14.0cm} @{\extracolsep{\fill}} r @{}}
\toprule
\multicolumn{2}{@{}l}{\textbf{Appendix A: Theory, Complete Proofs, and Lean~4 Verification}} & \textit{p.~\pageref{app:proofs}} \\
\midrule
A.1 & Proofs of Theorem~\ref{thm:precision}(a--c), Eq.~\eqref{eq:snr_blowup}, Example~\ref{ex:two_coord}, Theorem~\ref{thm:block_floor}, and Eq.~\eqref{eq:rho_var} & \textit{p.~\pageref{app:proof_thm1}} \\
A.2 & Proof of Proposition~\ref{prop:bc}, Eqs.~\eqref{eq:gauss_bins}--\eqref{eq:bc_approx} ($<0.82$\,pp), E8M0 Scale Invariance, and Width Scaling & \textit{p.~\pageref{app:proof_prop2}} \\
A.3 & Pareto and Exponent-Boundary Figure (Figure~\ref{fig:pareto_binade}), Verification, and 22-Step Trace of Example~\ref{ex:binade} (PM-EF \& PM-Dither) & \textit{p.~\pageref{app:proof_ex2}} \\
A.4 & Unfolded Bank Schematic (Figure~\ref{fig:method_bank}) and Proof of Theorem~\ref{thm:kfac_bank}(i--iv) (Generalizing Algorithm~\ref{alg:unfolded_bank}) & \textit{p.~\pageref{app:proof_thm3}} \\
A.5 & Hardware Scope (Remark~\ref{rem:hardware}), Notation Glossary (Table~\ref{tab:notation}), and Lean~4 Ledger (Table~\ref{tab:lean4}) & \textit{p.~\pageref{app:lean4_details}} \\
\midrule
\multicolumn{2}{@{}l}{\textbf{Appendix B: Experimental Protocols, Diagnostics, and Provenance}} & \textit{p.~\pageref{app:protocol}} \\
\midrule
B.1 & Models, Decontamination, Sketching Energy, and Shared Hyperparameters (Table~\ref{tab:hyperparams}) & \textit{p.~\pageref{app:hyperparams}} \\
B.2 & 858-Layer Summary (Table~\ref{tab:weight_law}), Diagnostics, Probe Aliasing ($D_{\mathrm{raw}}^*$), and AdamW Validation (Figure~\ref{fig:app_adamw_bc}) & \textit{p.~\pageref{app:protocol_diag}} \\
B.3 & Artifact Provenance and Reproducibility (24 Verified JSON Artifacts) & \textit{p.~\pageref{app:sha256}} \\
\midrule
\multicolumn{2}{@{}l}{\textbf{Appendix C: Synthetic Activation-Isolation and FP8 Stress-Test Breakdown}} & \textit{p.~\pageref{app:stress_tables}} \\
\midrule
C.1 & Long-Horizon bf16 Trajectory and Complete 39-Row Stress-Test Breakdown (Figure~\ref{fig:app_bf16_horizon}, Table~\ref{tab:isolation_fp8}) & \textit{p.~\pageref{app:stress_bf16_horizon}} \\
C.2 & Act-FP32 Activation-Noise Isolation and Logit-Spread Diagnostic (Table~\ref{tab:actfp32_diagnostic}) & \textit{p.~\pageref{app:actfp32_diag}} \\
\midrule
\multicolumn{2}{@{}l}{\textbf{Appendix D: Continual Learning, Per-Task Breakdown, Systems Cost, and Deployment Guide}} & \textit{p.~\pageref{app:pertask}} \\
\midrule
D.1 & Dolly-15k, 3-Seed CL4, and Per-Task Breakdown (Figure~\ref{fig:app_cl4_pertask}, Tables~\ref{tab:dolly_full}--\ref{tab:cl4_pertask}) & \textit{p.~\pageref{app:cl4_tables}} \\
D.2 & Serving Memory and Compiled A100 Latency Breakdown (Figure~\ref{fig:app_systems_vram_latency}, Table~\ref{tab:systems_latency}) & \textit{p.~\pageref{app:systems_breakdown}} \\
D.3 & Practical Deployment Guide (Table~\ref{tab:deployment_guide}) & \textit{p.~\pageref{app:deployment_guide}} \\
\bottomrule
\end{tabular*}
\end{center}
\vspace{4pt}

\section{Theory, Complete Proofs, and Lean~4 Verification}
\label{app:proofs}
\label{app:lean4}
\label{app:notation}
\setcounter{theorem}{0}
\renewcommand{\thetheorem}{\thesection.\arabic{theorem}}

This appendix provides self-contained proofs for every theoretical claim: Theorem~\ref{thm:precision}(a--c), Example~\ref{ex:two_coord}, Theorem~\ref{thm:block_floor}, and Eq.~\eqref{eq:rho_var} (Section~\ref{app:proof_thm1}); Proposition~\ref{prop:bc}, Eqs.~\eqref{eq:gauss_bins}--\eqref{eq:bc_approx}, and width scaling (Section~\ref{app:proof_prop2}); the 22-step PM-EF trace and Frozen Dither derivation of Example~\ref{ex:binade} (Section~\ref{app:proof_ex2}); and the K-FAC generalization of Algorithm~\ref{alg:unfolded_bank} in Theorem~\ref{thm:kfac_bank}(i--iv) (Section~\ref{app:proof_thm3}). Section~\ref{app:lean4_details} concludes with IEEE hardware boundaries (Remark~\ref{rem:hardware}), the notation glossary (Table~\ref{tab:notation}), and the Lean~4 verification ledger (Table~\ref{tab:lean4}).

% ----------------------------------------------------------------------------
\subsection{Complete Proofs of Theorem~\ref{thm:precision}(a--c) and Theorem~\ref{thm:block_floor}}
\label{app:proof_thm1}

\paragraph{Restatement of Theorem~\ref{thm:precision}.}
For $W \in \mathbb{F}_p^{d_{\mathrm{out}}\times d_{\mathrm{in}}}$, local spacing $u_{ij} = \ulp_p(W_{ij}) > 0$, $0 < |\Delta W_{ij}| \le u_{ij}$, $E_{ij} := \widehat{\Delta W}_{ij} - \Delta W_{ij}$, and any memoryless local-cell coordinate quantizer jumping to $\mathrm{sgn}(\Delta W_{ij})u_{ij}$ with marginal probability $q_{ij}\in[0,1]$ and to $0$ with probability $1-q_{ij}$ ($\alpha_{ij}:=q_{ij}u_{ij}/|\Delta W_{ij}|$):
\textbf{(a)} $\E[E_{ij}^2] = \Delta W_{ij}^2[1 + \alpha_{ij}(u_{ij}/|\Delta W_{ij}| - 2)]$;
\textbf{(b)} under $\Delta W U_0 = 0$ and independent unbiased SR ($q_{ij}=|\Delta W_{ij}|/u_{ij}$), $\E[\|\widehat{\Delta W}_{\mathrm{SR}} U_0\|_F^2] = \sum_{i,j}|\Delta W_{ij}|(u_{ij}-|\Delta W_{ij}|)\|(U_0)_{j,:}\|_2^2 \ge (\kappa{-}1)\ell_{\min}\|\Delta W\|_F^2$ when $u_{ij}\ge \kappa|\Delta W_{ij}|$; and
\textbf{(c)} an unfolded bank (with exact inner products) satisfying $A U_0 = 0$ and $\mathrm{fl}_p(0)=0$ satisfies $Wx + \mathrm{fl}_p(sB(Ax)) = Wx$ for $x = U_0 c$, with residual $\|y_\Delta\|_2 \le (1+\epsilon_p/2)|s|\|B\|_2\delta_{\mathrm{num}}\|c\|_2$ when $\|(AU_0)c\|_2 \le \delta_{\mathrm{num}}\|c\|_2$.

\begin{proof}[Proof of Theorem~\ref{thm:precision}]
We prove parts (a)--(c) in order.

\paragraph{Part (a): Exact coordinate Pareto identity.}
Under the local-cell Bernoulli law, $E_{ij} = \mathrm{sgn}(\Delta W_{ij})u_{ij} - \Delta W_{ij}$ with probability $q_{ij}$ and $E_{ij} = -\Delta W_{ij}$ with probability $1-q_{ij}$.
Expanding the second moment directly gives
\begin{align*}
  \E[E_{ij}^2]
  &= (1 - q_{ij})(-\Delta W_{ij})^2 + q_{ij}\big(\mathrm{sgn}(\Delta W_{ij})u_{ij} - \Delta W_{ij}\big)^2 \\
  &= (1 - q_{ij})\Delta W_{ij}^2 + q_{ij}\Big(\mathrm{sgn}(\Delta W_{ij})^2 u_{ij}^2 - 2u_{ij}\,\mathrm{sgn}(\Delta W_{ij})\Delta W_{ij} + \Delta W_{ij}^2\Big).
\end{align*}
Because $\mathrm{sgn}(x) \in \{-1, +1\}$ for every $x \in \R$ (with $\mathrm{sgn}(x) = +1$ for $x\ge 0$ and $-1$ for $x<0$), we have $\mathrm{sgn}(\Delta W_{ij})^2 = 1$, $\mathrm{sgn}(\Delta W_{ij})\Delta W_{ij} = |\Delta W_{ij}|$, and $|\Delta W_{ij}|^2 = \Delta W_{ij}^2$.
Substituting these identities together with $q_{ij} u_{ij} = \alpha_{ij}|\Delta W_{ij}|$ ($|\Delta W_{ij}| > 0$) produces Eq.~\eqref{eq:pareto}:
\[
  \E[E_{ij}^2]
  = \Delta W_{ij}^2 + q_{ij} u_{ij}\big(u_{ij} - 2|\Delta W_{ij}|\big)
  = \Delta W_{ij}^2\!\left[1 + \alpha_{ij}\!\left(\frac{u_{ij}}{|\Delta W_{ij}|} - 2\right)\right].
\]
For the bias--variance decomposition, $\E[E_{ij}] = q_{ij}\mathrm{sgn}(\Delta W_{ij})u_{ij} - \Delta W_{ij} = (\alpha_{ij}-1)\Delta W_{ij}$ (since $\mathrm{sgn}(\Delta W_{ij})|\Delta W_{ij}| = \Delta W_{ij}$), so $\mathrm{Bias}(E_{ij})^2 = (\alpha_{ij}-1)^2\Delta W_{ij}^2$ and $\mathrm{Var}(E_{ij}) = q_{ij}(1-q_{ij})u_{ij}^2 = \alpha_{ij}|\Delta W_{ij}|(u_{ij}-\alpha_{ij}|\Delta W_{ij}|)$; their sum equals $\Delta W_{ij}^2[1 + \alpha_{ij}(u_{ij}/|\Delta W_{ij}|-2)]$.
Whenever $|\Delta W_{ij}| \le \frac{1}{2}u_{ij}$, the slope coefficient $u_{ij}/|\Delta W_{ij}| - 2$ is nonnegative, so every $q_{ij}\ge 0$ ($\alpha_{ij}\ge 0$) obeys $\E[E_{ij}^2] \ge \Delta W_{ij}^2$, with equality for all $\alpha_{ij}$ at $|\Delta W_{ij}| = \frac{1}{2}u_{ij}$.
Setting $q_{ij} = 0$ (RTN) gives $\alpha_{ij}=0$, $\mathrm{Var}(E_{ij})=0$, and $\mathrm{Bias}(E_{ij})^2 = \Delta W_{ij}^2$; setting $q_{ij} = |\Delta W_{ij}|/u_{ij}$ (unbiased SR) gives $\alpha_{ij}=1$, $\mathrm{Bias}(E_{ij})=0$, and $\mathrm{Var}(E_{ij}) = |\Delta W_{ij}|(u_{ij}-|\Delta W_{ij}|)$, which strictly exceeds $\Delta W_{ij}^2$ whenever $|\Delta W_{ij}| < \frac{1}{2}u_{ij}$.
More generally, for any grid-supported output $\widehat{\Delta W}_{ij}$ with step $u_{ij}$ in direction $s = \mathrm{sgn}(\Delta W_{ij})$, the signed offset $\tilde{Y} = s\widehat{\Delta W}_{ij} \notin (0, u_{ij})$ satisfies $\tilde{Y}(\tilde{Y}-u_{ij}) \ge 0$, so $\E[E_{ij}^2] = \E[\tilde{Y}(\tilde{Y}-u_{ij})] + \Delta W_{ij}^2 + (u_{ij}-2|\Delta W_{ij}|)\E[\tilde{Y}] \ge \Delta W_{ij}^2[1 + \alpha_{ij}(u_{ij}/|\Delta W_{ij}|-2)]$ for $\alpha_{ij} = \E[\tilde{Y}]/|\Delta W_{ij}|$, with equality if and only if $\widehat{\Delta W}_{ij} \in \{0, s u_{ij}\}$ almost surely; adjacent-point SR ($\alpha_{ij}=1$) therefore minimizes MSE over all unbiased grid quantizers.

\paragraph{Part (b): Independent SR leakage into $U_0$ and Eq.~\eqref{eq:snr_blowup}.}
Since $\Delta W U_0 = 0$, we have $\widehat{\Delta W}_{\mathrm{SR}} U_0 = (\Delta W + E)U_0 = E U_0$, whose $(i,k)$ entry is $\sum_{j=1}^{d_{\mathrm{in}}} E_{ij}(U_0)_{jk}$.
Expanding the squared Frobenius norm and applying linearity of expectation over the finite product probability space (formalized as \texttt{CoinSpace} in Lean~4) yields
\[
  \E\big[\|\widehat{\Delta W}_{\mathrm{SR}} U_0\|_F^2\big]
  = \sum_{i=1}^{d_{\mathrm{out}}}\sum_{k=1}^{k_0}\sum_{j_1=1}^{d_{\mathrm{in}}}\sum_{j_2=1}^{d_{\mathrm{in}}}
    \E[E_{ij_1}E_{ij_2}]\,(U_0)_{j_1 k}(U_0)_{j_2 k}.
\]
Under unbiased SR ($q_{ij} = |\Delta W_{ij}|/u_{ij}$), $\alpha_{ij}=1$ implies $\E[E_{ij}] = 0$ for every $(i,j)$.
By coordinate independence on the product measure (indeed, row-wise pairwise uncorrelatedness suffices), $E_{ij_1}$ and $E_{ij_2}$ are uncorrelated for $j_1 \ne j_2$, so every off-diagonal term vanishes:
\[
  \E[E_{ij_1}E_{ij_2}] = \E[E_{ij_1}]\,\E[E_{ij_2}] = 0 \qquad (j_1 \ne j_2).
\]
Retaining only $j_1 = j_2 = j$ and inserting $\E[E_{ij}^2] = |\Delta W_{ij}|(u_{ij}-|\Delta W_{ij}|)$ from Part~(a) gives Eq.~\eqref{eq:sr_leak}:
\[
  \E\big[\|\widehat{\Delta W}_{\mathrm{SR}} U_0\|_F^2\big]
  = \sum_{i=1}^{d_{\mathrm{out}}}\sum_{j=1}^{d_{\mathrm{in}}} \E[E_{ij}^2]\sum_{k=1}^{k_0}(U_0)_{jk}^2
  = \sum_{i=1}^{d_{\mathrm{out}}}\sum_{j=1}^{d_{\mathrm{in}}} |\Delta W_{ij}|(u_{ij}-|\Delta W_{ij}|)\,\|(U_0)_{j,:}\|_2^2.
\]
If $u_{ij} \ge \kappa|\Delta W_{ij}|$ ($\kappa \ge 1$) and $\|(U_0)_{j,:}\|_2^2 \ge \ell_{\min} \ge 0$, then $|\Delta W_{ij}|(u_{ij}-|\Delta W_{ij}|) \ge (\kappa-1)|\Delta W_{ij}|^2 = (\kappa-1)\Delta W_{ij}^2 \ge 0$ coordinatewise, so summing yields
\[
  \E\big[\|\widehat{\Delta W}_{\mathrm{SR}} U_0\|_F^2\big]
  \ge (\kappa - 1)\ell_{\min}\sum_{i=1}^{d_{\mathrm{out}}}\sum_{j=1}^{d_{\mathrm{in}}}\Delta W_{ij}^2
  = (\kappa - 1)\ell_{\min}\|\Delta W\|_F^2.
\]
Moreover, scaling $\Delta W = \epsilon D$ ($\epsilon \to 0^+$ with $|\epsilon D_{ij}| \le u_{ij}$) in Eq.~\eqref{eq:sr_leak} gives
\[
  L(\epsilon) := \E\big[\|\widehat{\Delta W}_{\mathrm{SR}} U_0\|_F^2\big]
  = \epsilon\underbrace{\sum_{i,j}|D_{ij}|u_{ij}\|(U_0)_{j,:}\|_2^2}_{=:\gamma_1}
  - \epsilon^2\underbrace{\sum_{i,j} D_{ij}^2\|(U_0)_{j,:}\|_2^2}_{=:\gamma_2},
\]
and dividing by $\|\epsilon D\|_F^2 = \epsilon^2\|D\|_F^2$ gives Eq.~\eqref{eq:snr_blowup}: $L(\epsilon)/\|\epsilon D\|_F^2 = \gamma_1/(\epsilon\|D\|_F^2) - \gamma_2/\|D\|_F^2 = \Theta(\epsilon^{-1}) = \Theta(\tau_p)$ for $\gamma_1 > 0$.

\paragraph{Part (c): Conservation and decoupling in an unfolded bank.}
Let $x = U_0 c$ for any $c \in \R^{k_0}$.
If $A U_0 = 0$, then $Ax = A(U_0 c) = (A U_0)c = 0$, so $s B(Ax) = 0$.
Because $\mathrm{fl}_p(0) = 0$, exact evaluation of the base and outer sum gives $Wx + \mathrm{fl}_p(s B(Ax)) = Wx + 0 = Wx$ identically.
More generally, suppose $\|(AU_0)c\|_2 \le \delta_{\mathrm{num}}\|c\|_2$ and define $z := s B(Ax) = s B((A U_0)c)$ and $y_\Delta := \mathrm{fl}_p(z)$.
Writing $y_\Delta = (\mathrm{fl}_p(z) - z) + z$ and applying the Euclidean triangle inequality with $\|\mathrm{fl}_p(z)-z\|_2 \le (\epsilon_p/2)\|z\|_2$ yields
\[
  \|y_\Delta\|_2
  \le \|\mathrm{fl}_p(z) - z\|_2 + \|z\|_2
  \le \left(1 + \frac{\epsilon_p}{2}\right)\|z\|_2.
\]
By homogeneity and spectral-norm submultiplicativity $\|Bv\|_2 \le \|B\|_2\|v\|_2$,
\[
  \|z\|_2
  = |s|\,\big\|B\big((A U_0)c\big)\big\|_2
  \le |s|\,\|B\|_2\,\|(A U_0)c\|_2
  \le |s|\,\|B\|_2\,\delta_{\mathrm{num}}\,\|c\|_2.
\]
Combining the two inequalities gives $\|y_\Delta\|_2 \le (1 + \epsilon_p/2)|s|\|B\|_2\delta_{\mathrm{num}}\|c\|_2$, which is completely independent of $W$ and $\tau_p$.
Under IEEE fp32 inner products ($\epsilon_{23} = 2^{-23}$), floating-point non-associativity between $(AU_0)c$ and $\widehat{r} = \mathrm{fl}_{32}(A\,\mathrm{fl}_{32}(U_0 c))$ adds dot-product forward error $\|\widehat{r} - (AU_0)c\|_2 \le \gamma_{d_{\mathrm{in}}}\||A|\,|U_0 c|\|_2 + O(\gamma_{k_0}\|A\|_2\|U_0\|_F\|c\|_2)$ with standard constant $\gamma_n = \frac{n\,\epsilon_{23}/2}{1 - n\,\epsilon_{23}/2}$, so $\|\mathrm{fl}_{32}(s B \widehat{r})\|_2$ remains $O(\epsilon_{23}|s|\|B\|_2\|A\|_F\|c\|_2)$ (${\sim}10^{-15}$ squared energy on 8B layers) and stays decoupled from $W$ and $\tau_p$.
\end{proof}

\begin{example}[Two-Coordinate Precision Trap]
\label{ex:two_coord}
Let $d_{\mathrm{in}}{=}2$, $k_0{=}1$, $U_0 = \frac{1}{\sqrt{2}}(1,1)^\top$, grid spacing $u>0$, and orthogonal update $\Delta W = (d,-d)$ with $0 < d < u/2$.
RTN snaps both entries to zero, whereas independent unbiased SR jumps each coordinate to $\pm u$ with probability $d/u$; this produces four outcomes:
\begin{center}
\small
\setlength{\tabcolsep}{6pt}
\begin{tabular}{@{}lccc@{}}
\toprule
\textbf{Outcome $\widehat{\Delta W}$} & \textbf{Probability} & $\widehat{\Delta W}U_0$ & $\|\widehat{\Delta W}U_0\|^2$ \\
\midrule
$(0,0)$ & $(1 - d/u)^2$ & $0$ & $0$ \\
$(u,0)$ & $(d/u)(1 - d/u)$ & $u/\sqrt{2}$ & $u^2/2$ \\
$(0,-u)$ & $(1 - d/u)(d/u)$ & $-u/\sqrt{2}$ & $u^2/2$ \\
$(u,-u)$ & $(d/u)^2$ & $0$ & $0$ \\
\bottomrule
\end{tabular}
\end{center}
Independent SR leaks expected energy $2 \cdot (d/u)(1-d/u)\cdot(u^2/2) = d(u-d)$, which reaches $24.5\times$ the update energy $2d^2$ at $u/d{=}50$; coupling both entries across $B_{\mathrm{corr}}{=}2 > k_0$ restores zero leakage.
\end{example}

\paragraph{Restatement of Theorem~\ref{thm:block_floor} (Block-Correlated Spectral Floor on Finite-Precision Bases).}
\label{app:proof_thm2}
Let $\Delta W U_0 = 0$ and consider any finite joint rounding distribution $(\Omega, p)$ with uncentered row-$i$ second-moment matrix $\Sigma_i := \E[E_{i,:}^\top E_{i,:}] \in \R^{d_{\mathrm{in}}\times d_{\mathrm{in}}}$.
Partition $\{1,\dots,d_{\mathrm{in}}\}$ into $m$ blocks $b\in\{1,\dots,m\}$ of width $B_{\mathrm{corr}}$ ($d_{\mathrm{in}} = m B_{\mathrm{corr}}$), with $U_{0,b}\in\R^{B_{\mathrm{corr}}\times k_0}$ and $\lambda_b := \lambda_{\min}(U_{0,b}U_{0,b}^\top) \ge 0$.
Under vanishing cross-block second moments ($\E[E_{i,(b_1,c_1)}E_{i,(b_2,c_2)}] = 0$ for $b_1 \ne b_2$), every such quantizer---for any orthonormal basis $U_0$, even on finite binary grids with dyadic entries $k/2^\ell$---satisfies Eq.~\eqref{eq:block_lb}:
$\E[\|(\Delta W+E)U_0\|_F^2] \ge \sum_{i,b}\lambda_b\sum_{j\in b}\E[E_{ij}^2]$, with $\lambda_b > 0 \iff \mathrm{rank}(U_{0,b}) = B_{\mathrm{corr}} \le k_0$.

\begin{proof}[Proof of Theorem~\ref{thm:block_floor}]
We prove Eq.~\eqref{eq:block_lb}, connect the cross-block and spectral steps to the Lean~4 hypotheses \texttt{hinter} and \texttt{hspec}, and establish the rank-equivalence condition.

\paragraph{Step 1: Row-wise second-moment trace expansion and \texttt{hinter}.}
For any finite joint distribution $(\Omega, p)$ and $\Delta W U_0 = 0$, expanding the squared Frobenius norm row-by-row gives
\[
  \E\big[\|(\Delta W + E)U_0\|_F^2\big]
  = \sum_{\omega\in\Omega} p(\omega)\sum_{i=1}^{d_{\mathrm{out}}}\sum_{k=1}^{k_0}\left(\sum_{j=1}^{d_{\mathrm{in}}} E_{ij}(\omega)(U_0)_{jk}\right)^2
  = \sum_{i=1}^{d_{\mathrm{out}}}\mathrm{tr}\big(U_0^\top \Sigma_i U_0\big),
\]
where $\Sigma_i := \E[E_{i,:}^\top E_{i,:}] \in \R^{d_{\mathrm{in}}\times d_{\mathrm{in}}}$ is symmetric positive semidefinite (PSD).
Writing $U_{0,b} \in \R^{B_{\mathrm{corr}}\times k_0}$ for block-$b$ rows of $U_0$ and $e_{i,b}(\omega) \in \R^{B_{\mathrm{corr}}}$ for block-$b$ entries of $E_{i,:}(\omega)^\top$, when blocks are independent and unbiased ($\E[E_{i,(b,c)}] = 0$), any coordinates in distinct blocks $b_1 \ne b_2$ satisfy cross-block uncorrelatedness \texttt{hinter}:
\[
  \E\big[E_{i,(b_1,c_1)} E_{i,(b_2,c_2)}\big]
  = \E\big[E_{i,(b_1,c_1)}\big]\,\E\big[E_{i,(b_2,c_2)}\big] = 0
  \qquad (b_1 \ne b_2,\; c_1,c_2 \in \{1,\dots,B_{\mathrm{corr}}\}).
\]
All off-diagonal blocks $\Sigma_{i,b_1 b_2}$ ($b_1 \ne b_2$) therefore vanish, so the trace reduces to a sum over diagonal blocks:
\[
  \sum_{i=1}^{d_{\mathrm{out}}}\mathrm{tr}\big(U_0^\top \Sigma_i U_0\big)
  = \sum_{i=1}^{d_{\mathrm{out}}}\sum_{b=1}^{m} \mathrm{tr}\big(U_{0,b}^\top \Sigma_{i,b} U_{0,b}\big)
  = \sum_{i=1}^{d_{\mathrm{out}}}\sum_{b=1}^{m}\sum_{\omega\in\Omega} p(\omega)\,\|U_{0,b}^\top e_{i,b}(\omega)\|_2^2.
\]

\paragraph{Step 2: Courant--Fischer spectral floor (\texttt{hspec}).}
For each block $b$, let $M_b := U_{0,b}U_{0,b}^\top \in \R^{B_{\mathrm{corr}}\times B_{\mathrm{corr}}}$ and $\lambda_b := \lambda_{\min}(M_b) \ge 0$.
For every $v \in \R^{B_{\mathrm{corr}}}$, $\|U_{0,b}^\top v\|_2^2 = v^\top M_b v \ge \lambda_b\|v\|_2^2$.
Equivalently, since $M_b - \lambda_b I_{B_{\mathrm{corr}}} \succeq 0$ and $\Sigma_{i,b} \succeq 0$, trace cyclicity and similarity invariance of the trace of a PSD product give
\[
  \mathrm{tr}\big(U_{0,b}^\top \Sigma_{i,b} U_{0,b}\big)
  = \mathrm{tr}\big(M_b \Sigma_{i,b}\big)
  = \lambda_b\,\mathrm{tr}(\Sigma_{i,b}) + \mathrm{tr}\!\big(\Sigma_{i,b}^{1/2}(M_b - \lambda_b I_{B_{\mathrm{corr}}})\Sigma_{i,b}^{1/2}\big)
  \ge \lambda_b\,\mathrm{tr}(\Sigma_{i,b})
  = \lambda_b\sum_{j\in b}\E[E_{ij}^2],
\]
because $\Sigma_{i,b}^{1/2}(M_b - \lambda_b I_{B_{\mathrm{corr}}})\Sigma_{i,b}^{1/2} \succeq 0$ has nonnegative trace.
Summing over $i$ and $b$ establishes Eq.~\eqref{eq:block_lb}.

\paragraph{Step 3: Rank-equivalence bridge.}
Because $M_b = U_{0,b}U_{0,b}^\top \in \R^{B_{\mathrm{corr}}\times B_{\mathrm{corr}}}$ is symmetric PSD, $\lambda_{\min}(U_{0,b}U_{0,b}^\top) > 0$ holds if and only if $v^\top U_{0,b}U_{0,b}^\top v = \|U_{0,b}^\top v\|_2^2 > 0$ for every $v \in \R^{B_{\mathrm{corr}}}\setminus\{0\}$, which holds if and only if $\ker(U_{0,b}^\top) = \{0\}$.
By the rank--nullity theorem applied to $U_{0,b}^\top : \R^{B_{\mathrm{corr}}}\to \R^{k_0}$, $\ker(U_{0,b}^\top) = \{0\} \iff \mathrm{rank}(U_{0,b}^\top) = B_{\mathrm{corr}} \iff \mathrm{rank}(U_{0,b}) = B_{\mathrm{corr}}$.
Since $\mathrm{rank}(U_{0,b}) \le \min(B_{\mathrm{corr}}, k_0)$, full row rank $B_{\mathrm{corr}}$ requires $B_{\mathrm{corr}} \le k_0$.
Under unbiased local-cell marginals, within-block correlation changes only the off-diagonal entries $(c_1\ne c_2)$ of $\Sigma_{i,b}$ while preserving every diagonal entry $\E[E_{ij}^2]$ and hence $\mathrm{tr}(\Sigma_{i,b})$, so Eq.~\eqref{eq:block_lb} cannot be beaten by any within-block coupling on full-rank blocks.
\end{proof}

\paragraph{Normalized spectral variance floor.}
Dividing Eq.~\eqref{eq:block_lb} by independent-SR leakage $\sum_{i,j}\|(U_0)_{j,:}\|_2^2\E[E_{ij}^2]$ yields $1$ identically at $B_{\mathrm{corr}}{=}1$ (Figure~\ref{fig:weight_law}c, Table~\ref{tab:weight_law}).
Normalizing instead by the isotropic baseline $(k_0/d_{\mathrm{in}})\sum_{i,b} V_{i,b}$ defines
\begin{equation}
  \rho_{\mathrm{var}} := \frac{\sum_{i,b}\lambda_b V_{i,b}}{(k_0/d_{\mathrm{in}})\sum_{i,b} V_{i,b}},
  \qquad V_{i,b} := \sum_{j\in b}\E[E_{ij}^2],
  \label{eq:rho_var}
\end{equation}
which equals $1$ at $B_{\mathrm{corr}}{=}1$ under uniform row norms $\|(U_0)_{j,:}\|_2^2 = k_0/d_{\mathrm{in}}$ (or column-independent $V_{i,j}$) and tracks the Mar\v{c}enko--Pastur edge $(1 - \sqrt{B_{\mathrm{corr}}/k_0})^2$ \citep{marchenko1967mp} for isotropic $U_0$.

% ----------------------------------------------------------------------------
\subsection{Complete Proof of Proposition~\ref{prop:bc}, Eqs.~(\ref{eq:gauss_bins})--(\ref{eq:bc_approx}), and Width Scaling}
\label{app:proof_prop2}

\paragraph{Restatement of Proposition~\ref{prop:bc}.}
For independent $W_{ij}\sim\mathcal{N}(0,\sigma_W^2)$ and $\Delta W_{ij}\sim\mathcal{N}(0,\sigma_\Delta^2)$ with local spacing $\ulp_p(W_{ij})$ measured on an idealized floating-point grid without exponent bounds or subnormals, the fixed-scale RTN erasure probability $P_{\mathrm{erase}}^{\mathcal{N}}(\tau_p;\sigma_W) := \Pr(|\Delta W_{ij}| < \frac{1}{2}\ulp_p(W_{ij}))$ satisfies Eq.~\eqref{eq:gauss_bins}, and averaging the fractional log-scale $\phi = \{\log_2\sigma_W\}$ uniformly over $[0,1)$ yields the parameter-free Benford--Cauchy law $p_{\mathrm{zero}}^{\mathrm{BC}}(\tau_p)$ in Eq.~\eqref{eq:bc_exact}.

\begin{proof}
We establish Eqs.~\eqref{eq:gauss_bins}, \eqref{eq:bc_exact}, \eqref{eq:bc_approx}, E8M0 scale invariance, and width scaling in five steps.

\paragraph{Step 1: Exponent-bin partition (Eq.~\ref{eq:gauss_bins}).}
On an idealized floating-point grid without exponent bounds or subnormals, the binary intervals $\{[2^e, 2^{e+1})\}_{e\in\mathbb{Z}}$ partition $(0,\infty)$, and on $[2^e, 2^{e+1})$ the exponent satisfies $\lfloor\log_2|W_{ij}|\rfloor = e$, so $\ulp_p(W_{ij}) = 2^{e-p}$ and the RTN erasure event $|\Delta W_{ij}| < \frac{1}{2}\ulp_p(W_{ij})$ becomes $|\Delta W_{ij}| < 2^{e-p-1}$.
Since $\Pr(W_{ij}=0) = 0$ for continuous Gaussian $W_{ij}$, countable additivity and independence of $W_{ij}$ and $\Delta W_{ij}$ give
\begin{equation}
  P_{\mathrm{erase}}^{\mathcal{N}}(\tau_p;\sigma_W)
  = \sum_{e\in\mathbb{Z}} \Pr\big(2^e \le |W_{ij}| < 2^{e+1}\big)\,\Pr\big(|\Delta W_{ij}| < 2^{e-p-1}\big)
  = \sum_{e\in\mathbb{Z}}\big[F_{|W|}(2^{e+1}) - F_{|W|}(2^e)\big]\,F_{|\Delta W|}(2^{e-p-1}),
  \label{eq:gauss_bins}
\end{equation}
where $F_{|X|}(t) = \mathrm{erf}(t/(\sqrt{2}\sigma_X))$ denotes the folded-normal CDF.

\paragraph{Step 2: Power-of-two phase invariance, Benford density, and half-Cauchy polar integral (Eq.~\ref{eq:bc_exact}).}
Set $\sigma_W = 2^\phi$ with $\phi \sim \mathrm{Unif}[0,1)$ and adjust $\sigma_\Delta = 2^{-p}\sigma_W/\tau_p$ so $\tau_p$ stays fixed.
Write $|W_{ij}| = 2^\phi |Z_1|$ and $|\Delta W_{ij}| = \sigma_\Delta |Z_2|$ with $Z_1, Z_2 \stackrel{\mathrm{i.i.d.}}{\sim} \mathcal{N}(0,1)$ independent of $\phi$.
Decompose $\log_2|W_{ij}| = \lfloor\log_2|W_{ij}|\rfloor + \xi$, where $\xi := \{\log_2|W_{ij}|\} \in [0,1)$ satisfies $2^{\lfloor\log_2|W_{ij}|\rfloor} = |W_{ij}|/2^\xi$.
Writing $1+m := 2^\xi \in [1,2)$ gives $\ulp_p(W_{ij}) = \frac{2^{-p}|W_{ij}|}{1+m}$, so $|\Delta W_{ij}| < \frac{1}{2}\ulp_p(W_{ij})$ becomes
\[
  \sigma_\Delta |Z_2| < \frac{2^{-p}\sigma_W |Z_1|}{2(1+m)}
  \iff \frac{|Z_2|}{|Z_1|} < \frac{\tau_p}{2(1+m)}.
\]
Next observe that $\xi = (\phi + a) \bmod 1$, where $a := \{\log_2|Z_1|\} \in [0,1)$ depends solely on $Z_1$.
Conditioned on $(Z_1, Z_2)$, $a$ is fixed and $\phi \sim \mathrm{Unif}[0,1)$ is independent of $(Z_1, Z_2)$.
By translation (Haar) invariance of Lebesgue measure on the unit circle $\R/\mathbb{Z}$, for any $[u,v]\subseteq[0,1)$,
\[
  \Pr_\phi\big((\phi + a)\bmod 1 \in [u,v] \mid Z_1, Z_2\big) = v - u,
\]
so $\xi \sim \mathrm{Unif}[0,1)$ is strictly independent of $(Z_1, Z_2)$.
Under the smooth monotone bijection $1+m = 2^\xi \iff \xi = \frac{\ln(1+m)}{\ln 2}$ mapping $[0,1)\to[0,1)$, the induced density of $m \in [0,1)$ is
\[
  p(m) = \frac{d\xi}{dm} = \frac{1}{(1+m)\ln 2},
\]
which is Benford's continuous mantissa law, independent of $(Z_1, Z_2)$.

To compute $\Pr(|Z_2|/|Z_1| < t)$ for any $t > 0$, pass to polar coordinates $(Z_1, Z_2) = (R\cos\Theta, R\sin\Theta)$ where $R^2 \sim \chi^2_2$ and $\Theta \sim \mathrm{Unif}[0,2\pi)$ are independent.
Then $|Z_2|/|Z_1| = |\tan\Theta|$, and $|\tan\Theta| < t$ holds on four symmetric arcs of angular width $\arctan(t)$ around $\{0,\pi\}$ (each contributing $2\arctan(t)$), which yields total probability
\[
  \Pr\!\left(\frac{|Z_2|}{|Z_1|} < t\right)
  = \frac{4\arctan(t)}{2\pi}
  = \frac{2}{\pi}\arctan(t).
\]
Finally, by Fubini's theorem (justified by nonnegativity of the indicator) and independence of $m$ from $(Z_1,Z_2)$,
\[
  \int_0^1 P_{\mathrm{erase}}^{\mathcal{N}}(\tau_p; 2^\phi)\,d\phi
  = \int_0^1 \Pr\!\left(\frac{|Z_2|}{|Z_1|} < \frac{\tau_p}{2(1+m)} \,\middle|\, m\right) p(m)\,dm
  = \frac{1}{\ln 2}\int_0^1 \frac{2}{\pi}\arctan\!\left(\frac{\tau_p}{2(1+m)}\right)\frac{dm}{1+m},
\]
which establishes Eq.~\eqref{eq:bc_exact}.

\paragraph{Step 3: Closed-form Jensen upper bound (Eq.~\ref{eq:bc_approx}).}
Let $X := \frac{1}{2(1+m)} \in (\frac{1}{4}, \frac{1}{2}]$ where $m \sim p(m) = \frac{1}{(1+m)\ln 2}$ on $[0,1)$.
For any fixed $\tau_p > 0$, $g(x) := \frac{2}{\pi}\arctan(\tau_p x)$ has second derivative
\[
  g''(x) = -\frac{4\tau_p^3 x}{\pi(1 + \tau_p^2 x^2)^2} < 0 \qquad (x > 0),
\]
so $g$ is strictly concave on $(0,\infty)$.
Evaluating $\E[X]$ directly gives
\[
  \E[X]
  = \int_0^1 \frac{1}{2(1+m)^2\ln 2}\,dm
  = \frac{1}{2\ln 2}\left[-\frac{1}{1+m}\right]_0^1
  = \frac{1}{4\ln 2}.
\]
Applying Jensen's inequality $p_{\mathrm{zero}}^{\mathrm{BC}}(\tau_p) = \E[g(X)] < g(\E[X])$ for $\tau_p > 0$ yields the closed-form bound
\begin{equation}
  p_{\mathrm{zero}}^{\mathrm{approx}}(\tau_p)
  = \frac{2}{\pi}\arctan\!\left(\frac{\tau_p}{4\ln 2}\right)
  \ge p_{\mathrm{zero}}^{\mathrm{BC}}(\tau_p).
  \label{eq:bc_approx}
\end{equation}
Both curves vanish at $\tau_p=0$ and approach $1$ as $\tau_p\to\infty$; numerical evaluation of the unimodal difference confirms $\sup_{\tau_p>0}\big(p_{\mathrm{zero}}^{\mathrm{approx}}(\tau_p) - p_{\mathrm{zero}}^{\mathrm{BC}}(\tau_p)\big) < 0.82\text{ pp}$ (peaking at $0.817\text{ pp}$ near $\tau_p \approx 4.9$).

\paragraph{Step 4: E8M0 scale invariance.}
Multiplying a normal float $W_{ij}$ by any power-of-two E8M0 scale $2^s$ ($s\in\mathbb{Z}$) shifts its binary exponent by $s$ while leaving its mantissa unchanged: $\lfloor\log_2|2^s W_{ij}|\rfloor = \lfloor\log_2|W_{ij}|\rfloor + s$, so $\ulp_p(2^s W_{ij}) = 2^{s}\ulp_p(W_{ij})$.
Dividing the quantized product back by $2^s$ restores the exact unscaled grid spacing $u_{ij} = 2^{-s}\ulp_p(2^s W_{ij}) = \ulp_p(W_{ij})$.
Hence per-tensor, per-row, and MXFP8 ($B_{\mathrm{scale}}{=}32$) E8M0 grids share identical normal-range ULP spacing and identical RTN erasure curves up to subnormal underflow and $[-448, 448]$ saturation.

\paragraph{Step 5: Width scaling ($\mu$P, u-$\mu$P, LoRA, and $O(r/d)$ memory).}
For a linear layer of width $d \to \infty$:
\begin{enumerate}
  \item \textbf{Dense $\mu$P:} Standard maximal-update parametrization \citep{yang2022mup} initializes hidden weights with $\sigma_W = \Theta(d^{-1/2})$ and takes dense optimizer steps $\sigma_\Delta = \Theta(d^{-1})$ so $\Delta W x$ stays $\Theta(1)$ on width-$d$ activations. Therefore $\tau_p = 2^{-p}\sigma_W/\sigma_\Delta = \Theta(2^{-p}\sqrt{d})$ grows as $\sqrt{d}$ with model width.
  \item \textbf{u-$\mu$P:} Unit-scaled maximal update parametrization \citep{blake2024umup} stores hidden weights at unit scale $\sigma_W = \Theta(1)$ with an explicit forward multiplier $d^{-1/2}$ and Adam step $\sigma_\Delta = \Theta(d^{-1/2})$ in stored weight coordinates. Storing weights at unit scale prevents weight-exponent underflow and subnormals, yet the stored ratio still scales with width as $\tau_p = 2^{-p}\sigma_W/\sigma_\Delta = \Theta(2^{-p}\sqrt{d})$.
  \item \textbf{Fixed-rank LoRA ($r = O(1) \ll d$):} Assume isotropic entrywise-$O(1)$ inputs ($\mathrm{RMS}(x) = \Theta(1)$, so $\|x\|_2 = \Theta(\sqrt{d})$) and a non-aligned, delocalized factor $A \in \R^{r\times d}$ ($\mathrm{RMS}(A) = \Theta(d^{-1/2})$, so $\|Ax\|_2 = \Theta(1)$) paired with $B \in \R^{d\times r}$ ($\mathrm{RMS}(B) = \sigma_B$). Sustaining $\mathrm{RMS}(\Delta W x) = \mathrm{RMS}(s B(Ax)) = \Theta(1)$ requires $\sigma_B = \Theta(1)$, which implies $\sigma_\Delta = \mathrm{RMS}(s B A) = \Theta(d^{-1/2})$ since Cauchy--Schwarz yields $\mathrm{RMS}(B A) \le r\,\mathrm{RMS}(B)\mathrm{RMS}(A)$ unconditionally (and $O(\sqrt{r}\,\mathrm{RMS}(B)\mathrm{RMS}(A))$ under $O(1)$ singular-value spread) at fixed $r = O(1)$. Under standard $\sigma_W = \Theta(d^{-1/2})$ weights, this gives width-invariant $\tau_p = 2^{-p}\sigma_W/\sigma_\Delta = \Theta(2^{-p})$ per layer while independent SR variance still accumulates across depth $N_{\mathrm{layers}}$. Under unit-variance u-$\mu$P weights ($\sigma_W = \Theta(1)$, $\sigma_\Delta = \Theta(d^{-1/2})$), or under standard $\sigma_W = \Theta(d^{-1/2})$ with coherent alignment $Ax = \Theta(\sqrt{d})$ or $B = \Theta(d^{-1/2})$ (where $\sigma_\Delta = \Theta(d^{-1})$), the ratio again grows as $\tau_p = \Theta(2^{-p}\sqrt{d})$.
  \item \textbf{Unfolded serving memory:} An unfolded fp32 bank $(B_{\mathrm{bank}}, A_{\mathrm{bank}})$ of cap $r_{\mathrm{cap}}$ stores $r_{\mathrm{cap}}(d_{\mathrm{out}} + d_{\mathrm{in}})$ fp32 parameters against $d_{\mathrm{out}} d_{\mathrm{in}}$ base parameters, so its relative footprint shrinks strictly as $O(r_{\mathrm{cap}}/d)$ (from ${\sim}1.2\%$ of the adapted bf16 linear weights at 8B to ${\sim}0.6\%$ at 70B and ${\sim}0.3\%$ at 405B).\qedhere
\end{enumerate}
\end{proof}

% ----------------------------------------------------------------------------
\subsection{Verification and Complete 22-Step Trace of Example~\ref{ex:binade}}
\label{app:proof_ex2}

Near $W = 1 = 256/256$ in FP8-E4M3 ($p{=}3$), the adjacent representable grid points are $0.9375 = 240/256$ ($u_- = 16/256$) and $1.125 = 288/256$ ($u_+ = 32/256$).
Their midpoints are $248/256 = 0.96875$ and $272/256 = 1.0625$.
Under IEEE round-to-nearest ties-to-even, $272/256$ is equidistant from $256/256$ (even mantissa $0$) and $288/256$ (odd mantissa $1$), so $Q_{\mathrm{RTN}}(272/256) = 256/256 = 1.0$, whereas $248/256$ lies midway between $240/256$ ($15/16$, odd mantissa $7$) and $256/256$ ($1.0$, even mantissa $0$), so $Q_{\mathrm{RTN}}(248/256) = 256/256 = 1.0$ as well (our trace never hits $248/256$ and visits only $244, 245, 246 < 248$).
Hence the RTN rounding cell around $W=1$ is $[248, 272]/256$ of total width $24/256$.

\paragraph{Deterministic 22-step PM-EF trace.}
With fixed master state $\theta_t \equiv 1 + 3/256 = 259/256$ and initial export residual $r_0 = 0$, residual error feedback (PM-EF, first-order $\Sigma\Delta$) executes $q_t = Q_{\mathrm{RTN}}(\theta_t + r_{t-1})$, exported offset $\hat{d}_t = q_t - 1$, and residual update $r_t = \theta_t + r_{t-1} - q_t$.
Scaling all numerators by $256$ yields the exact integer trajectory below (steps $t{=}1\dots 6$ form the initial transient, $272/256$ rounds to $256/256$ under ties-to-even at $t{=}16$, and steps $t{=}7\dots 22$ form an exact period-16 limit cycle with $r_{22} = r_6 = -14/256$):

\begin{center}
\footnotesize
\setlength{\tabcolsep}{4.5pt}
\begin{tabular}{@{}rrrrrr|rrrrrr@{}}
\toprule
$t$ & $256 r_{t-1}$ & $256(\theta_t{+}r_{t-1})$ & $256 q_t$ & $256\hat{d}_t$ & $256 r_t$ &
$t$ & $256 r_{t-1}$ & $256(\theta_t{+}r_{t-1})$ & $256 q_t$ & $256\hat{d}_t$ & $256 r_t$ \\
\midrule
1 & $0$ & $259$ & $256$ & $0$ & $+3$ & 12 & $-15$ & $244$ & $240$ & $-16$ & $+4$ \\
2 & $+3$ & $262$ & $256$ & $0$ & $+6$ & 13 & $+4$ & $263$ & $256$ & $0$ & $+7$ \\
3 & $+6$ & $265$ & $256$ & $0$ & $+9$ & 14 & $+7$ & $266$ & $256$ & $0$ & $+10$ \\
4 & $+9$ & $268$ & $256$ & $0$ & $+12$ & 15 & $+10$ & $269$ & $256$ & $0$ & $+13$ \\
5 & $+12$ & $271$ & $256$ & $0$ & $+15$ & 16 & $+13$ & $272^\dagger$ & $256$ & $0$ & $+16$ \\
6 & $+15$ & $274$ & $288$ & $+32$ & $-14$ & 17 & $+16$ & $275$ & $288$ & $+32$ & $-13$ \\
7 & $-14$ & $245$ & $240$ & $-16$ & $+5$ & 18 & $-13$ & $246$ & $240$ & $-16$ & $+6$ \\
8 & $+5$ & $264$ & $256$ & $0$ & $+8$ & 19 & $+6$ & $265$ & $256$ & $0$ & $+9$ \\
9 & $+8$ & $267$ & $256$ & $0$ & $+11$ & 20 & $+9$ & $268$ & $256$ & $0$ & $+12$ \\
10 & $+11$ & $270$ & $256$ & $0$ & $+14$ & 21 & $+12$ & $271$ & $256$ & $0$ & $+15$ \\
11 & $+14$ & $273$ & $288$ & $+32$ & $-15$ & 22 & $+15$ & $274$ & $288$ & $+32$ & $-14$ \\
\bottomrule
\end{tabular}
\par\vspace{1mm}
{\footnotesize $^\dagger$At $t{=}16$, $272/256 = 1.0625$ rounds to $256/256 = 1.0$ under ties-to-even and pushes $r_{16}$ to $+16/256$, so the export at $t{=}17$ jumps to $288/256$.}
\end{center}

Over the 16-step limit cycle $t\in\{7,\dots,22\}$, the exported offset $\hat{d}_t$ visits $\{-16, 0, +32\}/256$ with exact counts $(3, 10, 3)$, i.e., frequencies $(\frac{3}{16}, \frac{10}{16}, \frac{3}{16})$.
Its cycle mean, second moment, and variance are
\[
  \E[\hat{d}]
  = \frac{3(-16) + 10(0) + 3(32)}{16 \cdot 256}
  = \frac{48}{4096}
  = \frac{3}{256} = d,
\]
\[
  \E[\hat{d}^2]
  = \frac{3(16^2) + 3(32^2)}{16 \cdot 256^2}
  = \frac{3840}{16 \cdot 65536}
  = \frac{240}{65536},
  \qquad
  \mathrm{Var}(\hat{d})
  = \frac{240 - 3^2}{65536}
  = \frac{231}{65536}.
\]
Against uniform-grid SR on the outward step $u_+ = 32/256$, where $\mathrm{Var}_{\mathrm{SR}}(\hat{d}) = d(u_+ - d) = \frac{3}{256}\cdot\frac{29}{256} = \frac{87}{65536}$, the variance ratio is $\frac{231}{87} = \frac{77}{29} \approx 2.6552 \approx 2.66\times$.

\paragraph{Exact Frozen Dither derivation at $+2^e$.}
Under Frozen Dither at $W=1$, the initial master state is sampled uniformly on the rounding cell $\theta_0^{\mathrm{FD}} \sim \mathrm{Unif}[248, 272]/256$ (width $24/256$).
Adding the fixed offset $+d = +3/256$ shifts the master to $\theta_t^{\mathrm{FD}} \sim \mathrm{Unif}[251, 275]/256$.
Because $Q_{\mathrm{RTN}}(272/256) = 1.0$ by ties-to-even, only the half-open subinterval $(272, 275]/256$ of length $3/256$ rounds outward to $+32/256$, while $[251, 272]/256$ of length $21/256$ rounds to $0$.
Thus $\Pr(\hat{d} = +32/256) = \frac{3/256}{24/256} = \frac{1}{8}$, which creates outward bias and elevated variance:
\[
  \E[\hat{d}] = \frac{1}{8}\cdot\frac{32}{256} = \frac{4}{256} = \frac{4}{3}d
  \quad\text{(outward drift }+\frac{1}{3}d\text{)},
  \qquad
  \mathrm{Var}(\hat{d})
  = \frac{1}{8}\left(1 - \frac{1}{8}\right)\left(\frac{32}{256}\right)^2
  = \frac{7}{64}\cdot\frac{1024}{65536}
  = \frac{112}{65536},
\]
which equals $\frac{112}{87} \approx 1.2874 \approx 1.29\times$ uniform-grid SR variance.

\begin{example}[Exact FP8 Exponent Boundary at $W{=}1$, Offset $d{=}3/256$]
\label{ex:binade}
Collecting PM-RTN (which remains inside $[248, 272]/256$ and outputs $\hat{d}{=}0$), uniform-grid SR, Frozen Dither (PM-Dither), and residual error feedback (PM-EF) gives the four-way comparison derived above:
\begin{center}
\small
\setlength{\tabcolsep}{6pt}
\begin{tabular}{@{}lccc@{}}
\toprule
\textbf{Export Rule} & \textbf{Support} & $\E[\hat{d}]$ & \textbf{Var vs.\ SR} \\
\midrule
PM-RTN & $\{0\}$ & $0$ & $0$ (erased) \\
Unbiased SR & $\{0, +u_+\}$ & $d$ & $1.00\times$ \\
Frozen Dither (PM-Dither) & $\{0, +u_+\}$ & $\tfrac{4}{3}d$ & $1.29\times$ \\
Residual error feedback (PM-EF) & $\{-u_-, 0, +u_+\}$ & $d$ & $\mathbf{2.66\times}$ \\
\bottomrule
\end{tabular}
\end{center}
\end{example}

\begin{figure}[!htbp]
  \centering
  \includegraphics[width=6.2in]{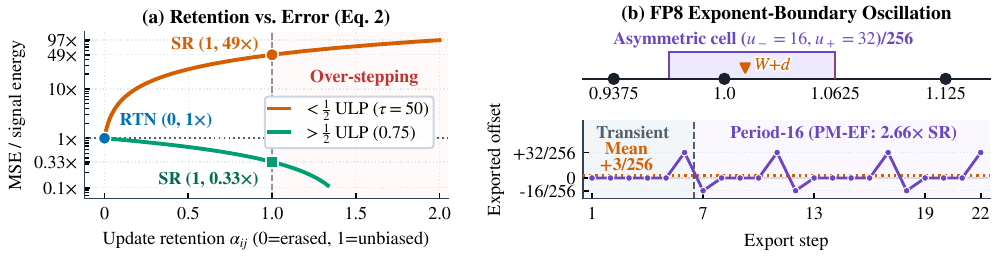}
  \caption{\textbf{Sub-half-ULP jumps raise MSE above erasure, and FP8 exponent-boundary oscillation drives PM-EF into a period-16 limit cycle.} (a) From Eq.~\eqref{eq:pareto}, relative MSE across update retention $\alpha_{ij} \in [0, 2]$ reaches $49\times$ the RTN baseline under unbiased SR when $u_{ij}/|\Delta W_{ij}| = 50$. (b) At the FP8 exponent boundary $W{=}1$ with offset $d{=}3/256$, the asymmetric rounding dead zone $[0.96875, 1.0625]$ under ties-to-even traps PM-RTN at zero and forces residual error feedback (PM-EF) into the deterministic period-16 cycle traced above ($2.66\times$ SR variance).}
  \label{fig:pareto_binade}
\end{figure}

% ----------------------------------------------------------------------------
\subsection{Proof of Theorem~\ref{thm:kfac_bank}: \texorpdfstring{$O(1)$}{O(1)} Gauge-Invariant K-FAC Consolidation}
\label{app:alg_bank}
\label{app:proof_thm3}

\begin{figure}[!htbp]
  \centering
  \includegraphics[width=3.6in]{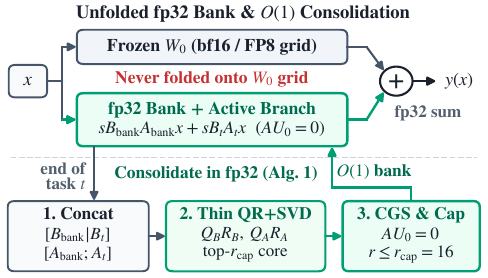}
  \caption{\textbf{A constant-memory unfolded fp32 bank decouples adapter factors from the coarse base weight grid.} Frozen weights $W_0$ remain untouched on their bf16 or FP8 grid while parallel fp32 factors $(B_{\mathrm{bank}}, A_{\mathrm{bank}})$ and the active task branch $(B_t, A_t)$ consolidate via Algorithm~\ref{alg:unfolded_bank} at fixed rank cap $r_{\mathrm{cap}}$ with $A_{\mathrm{bank}} U_0 = 0$.}
  \label{fig:method_bank}
\end{figure}

Algorithm~\ref{alg:unfolded_bank} (Section~\ref{sec:theory_bank}) consolidates updates in fp32 via parameter-free Euclidean PM-LoRA SVD (schematic in Figure~\ref{fig:method_bank}).
Theorem~\ref{thm:kfac_bank} generalizes Algorithm~\ref{alg:unfolded_bank} to K-FAC-preconditioned consolidation under the $C_0$-invariance hypothesis needed for exact null-space preservation, and it reduces identically to Algorithm~\ref{alg:unfolded_bank} when $G_0 = I$ and $C_0 = I$.

\begin{theorem}[Gauge-Invariant K-FAC Consolidation at $O(1)$ Memory]
\label{thm:kfac_bank}
Let $G_0 \in \R^{d_{\mathrm{out}}\times d_{\mathrm{out}}}$ and $C_0 \in \R^{d_{\mathrm{in}}\times d_{\mathrm{in}}}$ be symmetric positive-definite (SPD) K-FAC factors of the low-rank-plus-isotropic form $G_0 = \alpha_G I_{d_{\mathrm{out}}} + U_G \Lambda_G U_G^\top$ (rank-$m_G$ factor $U_G \in \R^{d_{\mathrm{out}}\times m_G}$, $\alpha_G > 0$, $\Lambda_G \succ 0$) and $C_0 = \alpha_C I_{d_{\mathrm{in}}} + U_C \Lambda_C U_C^\top$ (rank-$m_C$ factor $U_C \in \R^{d_{\mathrm{in}}\times m_C}$, $\alpha_C > 0$, $\Lambda_C \succ 0$), and define $Q(Y) := \frac{1}{2}\|G_0^{1/2} Y C_0^{1/2}\|_F^2$.
Assume $U_0 \in \R^{d_{\mathrm{in}}\times k_0}$ ($U_0^\top U_0 = I_{k_0}$) spans an invariant eigenspace of $C_0$, i.e., $C_0 U_0 = U_0 \Lambda_0$ with $\Lambda_0 \succ 0$ (satisfied identically when $U_0$ consists of eigenvectors of the input activation covariance and $C_0$ is formed in that eigenbasis with isotropic damping).
Let $X = B_{\mathrm{cat}} A_{\mathrm{cat}}$ be the concatenated fp32 bank-plus-task update of total rank $r_{\mathrm{tot}} > r_{\mathrm{cap}}$ satisfying $A_{\mathrm{cat}} U_0 = 0$, with whitened factors $B_w = G_0^{1/2} B_{\mathrm{cat}} \in \R^{d_{\mathrm{out}}\times r_{\mathrm{tot}}}$ and $A_w^\top = C_0^{1/2} A_{\mathrm{cat}}^\top \in \R^{d_{\mathrm{in}}\times r_{\mathrm{tot}}}$ of full column rank $r_{\mathrm{tot}}$.
Compute thin QR decompositions $B_w = Q_B R_B$ ($Q_B\in\R^{d_{\mathrm{out}}\times r_{\mathrm{tot}}}$, $R_B\in\R^{r_{\mathrm{tot}}\times r_{\mathrm{tot}}}$) and $A_w^\top = Q_A R_A$ ($Q_A\in\R^{d_{\mathrm{in}}\times r_{\mathrm{tot}}}$, $R_A\in\R^{r_{\mathrm{tot}}\times r_{\mathrm{tot}}}$), truncate the $r_{\mathrm{tot}}\times r_{\mathrm{tot}}$ core SVD $R_B R_A^\top = U_{\mathrm{core}} S V_{\mathrm{core}}^\top$ ($S = \mathrm{diag}(\sigma_1,\dots,\sigma_{r_{\mathrm{tot}}})$, $\sigma_1 \ge \dots \ge \sigma_{r_{\mathrm{tot}}} > 0$) to its top-$r_{\mathrm{cap}}$ triplets, and map back via
\[
  B_{\mathrm{new}} = G_0^{-1/2}\big(Q_B U_{\mathrm{core},:,:r_{\mathrm{cap}}}\big) S_{:r_{\mathrm{cap}},:r_{\mathrm{cap}}},
  \qquad
  A_{\mathrm{new}} = \big(C_0^{-1/2} Q_A V_{\mathrm{core},:,:r_{\mathrm{cap}}}\big)^\top.
\]
Then the consolidated bank $(B_{\mathrm{new}}, A_{\mathrm{new}})$ satisfies:
\begin{enumerate}[label=\textbf{(\roman*)}]
  \item low-rank QR-SVD complexity $O\big((d_{\mathrm{out}}m_G + d_{\mathrm{in}}m_C)r_{\mathrm{tot}} + (d_{\mathrm{out}}+d_{\mathrm{in}})r_{\mathrm{tot}}^2 + r_{\mathrm{tot}}^3\big)$ without forming full $d_{\mathrm{out}}\times d_{\mathrm{in}}$ matrices and $O(1)$ serving VRAM across task count $T$;
  \item exact $GL(r_{\mathrm{tot}})$ gauge invariance of $\widehat{X} = B_{\mathrm{new}} A_{\mathrm{new}}$ under $(B_{\mathrm{cat}} M, M^{-1} A_{\mathrm{cat}})$ for any invertible $M \in GL(r_{\mathrm{tot}})$ whenever $\sigma_{r_{\mathrm{cap}}} > \sigma_{r_{\mathrm{cap}}+1}$;
  \item exact null-space preservation $A_{\mathrm{new}} U_0 = 0$; and
  \item generalized Eckart--Young optimality \citep{eckart1936lowrank}: $\widehat{X} = B_{\mathrm{new}} A_{\mathrm{new}}$ attains $\min_{\mathrm{rank}(Y)\le r_{\mathrm{cap}}} Q(X - Y)$ over all $Y \in \R^{d_{\mathrm{out}}\times d_{\mathrm{in}}}$ of rank at most $r_{\mathrm{cap}}$.
\end{enumerate}
\end{theorem}

\begin{proof}
We verify properties (i)--(iv) and the $m_C = k_0$ collapse remark in turn.

\paragraph{(i) Low-rank QR-SVD FLOPs and $O(1)$ serving VRAM.}
After we orthonormalize the low-rank factors if needed ($U_G^\top U_G = I_{m_G}$, $U_C^\top U_C = I_{m_C}$), the spectral powers of $G_0$ and $C_0$ take the exact low-rank-plus-isotropic form
\[
  G_0^{\pm 1/2} = \alpha_G^{\pm 1/2} I_{d_{\mathrm{out}}} + U_G D_G^{(\pm)} U_G^\top,
  \qquad
  C_0^{\pm 1/2} = \alpha_C^{\pm 1/2} I_{d_{\mathrm{in}}} + U_C D_C^{(\pm)} U_C^\top,
\]
where $D_G^{(\pm)} := (\alpha_G I_{m_G} + \Lambda_G)^{\pm 1/2} - \alpha_G^{\pm 1/2} I_{m_G} \in \R^{m_G\times m_G}$ and $D_C^{(\pm)} := (\alpha_C I_{m_C} + \Lambda_C)^{\pm 1/2} - \alpha_C^{\pm 1/2} I_{m_C} \in \R^{m_C\times m_C}$ are diagonal.
Thus applying $G_0^{\pm 1/2}$ to a $d_{\mathrm{out}}\times r_{\mathrm{tot}}$ matrix requires only $O(d_{\mathrm{out}} m_G r_{\mathrm{tot}})$ operations (never forming a $d_{\mathrm{out}}\times d_{\mathrm{out}}$ matrix), and applying $C_0^{\pm 1/2}$ to a $d_{\mathrm{in}}\times r_{\mathrm{tot}}$ matrix requires $O(d_{\mathrm{in}} m_C r_{\mathrm{tot}})$ operations.
Subsequent thin QR decompositions of $B_w \in \R^{d_{\mathrm{out}}\times r_{\mathrm{tot}}}$ and $A_w^\top \in \R^{d_{\mathrm{in}}\times r_{\mathrm{tot}}}$ cost $O((d_{\mathrm{out}} + d_{\mathrm{in}})r_{\mathrm{tot}}^2)$, forming $R_B R_A^\top \in \R^{r_{\mathrm{tot}}\times r_{\mathrm{tot}}}$ and computing its SVD cost $O(r_{\mathrm{tot}}^3)$, and un-whitening the top-$r_{\mathrm{cap}}$ factors via $(G_0^{-1/2}, C_0^{-1/2})$ costs $O((d_{\mathrm{out}} m_G + d_{\mathrm{in}} m_C)r_{\mathrm{cap}})$ with $r_{\mathrm{cap}} < r_{\mathrm{tot}}$.
No $d_{\mathrm{out}}\times d_{\mathrm{in}}$ array is ever allocated, and the output bank $(B_{\mathrm{new}}, A_{\mathrm{new}}) \in \R^{d_{\mathrm{out}}\times r_{\mathrm{cap}}} \times \R^{r_{\mathrm{cap}}\times d_{\mathrm{in}}}$ has constant dimensions independent of $T$.

\paragraph{(ii) Exact $GL(r_{\mathrm{tot}})$ gauge invariance.}
Consider any invertible reparametrization $(B_{\mathrm{cat}}', A_{\mathrm{cat}}') = (B_{\mathrm{cat}} M, M^{-1} A_{\mathrm{cat}})$ with $M \in GL(r_{\mathrm{tot}})$.
By linearity, the whitened factors transform as $B_w' = G_0^{1/2} B_{\mathrm{cat}} M = B_w M$ and $(A_w')^\top = C_0^{1/2} A_{\mathrm{cat}}^\top M^{-\top} = A_w^\top M^{-\top}$, so the whitened product matrix is strictly invariant:
\[
  X_w' := B_w' A_w' = (B_w M)(M^{-1} A_w) = B_w A_w =: X_w = G_0^{1/2} X C_0^{1/2}.
\]
In the original gauge, substituting the thin QR factorizations $B_w = Q_B R_B$ and $A_w^\top = Q_A R_A$ gives
\[
  X_w = Q_B (R_B R_A^\top) Q_A^\top = (Q_B U_{\mathrm{core}})\, S\, (Q_A V_{\mathrm{core}})^\top.
\]
Because $Q_B^\top Q_B = I_{r_{\mathrm{tot}}}$ and $Q_A^\top Q_A = I_{r_{\mathrm{tot}}}$, the columns of $Q_B U_{\mathrm{core}}$ and $Q_A V_{\mathrm{core}}$ are orthonormal in $\R^{d_{\mathrm{out}}}$ and $\R^{d_{\mathrm{in}}}$, respectively.
Hence $(Q_B U_{\mathrm{core}}, S, Q_A V_{\mathrm{core}})$ is an exact thin SVD of the gauge-invariant matrix $X_w$ itself (the same holds identically for $(Q_B' U_{\mathrm{core}}', S', Q_A' V_{\mathrm{core}}')$ built from $(B_w', A_w')$).
When $\sigma_{r_{\mathrm{cap}}} > \sigma_{r_{\mathrm{cap}}+1}$, the orthogonal projections onto the top-$r_{\mathrm{cap}}$ left and right singular subspaces of $X_w$ are unique, so the truncated whitened matrix
\[
  \widehat{X}_w := Q_B U_{\mathrm{core},:,:r_{\mathrm{cap}}} S_{:r_{\mathrm{cap}},:r_{\mathrm{cap}}} V_{\mathrm{core},:,:r_{\mathrm{cap}}}^\top Q_A^\top
\]
is uniquely determined by $X_w$ alone and independent of $M$ and of any QR/SVD orthonormal-basis choices.
Un-whitening gives $\widehat{X} = B_{\mathrm{new}} A_{\mathrm{new}} = G_0^{-1/2} \widehat{X}_w C_0^{-1/2}$, which is strictly $GL(r_{\mathrm{tot}})$-invariant.

\paragraph{(iii) Exact null-space preservation ($A_{\mathrm{new}} U_0 = 0$).}
Because $C_0 \succ 0$ is symmetric and satisfies $C_0 U_0 = U_0 \Lambda_0$ with $\Lambda_0 \succ 0$, continuous functional calculus on SPD matrices gives $C_0^{1/2} U_0 = U_0 \Lambda_0^{1/2}$ and $C_0^{-1/2} U_0 = U_0 \Lambda_0^{-1/2}$.
(Indeed, if we diagonalize $\Lambda_0 = P \mathrm{diag}(\mu_1,\dots,\mu_{k_0}) P^\top$, then each column of $U_0 P$ is an eigenvector of $C_0$ with eigenvalue $\mu_j > 0$, hence an eigenvector of $C_0^{\pm 1/2}$ with eigenvalue $\mu_j^{\pm 1/2}$.)
From $A_{\mathrm{cat}} U_0 = 0$, it follows that
\[
  A_w U_0 = A_{\mathrm{cat}} C_0^{1/2} U_0 = (A_{\mathrm{cat}} U_0)\Lambda_0^{1/2} = 0,
\]
so every column of $A_w^\top$ lies in $\mathrm{span}(U_0)^\perp$.
Because $A_w^\top = Q_A R_A$ has full column rank $r_{\mathrm{tot}}$, $R_A \in \R^{r_{\mathrm{tot}}\times r_{\mathrm{tot}}}$ is invertible, whence $\mathrm{col}(Q_A) = \mathrm{col}(A_w^\top R_A^{-1}) = \mathrm{col}(A_w^\top) \subseteq \mathrm{span}(U_0)^\perp$ and therefore $Q_A^\top U_0 = 0$.
Right-multiplying $A_{\mathrm{new}}$ by $U_0$ gives
\[
  A_{\mathrm{new}} U_0
  = V_{\mathrm{core},:,:r_{\mathrm{cap}}}^\top Q_A^\top \big(C_0^{-1/2} U_0\big)
  = V_{\mathrm{core},:,:r_{\mathrm{cap}}}^\top \big(Q_A^\top U_0\big) \Lambda_0^{-1/2}
  = 0.
\]

\paragraph{(iv) Generalized Eckart--Young optimality and $m_C = k_0$ collapse.}
For any matrix $Y \in \R^{d_{\mathrm{out}}\times d_{\mathrm{in}}}$, define $Y_w := G_0^{1/2} Y C_0^{1/2}$.
Because $G_0^{1/2}$ and $C_0^{1/2}$ are invertible, $Y \mapsto Y_w$ is a rank-preserving bijection, so
\[
  \min_{\mathrm{rank}(Y)\le r_{\mathrm{cap}}} Q(X - Y)
  = \min_{\mathrm{rank}(Y)\le r_{\mathrm{cap}}} \frac{1}{2}\big\|G_0^{1/2}(X - Y)C_0^{1/2}\big\|_F^2
  = \min_{\mathrm{rank}(Y_w)\le r_{\mathrm{cap}}} \frac{1}{2}\|X_w - Y_w\|_F^2.
\]
By the Eckart--Young--Mirsky theorem \citep{eckart1936lowrank} and the thin SVD $X_w = (Q_B U_{\mathrm{core}}) S (Q_A V_{\mathrm{core}})^\top$ from Part~(ii), the unique (when $\sigma_{r_{\mathrm{cap}}} > \sigma_{r_{\mathrm{cap}}+1}$) minimizer in whitened coordinates is the truncated SVD $\widehat{X}_w$, which achieves minimum error $\frac{1}{2}\sum_{i=r_{\mathrm{cap}}+1}^{r_{\mathrm{tot}}} \sigma_i^2$.
Mapping back via the inverse bijection gives $Y^* = G_0^{-1/2} \widehat{X}_w C_0^{-1/2} = B_{\mathrm{new}} A_{\mathrm{new}}$.

Finally, we verify the empirical $m_C = k_0$ collapse observed in Section~\ref{sec:continual_cl4}: when $C_0$ keeps only the top-$k_0$ activation modes $U_C = U_0$ above an isotropic tail $\sigma_{\mathrm{tail}}^2$ and Tikhonov damping $\mathrm{damp}_C$, i.e., $C_0 = (\sigma_{\mathrm{tail}}^2 + \mathrm{damp}_C)I_{d_{\mathrm{in}}} + U_0 \Lambda_{\mathrm{res}} U_0^\top$, then for every vector $v \in \mathrm{span}(U_0)^\perp$ ($U_0^\top v = 0$) we have $C_0 v = (\sigma_{\mathrm{tail}}^2 + \mathrm{damp}_C)v$.
Since every column of $A_{\mathrm{cat}}^\top$ lies in $\mathrm{span}(U_0)^\perp$, $C_0^{\pm 1/2}$ acts on $\mathrm{col}(A_{\mathrm{cat}}^\top)$ and $\mathrm{col}(Q_A)$ strictly as scalar multiplication by $(\sigma_{\mathrm{tail}}^2 + \mathrm{damp}_C)^{\pm 1/2}$.
These scalars cancel between $A_w^\top$ and $A_{\mathrm{new}}^\top$, so K-FAC consolidation reduces to PM-LoRA SVD weighted only by the output-Fisher factor $G_0^{1/2}$.
\end{proof}

% ----------------------------------------------------------------------------
\subsection{Hardware Scope, Notation Glossary, and Machine-Checked Lean~4 Verification}
\label{app:lean4_details}

\begin{remark}[IEEE Hardware Boundaries and Formal Scope]
\label{rem:hardware}
Theorems~\ref{thm:precision} and~\ref{thm:block_floor} are verified in Lean~4 across 35 declarations (Table~\ref{tab:lean4}), whereas Proposition~\ref{prop:bc}, scaling laws, and Theorem~\ref{thm:kfac_bank} are analytical.
Three silicon details bound Theorems~\ref{thm:precision}--\ref{thm:block_floor}:
(i) exact power-of-two exponent boundaries ($0.84\%$ of Gaussian bf16, $13.35\%$ of FP8) halve inward spacing to $\frac{1}{2}u_{ij}$, so inward sub-half-ULP steps can reach $E_{ij}^2/\Delta W_{ij}^2 \in [0.111, 0.444] < 1$, while near-zero weights violate $|\Delta W_{ij}|\le u_{ij}$ on $1.85\%$ ($\tau_7{=}50$) to $6.11\%$ ($\tau_7{=}15$) of Gaussian bf16 entries (subnormals, ties-to-even, and E4M3 clamping also sit outside the abstract model);
(ii) worst-case $\ell_{\min}$ in Theorem~\ref{thm:precision}(b) can drop to $4.1{\times}10^{-17}$ on outlier layers, so deployed leakage follows Eq.~\eqref{eq:sr_leak} (mean squared row norm $k_0/d_{\mathrm{in}}$); and
(iii) if the adapter output is cast to bf16 before addition ($y + \mathrm{fl}_7(y_\Delta)$), outer rounding adds up to $\frac{1}{2}\ulp_{\mathrm{bf16}}(W_0 x + y_\Delta)$ whenever $\delta_{\mathrm{num}} > 0$ and erases $88.1\%$ ($K{=}1$) of single-layer off-subspace updates unless forward accumulation remains in fp32.
\end{remark}

Table~\ref{tab:notation} collects the grid, quantizer, and continual-adaptation notation used throughout Sections~\ref{sec:theory}--\ref{sec:conclusion}.

\begin{table}[!htbp]
\centering
\renewcommand{\arraystretch}{1.12}
\caption{\textbf{Unified notation summarizes our precision-dissipation theory, Benford--Cauchy laws, and continual experiments.}}
\label{tab:notation}
\footnotesize
\setlength{\tabcolsep}{3.0pt}
\begin{tabular}{@{} >{\raggedright\arraybackslash}p{2.75cm} >{\raggedright\arraybackslash}p{5.40cm} | >{\raggedright\arraybackslash}p{2.75cm} >{\raggedright\arraybackslash}p{5.40cm} @{}}
\toprule
\textbf{Symbol} & \textbf{Definition} & \textbf{Symbol} & \textbf{Definition} \\
\midrule
\multicolumn{4}{@{}l}{\textit{Weights, Grids \& Protected Subspaces}} \\
$W, W_0, W_0^{\mathrm{fp8}} \in \mathbb{F}_p^{d_{\mathrm{out}}\times d_{\mathrm{in}}}$ & Pretrained / frozen weight matrix ($p{\in}\{3,5,7,10,14\}$ mantissa bits) &
$\Delta W = s B A,\, \widehat{\Delta W}$ & Rank-$r$ LoRA update ($B{\in}\R^{d_{\mathrm{out}}\times r}, A{\in}\R^{r\times d_{\mathrm{in}}}, s{>}0$) and quantized step \\
$u_{ij} = \ulp_p(W_{ij}),\, u_-, u_+$ & Local grid spacing $2^{\lfloor\log_2|W_{ij}|\rfloor - p}$ (inward/outward at exponent boundaries) &
$U_0 \in \R^{d_{\mathrm{in}}\times k_0},\, \ell_{\min}$ & Orthonormal basis of the protected subspace ($k_0{=}128$) and $\min_j \|(U_0)_{j,:}\|_2^2$ \\
$\tau_p,\, \kappa,\, \alpha,\, \alpha_{ij}$ & ULP-to-signal ratio $2^{-p}\sigma_W/\sigma_\Delta$, floor ratio $u_{ij}/|\Delta W_{ij}|{\ge}\kappa$, retention &
$\mathrm{fl}_p,\, Q_{\mathrm{RTN}},\, \epsilon_p$ & Round-to-nearest operators on $\mathbb{F}_p$ with spacing $\epsilon_p := 2^{-p}$ \\
$P_{\mathrm{erase}}^{\mathcal{N}},\, p_{\mathrm{zero}}^{\mathrm{BC}},\, p_{\mathrm{zero}}^{\mathrm{approx}}$ & Fixed-scale, Benford--Cauchy, and Jensen RTN erasure laws (Eqs.~\ref{eq:bc_exact}, \ref{eq:gauss_bins}, \ref{eq:bc_approx}) &
$\xi,\, \phi,\, m$ & Fractional log-exponent $\{\log_2|W_{ij}|\}$, fractional log-scale $\{\log_2\sigma_W\}$, $1{+}m{=}2^\xi$ \\
\midrule
\multicolumn{4}{@{}l}{\textit{Quantizers, Null-Space Leakage \& Persistent Masters}} \\
$E_{ij},\, q_{ij},\, \Sigma_i$ & Rounding error $\widehat{\Delta W}_{ij}{-}\Delta W_{ij}$, jump prob., row second moment $\E[E_{i,:}^\top E_{i,:}]$ &
$\gamma_1,\, \gamma_2,\, L(\epsilon)$ & Linear and quadratic SR leakage coefficients along $\Delta W{=}\epsilon D$ (Eq.~\ref{eq:snr_blowup}) \\
$B_{\mathrm{corr}}$ vs.\ $B_{\mathrm{scale}}$ & Rounding-independence block width vs.\ block-scale group size &
$\lambda_b,\, \rho_{\mathrm{var}},\, V_{i,b}$ & Block floor $\lambda_{\min}(U_{0,b}U_{0,b}^\top)$, weighted floor, and block MSE (Eq.~\ref{eq:rho_var}) \\
$D_{\mathrm{raw}},\, D_{\mathrm{raw}}^*$ & Normalized leak $\|\widehat{\Delta W}U_0\|_F^2 / [(k_0/d_{\mathrm{in}})\|\Delta W\|_F^2]$ ($^*$: $1/16$ strided probe) &
$d,\, \hat{d},\, \theta_t,\, q_t,\, r_t$ & Step offset $|\Delta W_{ij}|$, exported offset, master state, export, PM-EF residual \\
PM-RTN, PM-SR, PM-EF, PM-Dither & Persistent-master RTN, SR (Fair Cast), residual error feedback, and Frozen Dither ($\theta_0^{\mathrm{FD}}$) &
$\delta_{\mathrm{num}},\, y_\Delta$ & Numerical orthogonality residual $\|(AU_0)c\|_2/\|c\|_2$ and unfolded output \\
\midrule
\multicolumn{4}{@{}l}{\textit{Unfolded Banks, K-FAC Consolidation \& Evaluation Metrics}} \\
$r_{\mathrm{cap}},\, r_{\mathrm{tot}},\, M_{\mathrm{buf}}$ & Unfolded fp32 bank cap ($r_{\mathrm{cap}}{=}16$), merged rank, periodic buffer length &
$(G_0, C_0),\, (m_G, m_C)$ & Output Fisher / input K-FAC factors and low-rank sketch ranks (Theorem~\ref{thm:kfac_bank}) \\
$Q(Y),\, \alpha_G, \alpha_C,\, T_{\mathrm{temp}}$ & K-FAC quadratic metric, isotropic dampings, and Fisher softmax temperature &
$K,\, T,\, \eta,\, r_{\mathrm{sketch}}$ & Synthetic fold horizon ($K$), task count ($T$), AdamW LR, Nystr\"om rank ($160$) \\
$\KL^{\mathrm{voc}},\, \KL^{4\text{w}},\, \sigma_{\delta z}$ & Full-vocabulary KL, answer-choice MMLU KL, and RMS logit spread $\sqrt{2\,\KL}$ under $P_{\mathrm{base}}$ &
$\Delta\mathrm{NLL},\, \mathrm{ACC},\, \mathrm{BWT}$ & Validation NLL change, mean 4-task accuracy, backward transfer ($R_{k,j}$) \\
Act-FP32 / Act-BF16 & fp32 vs.\ bf16 activation evaluation mode &
Trainer / Serving VRAM & Extra memory vs.\ adapted linear weights (200--800\% for fp32 master $\pm$ residual) \\
\bottomrule
\end{tabular}
\end{table}

Recent formalization projects such as FloatLib \citep{george2026floatlib} certify scalar IEEE~754, bf16, FP8, and NVFP4 arithmetic alongside scalar stochastic-rounding properties in Lean~4.
Complementing scalar libraries, our Lean~4 artifact (Lean~v4.37.0 / Mathlib~v4.37.0, \ifanonymous included in the anonymous companion archive\else released at \url{https://github.com/i-svoboda/precision-trap}\fi) mechanizes the matrix-level continual-learning geometry of Theorems~\ref{thm:precision} and~\ref{thm:block_floor}.
We formalize the coordinate Pareto identity, expected SR leakage into $U_0$ over an explicit finite product space, exact-$\R$ conservation in an unfolded fp32 bank, and one precision-threshold sharpness control (\texttt{Sanity.lean}, declaration \texttt{sanity\_thm3\_above\_half\_ulp\_beats\_delta\_sq}).
We also prove the spectral lower bound for block-correlated rounding on finite-precision bases (Theorem~\ref{thm:block_floor}) under two hypotheses: cross-block error uncorrelatedness \texttt{hinter} ($\E[E_{i,(b_1,c_1)} E_{i,(b_2,c_2)}] = 0$ for all $i$, $b_1 \neq b_2$, and $c_1, c_2 \in \{1,\dots,B_{\mathrm{corr}}\}$) and per-block spectral floor \texttt{hspec} ($\lambda_b \|v\|_2^2 \le \|v^\top U_{0,b}\|_2^2$ for all $v \in \R^{B_{\mathrm{corr}}}$, equivalent to $\lambda_b \le \lambda_{\min}(U_{0,b}U_{0,b}^\top)$).
A constructive dyadic Hadamard witness ($m{=}2$, $B_{\mathrm{corr}}{=}2$, $k_0{=}2$; \texttt{block\_correlated\_orthonormal\_dyadic\_witness}) discharges both hypotheses with exact $U_0^\top U_0{=}I_2$, $\lambda_b{=}\frac{1}{2}{>}0$, non-vacuous \texttt{hinter}, and nonzero within-block correlation, alongside the bf16 witness \texttt{theorem3\_witness}.

The 35 compiled declarations comprise 34 in \texttt{Theorem3\_PrecisionDissipation.lean} (including 12 elementary algebraic helpers) and 1 in \texttt{Sanity.lean}.
Every proof passes with \texttt{autoImplicit=false}, zero \texttt{sorry}, and axiom whitelist \texttt{\{propext, Classical.choice, Quot.sound\}}.
All proofs pass independent replay across the standalone 4-module Lean~4 package in \texttt{leanchecker-paranoid} (4/4 modules), \texttt{con-leche --verified} ($30{,}654$ declarations), and \texttt{nanoda\_bin} ($32{,}210$ declarations, 0 errors; Table~\ref{tab:lean4}).
Proposition~\ref{prop:bc}, FP8 scale invariance, $\mu$P/LoRA scaling, the Mar\v{c}enko--Pastur envelope, general quantizer-to-\allowbreak\texttt{hinter} and rank-equivalence bridges, and Theorem~\ref{thm:kfac_bank} are analytical results outside this Lean~4 artifact.

\begin{table}[!htbp]
\centering
\setlength{\aboverulesep}{0pt}
\setlength{\belowrulesep}{0pt}
\renewcommand{\arraystretch}{0.96}
\caption{\textbf{Lean~4 formally verifies Theorem~\ref{thm:precision}(a--c), Theorem~\ref{thm:block_floor}, and one threshold control across 35 declarations, while analytical extensions are proved in Appendix~\ref{app:proofs}.} All declarations are checked in Lean~v4.37.0 / Mathlib~v4.37.0 across \texttt{Theorem3\_\allowbreak PrecisionDissipation.lean} and \texttt{Sanity.lean} with \texttt{autoImplicit=false}, zero \texttt{sorry}, and 3-axiom replay in \texttt{leanchecker-paranoid}, \texttt{con-leche}, and \texttt{nanoda\_bin}; Proposition~\ref{prop:bc}, width scaling, and Theorem~\ref{thm:kfac_bank} are proved analytically.}
\label{tab:lean4}
\footnotesize
\setlength{\tabcolsep}{3.0pt}
\begin{tabular}{@{} >{\raggedright\arraybackslash}p{2.45cm} >{\raggedright\arraybackslash}p{3.85cm} >{\raggedright\arraybackslash}p{5.20cm} >{\raggedright\arraybackslash}p{4.80cm} @{}}
\toprule
\textbf{Paper Claim} & \textbf{Lean~4 Module \& Declarations} & \textbf{Machine-Checked Statement} & \textbf{Exact Scope / Hardware Boundary} \\
\midrule
\textbf{Theorem~\ref{thm:precision}(a)}\\Coordinate Pareto \& Sub-Half-ULP Floor &
\texttt{Theorem3\_\allowbreak PrecisionDissipation.lean}:
\texttt{quantizer\_\allowbreak pareto\_\allowbreak identity}, \texttt{quantizer\_\allowbreak pareto\_\allowbreak retention}, \texttt{sub\_\allowbreak half\_\allowbreak ulp\_\allowbreak nogo}, \texttt{rtn\_\allowbreak erasure}, \texttt{sr\_\allowbreak error\_\allowbreak identity} &
$\E[E_{ij}^2]{=}\Delta W_{ij}^2[1{+}\alpha_{ij}(u_{ij}/|\Delta W_{ij}|{-}2)]\ge \Delta W_{ij}^2$ for $|\Delta W_{ij}|\le u_{ij}/2$ ($q_{ij}\ge 0$); exact RTN erasure ($q{=}0$) and SR variance $|\Delta W|(u{-}|\Delta W|)$. &
Memoryless local-cell quantizers with $u_{ij}{>}0$. Inward $u_{ij}/2$ steps at IEEE exponent boundaries ($0.84\%$ bf16, $13.35\%$ FP8-E4M3), subnormals, ties-to-even parity, and E4M3 clamping lie outside the abstract model. \\[0.5pt]

\textbf{Theorem~\ref{thm:precision}(b)}\\Independent SR Null-Space Amplification &
\texttt{Theorem3\_\allowbreak PrecisionDissipation.lean}:
\texttt{nullspace\_\allowbreak leak\_\allowbreak eq\_\allowbreak noise\_\allowbreak leak}, \texttt{sr\_\allowbreak expected\_\allowbreak nullspace\_\allowbreak leak\_\allowbreak exact}, \texttt{sr\_\allowbreak nullspace\_\allowbreak leak\_\allowbreak amplification} &
First-principles finite product space \texttt{CoinSpace} proving exact $\E[\|\widehat{\Delta W}_{\mathrm{SR}}U_0\|_F^2] ={}$ $\sum_{i,j}|\Delta W_{ij}|(u_{ij}{-}|\Delta W_{ij}|)\|(U_0)_{j,:}\|_2^2$ and $\ge (\kappa{-}1)\ell_{\min}\|\Delta W\|_F^2$. &
This bound requires $|\Delta W_{ij}|\le u_{ij}$ and $\gamma_1{=}\sum_{i,j}|D_{ij}|u_{ij}\|(U_0)_{j,:}\|_2^2{>}0$ for $\Theta(\epsilon^{-1})$ relative blowup; empirical $\ell_{\min}\sim 4.1{\times}10^{-17}$, so deployed leakage follows the exact leverage-weighted sum. \\[0.5pt]

\textbf{Theorem~\ref{thm:block_floor}}\\Block-Correlated Floor (Finite-Precision Bases) &
\texttt{Theorem3\_\allowbreak PrecisionDissipation.lean}:
\texttt{correlated\_\allowbreak nullspace\_\allowbreak leak\_\allowbreak eq\_\allowbreak trace}, \texttt{block\_\allowbreak correlated\_\allowbreak nullspace\_\allowbreak leak\_\allowbreak lower\_\allowbreak bound}, \texttt{block\_\allowbreak correlated\_\allowbreak sr\_\allowbreak lower\_\allowbreak bound}, \texttt{block\_\allowbreak correlated\_\allowbreak orthonormal\_\allowbreak dyadic\_\allowbreak witness}, \texttt{block\_\allowbreak correlated\_\allowbreak dyadic\_\allowbreak witness}, \texttt{generic\_\allowbreak subspace\_\allowbreak correlated\_\allowbreak lattice\_\allowbreak impossibility} &
General uncentered second-moment trace $\sum_i\mathrm{tr}(U_0^\top\Sigma_i U_0)$; under \texttt{hinter} ($\E[E_{i,(b_1,c_1)}E_{i,(b_2,c_2)}]{=}0$ for $b_1{\neq}b_2$) and \texttt{hspec} ($\lambda_b\|v\|_2^2{\le}\|v^\top U_{0,b}\|_2^2$), $\E[\|EU_0\|_F^2]\ge\sum_{i,b}\lambda_b\sum_{c\in b}\E[E_{i,(b,c)}^2]$; constructive Hadamard witness on a dyadic grid ($m{=}2,B_{\mathrm{corr}}{=}2,k_0{=}2$) proving exact $U_0^\top U_0{=}I_2$, $\lambda_b{=}\frac{1}{2}{>}0$, non-vacuous \texttt{hinter} ($0{\neq}1$), nonzero within-block covariance, exact $\Delta W U_0{=}0$, and strict lower bound $\ge 30{\cdot}2^{-32}{>}0$. &
The general theorem takes \texttt{hinter} and \texttt{hspec} ($\lambda_b{\le}\lambda_{\min}(U_{0,b}U_{0,b}^\top)$) as external hypotheses; the $m{=}2$ witness discharges both constructively on concrete $U_0$ without mechanizing general $\lambda_b{>}0\iff\mathrm{rank}(U_{0,b}){=}B_{\mathrm{corr}}$. It applies to independent rounding blocks $B_{\mathrm{corr}}{\le}k_0$ rather than cross-block quantizers with $B_{\mathrm{corr}}{>}k_0$. \\[0.5pt]

\textbf{Theorem~\ref{thm:precision}(c)}\\Unfolded Conservation &
\texttt{Theorem3\_\allowbreak PrecisionDissipation.lean}:
\texttt{unfolded\_\allowbreak bank\_\allowbreak exact\_\allowbreak conservation}, \texttt{unfolded\_\allowbreak bank\_\allowbreak precision\_\allowbreak decoupling}, \texttt{theorem3\_\allowbreak witness} &
For $x{=}U_0 c$, $W x + \mathrm{fl}(sB(Ax)) = W x$ identically when $AU_0{=}0$ and $\mathrm{fl}(0){=}0$; residual bound $(1{+}\epsilon_p/2)|s|\|B\|\delta_{\mathrm{num}}\|c\|_2$ decoupled from $W$ and $\tau_p$. &
The proof evaluates $Ax$, $B(Ax)$, $Wx$, scalar multiplication $s(\cdot)$, and outer addition $Wx + y_\Delta$ in exact $\R$ (\texttt{mulVec}, $\bullet$, $+$), and applies $\mathrm{fl}_p$ only to $y_\Delta{:=}\mathrm{fl}_p(sB(Ax))$ (with \texttt{fl := id} in \texttt{theorem3\_witness}). Deployed hardware executes \texttt{y + delta.to(bf16)}, which adds $\le\frac{1}{2}\mathrm{ULP}_{\mathrm{bf16}}(W_0 x + y_{\Delta})$ when $\delta_{\mathrm{num}}{>}0$ and erases $88.1\%$ ($K{=}1$) of small off-subspace outputs unless kept in fp32. \\[0.5pt]

\textbf{Boundary Sanity Control} &
\texttt{Sanity.lean}:
\texttt{sanity\_\allowbreak thm3\_\allowbreak above\_\allowbreak half\_\allowbreak ulp\_\allowbreak beats\_\allowbreak delta\_\allowbreak sq} &
This control proves tightness of the $\frac{1}{2}\mathrm{ULP}$ threshold: at $|\Delta W|{=}\frac{3}{4}u$, $\E[E_{\mathrm{SR}}^2]{=}\frac{3}{16}u^2 < \frac{9}{16}u^2{=}\Delta W^2$. &
Precision-threshold control in \texttt{Sanity.lean}; rules out vacuous Lean hypotheses. \\
\bottomrule
\end{tabular}
\end{table}

\section{Experimental Protocols, Diagnostics, and Provenance}
\label{app:protocol}

\subsection{Models, Decontamination, Sketching Energy, and Shared Hyperparameters}
\label{app:hyperparams}

In Section~\ref{sec:weight_law}, we evaluate four open-weight models: Qwen3.5-9B (200 linear layers, 128 unique input subspaces), Ministral-3-8B (238 layers, 136 subspaces), Llama-3.1-8B-Instruct (ungated mirror \texttt{NousResearch/Meta-Llama-3.1-8B-Instruct}, 224 layers, 128 subspaces), and Qwen2.5-7B-Instruct (196 layers, 112 subspaces).
We evaluate Qwen2.5-7B, Llama-3.1-8B, and Qwen3.5-9B across all GPU experiments in Sections~\ref{sec:isolation}--\ref{sec:continual} on NVIDIA A100-40GB GPUs.

Each model's rank-128 protected subspace $U_0$ and input metric $C_0$ ($m_C{=}k_0{=}128$) are estimated from $2.1\text{M}$ tokens ($2{,}048{\times}1{,}024$) of FineWeb-Edu filtered to zero 13-gram overlap against all $1{,}192{,}647$ evaluation 13-grams (MMLU-1000 stratified, WikiText-2 test, GSM8K, IFEval).
We apply exact dual Gram eigendecomposition truncated to rank $k_0{=}128$ for $d_{\mathrm{in}}\le 4{,}096$ (where the top-$128$ basis captures $48.23\text{--}60.90\%$ mean and $26.43\text{--}29.46\%$ minimum input activation energy) and oversampled Nystr\"om sketching ($r_{\mathrm{sketch}}{=}160{=}k_0{+}32$, truncated to rank $k_0{=}128$) on the $126$ wider MLP down-projection layers ($d_{\mathrm{in}} = 12{,}288\text{--}18{,}944$, where the sketch captures $12.78\text{--}17.27\%$ mean and $3.07\text{--}6.38\%$ minimum input activation energy; $82.73\text{--}87.22\%$ remains uncaptured even without rounding).
Output pullback Fisher metrics $G_0$ ($m_G{=}32$, softmax temperature $T_{\mathrm{temp}}{=}3.0$) are estimated over $131{,}072$ tokens ($256{\times}512$); offline calibration caches occupy $657.5\text{--}691.8\text{ MiB}$ across the three continual LLMs and $735.0\text{ MiB}$ ($770.7\text{ MB}$) on Ministral-3-8B.

Across all four models, the adapted linear weights comprise the seven attention and MLP projections per standard Transformer block and the attention, Gated DeltaNet, and MLP projections in Qwen3.5-9B's hybrid blocks.
In bf16, these weights total $12{,}446 / 13{,}312 / 13{,}184\text{ MiB}$, versus $14{,}526 / 15{,}317 / 17{,}948\text{ MiB}$ for all parameters across Qwen2.5-7B, Llama-3.1-8B, and Qwen3.5-9B (including embeddings, the output head, normalization layers, and Qwen3.5-9B's vision encoder).
Tables~\ref{tab:isolation_fp8}, \ref{tab:dolly_full}, \ref{tab:cl4_bf16}, and \ref{tab:cl4_fp8} report extra memory relative to the adapted linear weights; Table~\ref{tab:systems_latency} reports both denominators.
All 8 Dolly-15k categories and 4 CL4 datasets have zero 13-gram overlap with MMLU-1000 and WikiText-2; single-token answer IDs are verified on plain prompts without chat templates (e.g., AG-News class 3 uses \texttt{" Science"}).
Table~\ref{tab:hyperparams} summarizes the benchmark splits and shared hyperparameters.

\begin{table}[!htbp]
\centering
\setlength{\aboverulesep}{0pt}
\setlength{\belowrulesep}{0pt}
\renewcommand{\arraystretch}{1.10}
\caption{\textbf{Benchmark splits, calibration parameters, and optimizer settings are held fixed across models.} Panel~A summarizes evaluated architectures, continual datasets, and decontaminated held-out splits; Panel~B lists shared AdamW, subspace-calibration, K-FAC, and synthetic stress-test parameters used across Sections~\ref{sec:weight_law}--\ref{sec:continual}.}
\label{tab:hyperparams}
\footnotesize
\setlength{\tabcolsep}{4.5pt}
\begin{tabular}{@{} >{\raggedright\arraybackslash}p{4.2cm} >{\raggedright\arraybackslash}p{12.4cm} @{}}
\toprule
\multicolumn{2}{@{}l}{\textbf{Panel A: Models, Benchmarks \& Decontaminated Splits}} \\
\midrule
Qwen2.5-7B-Instruct & 196 linear layers, 112 unique subspaces; 12,446 / 14,526\,MiB (adapted linear / total bf16) \\
Llama-3.1-8B-Instruct$^\dagger$ & 224 linear layers, 128 unique subspaces; 13,312 / 15,317\,MiB (adapted linear / total bf16) \\
Qwen3.5-9B & 200 linear layers, 128 unique subspaces; 13,184 / 17,948\,MiB (adapted linear / total bf16) \\
Ministral-3-8B (Sec.~\ref{sec:weight_law}) & 238 linear layers, 136 unique subspaces; \texttt{<bos>}-anchored 735.0\,MiB calibration cache \\
Dolly-15k (bf16) & 8 instruction categories; 100 train / 40 val per task; 25 steps; max length 256 \\
CL4 (bf16 \& FP8) & 4 tasks (ARC$\to$BoolQ$\to$SST-2$\to$AG-News); 160 train / 150 val; 40 steps; max length 224 \\
Held-out MMLU / WikiText-2 & 1000 items (57 subjects, seed 42); 291$\times$1024 tokens (297,984) \\
13-gram decontamination & 0 overlap against 1,192,647 evaluation 13-grams (MMLU, WikiText-2, GSM8K, IFEval) \\
\midrule
\multicolumn{2}{@{}l}{\textbf{Panel B: Training, Subspace Calibration \& Stress-Test Parameters}} \\
\midrule
Subspace calibration & FineWeb-Edu 2.1M tokens ($2{,}048{\times}1{,}024$), protected rank $k_0{=}128$ \\
Nystr\"om wide layers & Sketch rank $r_{\mathrm{sketch}}{=}160$ ($k_0{+}32$) on 126 MLP down-projections ($d_{\mathrm{in}}{>}4{,}096$) \\
K-FAC consolidation & Output rank $m_G{=}32$, input rank $m_C{=}128$, temperature $T_{\mathrm{temp}}{=}3.0$ (131,072 tok); 657.5--691.8\,MiB cache \\
AdamW LoRA schedule & Learning rate $\eta{=}3{\times}10^{-4}$, batch size 4, $r{=}r_{\mathrm{cap}}{=}16$, LoRA scale 2.0, weight decay 0.0, grad clip 1.0 \\
Subspace orthogonality & Two-pass Classical Gram--Schmidt (CGS), numerical residual $<10^{-6}$ \\
Synthetic stress tests & bf16 $K{=}500$, FP8 $K{=}100$; $\tau_7{=}15$, step rank $r_{\mathrm{step}}{=}16$, bank $r{=}256$, buffer $M_{\mathrm{buf}}{=}10$ \\
FP8 \& eval settings & Per-row E8M0 FP8-E4M3; eval batch 16 (\textsc{Act-BF16}), 1 or 4 (\textsc{Act-FP32}) \\
Seeds \& probe stride & CL4 seeds $\{42,43,44\}$; stress-test seed 42; deterministic weight probe ($1/16$ layer stride) \\
\bottomrule
\end{tabular}
\end{table}

\subsection{Methodological Diagnostics and Protocol Disclosures}
\label{app:protocol_diag}

Table~\ref{tab:weight_law} collects the full 858-layer Benford--Cauchy fits, PM-SR leakage slopes, and block-correlated spectral floors summarized in Section~\ref{sec:weight_law}.

\begin{table}[!htbp]
\centering
\setlength{\aboverulesep}{0pt}
\setlength{\belowrulesep}{0pt}
\renewcommand{\arraystretch}{1.14}
\caption{\textbf{Across 858 real LLM layers, RTN erasure obeys Proposition~\ref{prop:bc} ($R^2{\ge}0.9906$) and block rounding enforces positive spectral floors.} Left columns report Benford--Cauchy $R^2$ on idealized unbounded-exponent grids ($p{\le}14$, via \texttt{frexp} mantissa extraction) and per-row E8M0 FP8-E4M3. Center columns report the PM-SR log--log slope, normalized leakage $D_{\mathrm{raw}}$ (Eq.~\ref{eq:draw}) in bf16 ($\tau_7{=}50$) and FP8 ($\tau_3{\approx}799$), and unfolded fp32 output ratio. Right columns list Theorem~\ref{thm:block_floor} (Eq.~\eqref{eq:block_lb}) floors by block width $B_{\mathrm{corr}}$ (bf16 ULPs, $\tau_7{=}15$; all drop below $0.01\%$ [$0.0\%$] at $B_{\mathrm{corr}}{=}k_0{=}128$).}
\label{tab:weight_law}
\footnotesize
\setlength{\tabcolsep}{4.2pt}
\begin{tabular}{@{}lccccccccc@{}}
\toprule
& \multicolumn{2}{c}{\textbf{RTN Erasure $R^2$}} & \multicolumn{4}{c}{\textbf{Null-Space Leakage ($U_0, k_0{=}128$)}} & \multicolumn{3}{c}{\textbf{Eq.~\eqref{eq:block_lb} Floor (\% SR)}} \\
\cmidrule(lr){2-3}\cmidrule(lr){4-7}\cmidrule(l){8-10}
\textbf{Model (Layers)} & \textbf{$p{\le}14$} & \textbf{FP8} & \textbf{Slope} & \textbf{bf16 $D_{\mathrm{raw}}$} & \textbf{FP8 $D_{\mathrm{raw}}$} & \textbf{Unfolded} & \textbf{$B_{\mathrm{corr}}{=}16$} & \textbf{$B_{\mathrm{corr}}{=}32$} & \textbf{$B_{\mathrm{corr}}{=}64$} \\
\midrule
Qwen3.5-9B (200) & 0.9999 & 0.9989 & 1.075 & 17.6$\times$ & 289$\times$ & $4.7{\times}10^{-14}$ & 14.5\% & 8.6\% & 3.0\% \\
Ministral-3-8B (238) & 0.9999 & 0.9984 & 1.075 & 19.4$\times$ & 317$\times$ & $9.1{\times}10^{-14}$ & 37.8\% & 21.6\% & 7.3\% \\
Llama-3.1-8B$^\dagger$ (224) & 0.9997 & 0.9964 & 1.073 & 18.9$\times$ & 312$\times$ & $4.8{\times}10^{-14}$ & 25.4\% & 15.0\% & 5.1\% \\
Qwen2.5-7B (196) & 0.9991 & 0.9906 & 1.073 & 17.9$\times$ & 294$\times$ & $4.4{\times}10^{-14}$ & 16.6\% & 9.3\% & 3.1\% \\
\midrule
Isotropic Mar\v{c}enko--Pastur & --- & --- & 1.000 & --- & --- & $0$ & 41.8\% & 25.0\% & 8.6\% \\
\bottomrule
\end{tabular}
\vspace{0.6mm}
\begin{flushleft}
\fontsize{8.4}{9.8}\selectfont
$^\dagger$Ungated mirror \texttt{NousResearch/Meta-Llama-3.1-8B-Instruct}. Ministral-3-8B uses \texttt{<bos>}-anchored calibration (WikiText-2 perplexity 7.97, MMLU 73.3\%). Benford--Cauchy MAE spans 0.27--0.76\,pp ($p{\le}14$) and 0.40--1.27\,pp (FP8); all PM-SR slope fits have $R^2{=}0.998$. Unfolded fp32 reports $\sum_\ell\|\mathrm{fl}_7(B_\ell A_\ell X_{U_0,\ell})\|_F^2 / \sum_\ell\|\mathrm{fl}_7(B_\ell A_\ell X_{\perp,\ell})\|_F^2$ (max $9.15{\times}10^{-14}$; Appendix~\ref{app:sha256}).
\end{flushleft}
\end{table}

\paragraph{Calibration boundary cases.}
For Ministral-3-8B, we compute 238-layer Eq.~\eqref{eq:block_lb} bounds from a fresh in-memory calibration with explicit \texttt{<bos>} prepended (WikiText-2 $= 7.97$, MMLU $= 73.3\%$), and we omit Ministral-3-8B from Section~\ref{sec:weight_block}'s disk-cached correlated-rounding simulation because its earlier on-disk calibration cache lacked \texttt{<bos>}.
Rather than re-calibrating Gemma-4-12B, we excluded an earlier run that obeyed the weight-level laws ($R^2_{\mathrm{BC}}{=}0.9971$, SR slope $1.082$) but omitted \texttt{<bos>} during calibration (WikiText-2 perplexity $2595.6$).

\paragraph{Synthetic stress tests, $1/16$ probe aliasing ($D_{\mathrm{raw}}^*$), and export verification.}
In Section~\ref{sec:isolation}'s $K{=}500$ (bf16) and $K{=}100$ (FP8) stress tests, we draw i.i.d.\ zero-mean Gaussian updates of rank 16 ($\tau_7{=}15.0$, $\sim 2.2\text{--}3.3\times$ larger per step than Section~\ref{sec:continual} AdamW steps, seed~$42$) inside a static rank-256 null-space bank ($Q_{\mathrm{null}}U_0{=}0$).
Periodic buffering uses $M_{\mathrm{buf}}{=}10$ steps inside the same rank-256 buffer ($18.6\text{--}19.8\%$ of adapted bf16 linear weights on the trainer, $0\%$ extra serving memory at flush steps $K{\equiv}0\pmod{10}$).
Weight-probe diagnostics aggregate over a deterministic $1/16$-strided subset $\mathcal{P}$ of adapted linear layers with effective update $\widehat{\Delta W}_\ell$: $\alpha = (\sum_{\ell\in\mathcal{P}}\langle\widehat{\Delta W}_\ell,\Delta W_\ell\rangle_F)/(\sum_{\ell\in\mathcal{P}}\|\Delta W_\ell\|_F^2)$, $D_{\mathrm{raw}} = (\sum_{\ell\in\mathcal{P}}\|\widehat{\Delta W}_\ell U_{0,\ell}\|_F^2)/(\sum_{\ell\in\mathcal{P}}(k_0/d_{\mathrm{in},\ell})\|\Delta W_\ell\|_F^2)$, and cumulative $U_0$ leakage $\sum_{\ell\in\mathcal{P}}\|\widehat{\Delta W}_\ell U_{0,\ell}\|_F^2$, alongside the mean zeroed-entry fraction.
On Llama-3.1-8B ($224 / 16 = 14 = 2{\times}7$), this stride equals twice the seven linear projections per Transformer block, so it selects 16 even-layer query projections and no other projections; this aliasing lowers Table~\ref{tab:isolation_fp8} probe $D_{\mathrm{raw}}^*$ by $15.1\%$ (bf16) and $16.3\%$ (FP8) relative to Table~\ref{tab:weight_law}'s 100\%-layer sweep while leaving full-model MMLU, WikiText-2, and $\KL$ evaluations unchanged.
In the A100 FP8 stress suite, telescoping under residual error feedback (PM-EF, first-order $\Sigma\Delta$) matches the exact master sum ($\theta_K + r_K - W_0^{\mathrm{fp8}}$) to within $2.8{\times}10^{-9}$ across all three models, and Frozen Dither (PM-Dither) initialization satisfies $\max|Q_{\mathrm{RTN}}(\theta_0^{\mathrm{FD}}) - W_0^{\mathrm{fp8}}| = 0.0$ across all $6.53\text{--}6.98\text{B}$ adapted weights.

\begin{figure}[!htbp]
  \centering
  \includegraphics[width=\textwidth]{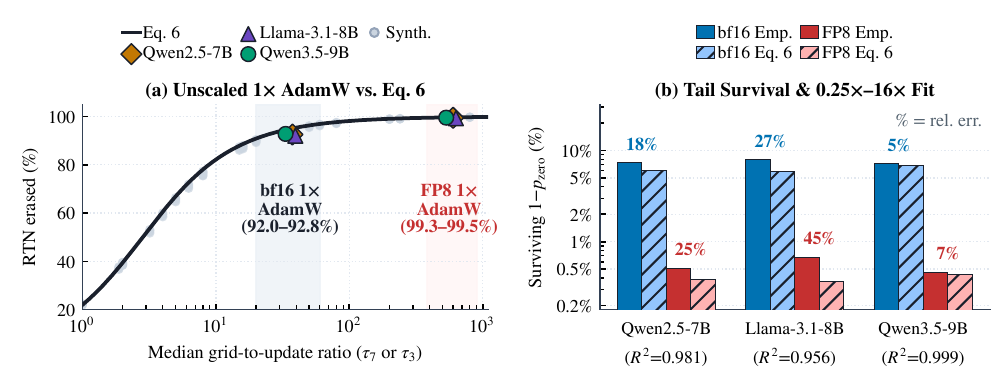}
  \caption{\textbf{Real AdamW LoRA updates follow the parameter-free Benford--Cauchy law across rescaled and unscaled bf16/FP8 steps.} (a) Unscaled $1\times$ AdamW erasure on bf16 (median $\tau_7{=}33.3\text{--}39.4$, empirical $92.0\text{--}92.8\%$) and OCP FP8 (median $\tau_3{=}532\text{--}630$, empirical $99.3\text{--}99.5\%$; $n{=}160\text{--}170$ snapshots per model) lands directly on Eq.~\eqref{eq:bc_exact} alongside synthetic 858-layer sweeps. (b) On unscaled $1\times$ steps, empirical and Eq.~\eqref{eq:bc_exact} surviving tail fractions ($1{-}p_{\mathrm{zero}}$) differ by $4.9\text{--}26.6\%$ relatively in bf16 and $6.7\text{--}45.5\%$ in FP8; per-model $R^2$ labels report $0.25\times\text{--}16\times$ rescaled bf16 fits ($R^2_{\mathrm{BC}}{=}0.956\text{--}0.999$, MAE $0.48\text{--}2.09$\,pp).}
  \label{fig:app_adamw_bc}
\end{figure}

\paragraph{AdamW Benford--Cauchy validation and evaluation split reuse.}
For Section~\ref{sec:weight_bc}'s AdamW validation, we record LoRA step updates at steps $\{0,4,9,19,39\}$ across the $1/16$-strided probe layers during seed-42 runs of Unfolded $r{=}16$ SVD in FP8 on ARC-Challenge and AG-News.
Evaluating those updates against bf16 weights across a $64\times$ rescaling grid of multipliers $\{0.25, 1, 4, 16\}$ ($n{=}640\text{--}680$) yields $R^2_{\mathrm{BC}}{=}0.956\text{--}0.999$ and MAE $0.48\text{--}2.09$\,pp.
At unscaled $1\times$ steps, empirical erasure reaches $92.0\text{--}92.8\%$ on bf16 (vs.\ Benford--Cauchy $93.2\text{--}94.2\%$; $n{=}160\text{--}170$, median $\tau_7{=}33.3\text{--}39.4$) and $99.3\text{--}99.5\%$ on OCP FP8 (vs.\ Benford--Cauchy $99.6\%$; median $\tau_3{=}532\text{--}630$), with $4.9\text{--}26.6\%$ and $6.7\text{--}45.5\%$ relative prediction error on the narrow surviving fraction $1{-}p_{\mathrm{zero}}$ (Figure~\ref{fig:app_adamw_bc}).
All experimental iterations reuse the same held-out MMLU-1000 and WikiText-2 splits.

\paragraph{Continual schedules, $r{=}32$ K-FAC timeout, and evaluation-build alignment.}
For Dolly-15k, each of the 8 tasks trains a fresh orthogonal LoRA branch of rank 16 ($A_t U_0{=}0$, two-pass CGS residual $<10^{-6}$) for 25 AdamW steps (batch size $4$, fixed $\eta{=}3{\times}10^{-4}$, LoRA scaling multiplier $2.0$, weight decay $0.0$, gradient clip $1.0$).
Expanding K-FAC to $r{=}32$ completed to $T{=}8/8$ on Qwen2.5-7B ($\Delta\text{NLL}{=}-0.662$) and Llama-3.1-8B (MMLU $68.7\%$, $\KL^{4\text{w}}{=}0.0159$, WikiText-2 $+0.056$), and hit a wall-clock timeout at $T{=}4/8$ on Qwen3.5-9B.
For 3-seed CL4, each of the 4 tasks trains for 40 AdamW steps with identical optimizer settings over seeds $\{42,43,44\}$. If $R_{k,j}$ denotes accuracy on task $j$ after task $k$, we compute $\mathrm{ACC} = \frac{1}{4}\sum_{j=1}^4 R_{4,j}$ and $\mathrm{BWT} = \frac{1}{3}\sum_{j=1}^3 (R_{4,j} - R_{j,j})$, and we use $N{-}1$ degrees of freedom for sample standard deviations.
The 144 CL4 runs comprise 126 primary continual runs and 18 follow-up FP8 runs adding unfolded PM-LoRA SVD and PM-RTN from a second evaluation build, verified bit-exact against the primary build via a deduplicated seed-44 check on Qwen3.5-9B.
In Table~\ref{tab:cl4_pertask}, the per-step erased fraction is not logged for persistent-master SR (Fair Cast) and is marked as ---.

Every FP8-E4M3 experiment uses the signed OCP FP8-E4M3 grid (253 levels, 127 non-negative, including subnormals and $[-448,448]$ clamping), with per-row E8M0 scales frozen at step 0 and embedded losslessly in bf16 as simulated W8A16; all regimes start from identical $W_0^{\mathrm{fp8}}$ weights (evaluation batch size $16$ under Act-BF16; $1$ or $4$ under Act-FP32).
Between the two evaluation builds, Qwen3.5-9B exhibits a 1-item zero-shot base shift ($W_0^{\mathrm{fp8}}$ CL4 $84.17\%$ vs.\ $84.00\%$, MMLU $78.5\%$ vs.\ $78.6\%$, WikiText-2 $9.4589$ vs.\ $9.4611$; bf16 MMLU $79.0\text{--}79.1\%$); Figure~\ref{fig:dolly_cl4}b reports verified 3-seed CL4 accuracy against cumulative $U_0$ leakage across all three models.

\subsection{Artifact Provenance and Reproducibility}
\label{app:sha256}

Every figure and table in this paper compiles deterministically from 24 SHA-256-verified JSON artifacts archived alongside their full checksum manifest (\texttt{results/SHA256SUMS.txt}) and portable rebuild scripts in \ifanonymous the anonymous companion archive\else the companion repository (\url{https://github.com/i-svoboda/precision-trap})\fi.
The archive spans four self-contained artifact groups: (i)~12 primary multi-model JSON files covering Act-FP32 isolation, bf16 and FP8 stress tests, 8-task Dolly-15k, 126 primary 3-seed CL4 runs, and A100 compiled latency benchmarks; (ii)~8 extension files covering 100\%-layer Benford--Cauchy and block-floor sweeps across all four models, AdamW step validation, and the 18 follow-up FP8 CL4 runs plus bit-exact verification; (iii)~1 file containing simulations of block-correlated rounding under unbiased Gram--Schmidt Walk and sequential greedy coupling; and (iv)~3 A100 FP8 stress-test files verifying residual error feedback (PM-EF) and Frozen Dither (PM-Dither) exports across all three continual models.
\FloatBarrier

% ============================================================================
\section{Synthetic Activation-Isolation and FP8 Stress-Test Breakdown}
\label{app:stress_tables}

This appendix provides the long-horizon bf16 trajectory (Section~\ref{sec:isolation}), the 39-row breakdown of our synthetic stress tests---with exact $\KL^{\mathrm{voc}}$ ratios under fp32 activations across all six W8A16 FP8 rules (Section~\ref{app:stress_bf16_horizon})---and a diagnostic of activation floors and logit spread (Section~\ref{app:actfp32_diag}).

\subsection{Long-Horizon bf16 Trajectory and Complete 39-Row Stress-Test Table}
\label{app:stress_bf16_horizon}

\begin{figure}[!htbp]
  \centering
  \includegraphics[width=\textwidth]{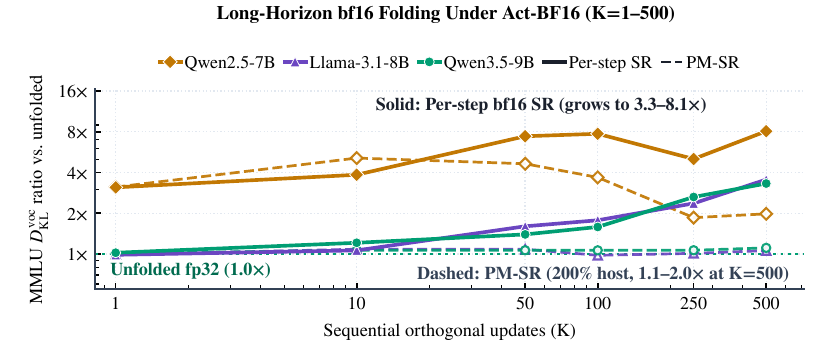}
  \caption{\textbf{Over $K{=}1\text{--}500$ orthogonal bf16 folds, compounding Per-step SR diverges $3.3\text{--}8.1\times$ above an unfolded fp32 bank whereas PM-SR suppresses drift at $200\%$ extra trainer memory.} Solid curves show Per-step bf16 SR and dashed curves show PM-SR (Act-BF16 $\KL^{\mathrm{voc}}$ normalized to the unfolded fp32 bank for $K \in \{1, 10, 50, 100, 250, 500\}$; endpoints in Table~\ref{tab:isolation_fp8}, Panel~A).}
  \label{fig:app_bf16_horizon}
\end{figure}

Figure~\ref{fig:app_bf16_horizon} plots the $K{=}1\text{--}500$ bf16 trajectory comparing compounding Per-step SR against persistent-master PM-SR (Fair Cast), normalized to the unfolded fp32 bank.
Table~\ref{tab:isolation_fp8} lists all 39 rows of our single-seed Gaussian stress tests in bf16 ($K{=}500$) and simulated W8A16 FP8-E4M3 ($K{=}100$), and reports Act-BF16 and Act-FP32 $\KL^{\mathrm{voc}}$ values alongside ratios to the unfolded fp32 bank.

\subsection{Act-FP32 Isolation and Logit-Spread Diagnostic}
\label{app:actfp32_diag}

Panel~A of Table~\ref{tab:actfp32_diagnostic} quantifies the Act-BF16 activation-rounding floor on frozen bf16 weights: on Qwen2.5-7B, evaluating them under bf16 rather than fp32 activations injects mean $\KL^{\mathrm{voc}}{=}0.3858$ (median $0.0187$, 4-way mean-to-median skew $200.1\times$), flips five MMLU items ($719{\to}714/1{,}000$), and raises WikiText-2 perplexity by $+0.915$ ($8.318{\to}9.233$), whereas Llama-3.1-8B and Qwen3.5-9B have floors $666\text{--}790\times$ lower ($\KL^{\mathrm{voc}}{=}0.0005\text{--}0.0006$, skew $2.16\text{--}2.89\times$, zero MMLU flips).
At $K{=}10$ in bf16, this floor masks weight-folding distortion under Act-BF16 ($1.06\times$ and $1.21\times$ on Llama-3.1-8B and Qwen3.5-9B), while switching to Act-FP32 reveals uniform $7.20\text{--}9.79\times$ weight-folding inflation across all three models.

\begin{table}[!htbp]
\centering
\setlength{\aboverulesep}{0pt}
\setlength{\belowrulesep}{0pt}
\renewcommand{\arraystretch}{1.04}
\caption{\textbf{Stress tests in bf16 ($K{=}500$) and simulated W8A16 FP8 ($K{=}100$) quantify folding drift, while \textsc{Act-FP32} isolates FP8 export distortion.} Columns report extra memory relative to adapted linear weights (Trainer / Serving, \%), weight-probe leakage $D_{\mathrm{raw}}$, retention $\alpha$, \textsc{Act-BF16} $\KL^{\mathrm{voc}}$, \textsc{Act-FP32} $\KL^{\mathrm{voc}}$ ($10^{-3}$ nats and ratio vs.\ the unfolded fp32 bank in Panel~B; $K{=}10,100$ bf16 isolation appears in Table~\ref{tab:actfp32_diagnostic}), MMLU $\Delta\text{Acc}$ (\textsc{Act-BF16}), and WikiText-2 $\Delta\text{PPL}$. $^*$A 1-in-16 layer stride lowers Llama-3.1-8B $D_{\mathrm{raw}}^*$ by 15--16\% (Appendix~\ref{app:protocol}).}
\label{tab:isolation_fp8}
\footnotesize
\setlength{\tabcolsep}{3.0pt}
\begin{tabular}{@{}lrrrrrrr@{}}
\toprule
\textbf{Precision / Regime} & \textbf{VRAM} & \textbf{$D_{\mathrm{raw}}$} & \textbf{$\alpha$} & \textbf{\textsc{Act-BF16}} & \textbf{\textsc{Act-FP32} $\KL^{\mathrm{voc}}$} & \textbf{$\Delta\text{Acc}$} & \textbf{$\Delta\text{PPL}$} \\
 & \textbf{(T/S, \%)} & & & \textbf{$\KL^{\mathrm{voc}}$} & \textbf{($10^{-3}$, $\times$ unfolded)} & \textbf{(pp)} & \\
\midrule
\multicolumn{8}{@{}l}{\rule{0pt}{10pt}\textit{Panel A: bf16 horizon $K{=}500$ (vs.\ bf16 base; MMLU: 71.4 / 69.2 / 79.0\%, WikiText-2: 9.23 / 7.98 / 9.30)}} \\
\rowcolor{headergray} \multicolumn{8}{@{}l}{\textbf{Qwen2.5-7B} \quad (probe metric: $D_{\mathrm{raw}}$)} \\
Per-step RTN & 0 / 0 & 0.25 & 0.334 & 0.0419 & --- & +0.0 & +0.028 \\
Per-step SR & 0 / 0 & 4.82 & 1.000 & 0.0960 & --- & $-$0.4 & $-$0.031 \\
Periodic-10 fp32+RTN ($r{=}256$) & 19--20 / 0 & 0.30 & 0.745 & 0.0384 & --- & $-$0.6 & +0.005 \\
Periodic-10 fp32+SR ($r{=}256$) & 19--20 / 0 & 1.16 & 1.000 & 0.0507 & --- & $-$0.3 & $-$0.044 \\
PM-SR (Fair Cast) & 200 / 0 & 0.04 & 1.000 & 0.0235 & --- & $-$1.0 & $-$0.046 \\
\rowcolor{unfoldtint}Unfolded fp32 Bank ($r{=}256$) & 19--20 / 19--20 & 0.00 & 1.000 & 0.0119 & --- & $-$0.5 & $-$0.027 \\
\rowcolor{headergray} \multicolumn{8}{@{}l}{\textbf{Llama-3.1-8B$^*$} \quad (probe metric: $D_{\mathrm{raw}}^*$)} \\
Per-step RTN & 0 / 0 & 0.17 & 0.362 & 0.0012 & --- & +0.0 & +0.007 \\
Per-step SR & 0 / 0 & 4.33 & 1.000 & 0.0051 & --- & $-$0.5 & +0.040 \\
Periodic-10 fp32+RTN ($r{=}256$) & 19--20 / 0 & 0.21 & 0.764 & 0.0015 & --- & +0.2 & +0.006 \\
Periodic-10 fp32+SR ($r{=}256$) & 19--20 / 0 & 1.10 & 1.000 & 0.0023 & --- & $-$1.1 & +0.014 \\
PM-SR (Fair Cast) & 200 / 0 & 0.05 & 1.000 & 0.0015 & --- & $-$0.3 & +0.004 \\
\rowcolor{unfoldtint}Unfolded fp32 Bank ($r{=}256$) & 19--20 / 19--20 & 0.00 & 1.000 & 0.0015 & --- & $-$0.6 & +0.004 \\
\rowcolor{headergray} \multicolumn{8}{@{}l}{\textbf{Qwen3.5-9B} \quad (probe metric: $D_{\mathrm{raw}}$)} \\
Per-step RTN & 0 / 0 & 0.24 & 0.315 & 0.0014 & --- & +0.3 & $-$0.014 \\
Per-step SR & 0 / 0 & 4.65 & 1.000 & 0.0054 & --- & $-$0.3 & +0.052 \\
Periodic-10 fp32+RTN ($r{=}256$) & 19--20 / 0 & 0.29 & 0.742 & 0.0015 & --- & $-$0.1 & $-$0.018 \\
Periodic-10 fp32+SR ($r{=}256$) & 19--20 / 0 & 1.12 & 1.000 & 0.0024 & --- & $-$0.2 & +0.012 \\
PM-SR (Fair Cast) & 200 / 0 & 0.04 & 1.000 & 0.0018 & --- & +0.0 & $-$0.009 \\
\rowcolor{unfoldtint}Unfolded fp32 Bank ($r{=}256$) & 19--20 / 19--20 & 0.00 & 1.000 & 0.0016 & --- & +0.1 & $-$0.014 \\
\midrule
\multicolumn{8}{@{}l}{\rule{0pt}{10pt}\textit{Panel B: Horizon $K{=}100$ under simulated W8A16 (OCP FP8-E4M3; identical $W_0^{\mathrm{fp8}}$; MMLU: 70.1 / 69.2 / 78.5--78.6\%, WikiText-2: 9.34 / 8.01 / 9.46)}} \\
\rowcolor{headergray} \multicolumn{8}{@{}l}{\textbf{Qwen2.5-7B} \quad (probe metric: $D_{\mathrm{raw}}$)} \\
Per-step RTN (FP8) & 0 / 0 & 0.03 & 0.025 & 0.0149 & 0.013 (0.03$\times$) & +0.5 & +0.006 \\
Per-step SR (FP8) & 0 / 0 & 87.1 & 0.999 & 0.1401 & 36.85 (77.0$\times$) & +0.2 & $-$0.017 \\
PM-RTN (FP8) & 400 / 0 & 0.18 & 0.219 & 0.0171 & 0.110 (0.23$\times$) & +0.3 & +0.004 \\
PM-SR (FP8) & 400 / 0 & 8.18 & 1.000 & 0.1151 & 4.655 (9.73$\times$) & $-$0.8 & $-$0.100 \\
PM-EF (\citealp{gao2026faircast}) & 800 / 0 & 9.25 & 0.999 & 0.1175 & 5.240 (10.95$\times$) & +0.4 & $-$0.043 \\
PM-Dither (FP8) & 400 / 0 & 8.33 & 1.000 & 0.1217 & 5.525 (11.55$\times$) & +1.0 & $-$0.007 \\
\rowcolor{unfoldtint}Unfolded fp32 Bank ($r{=}256$ on $W_0^{\mathrm{fp8}}$) & 37--40 / 37--40 & 0.00 & 1.000 & 0.0114 & 0.478 (1.00$\times$) & $-$0.1 & +0.005 \\
\rowcolor{headergray} \multicolumn{8}{@{}l}{\textbf{Llama-3.1-8B$^*$} \quad (probe metric: $D_{\mathrm{raw}}^*$)} \\
Per-step RTN (FP8) & 0 / 0 & 0.02 & 0.034 & 0.0009 & 0.009 (0.06$\times$) & $-$0.2 & +0.000 \\
Per-step SR (FP8) & 0 / 0 & 76.3 & 0.999 & 0.0161 & 15.16 (107.5$\times$) & $-$1.3 & +0.090 \\
PM-RTN (FP8) & 400 / 0 & 0.13 & 0.241 & 0.0010 & 0.053 (0.37$\times$) & $-$0.4 & $-$0.001 \\
PM-SR (FP8) & 400 / 0 & 7.25 & 1.000 & 0.0025 & 1.565 (11.09$\times$) & $-$0.3 & +0.008 \\
PM-EF (\citealp{gao2026faircast}) & 800 / 0 & 8.14 & 0.999 & 0.0025 & 1.527 (10.82$\times$) & $-$0.1 & +0.009 \\
PM-Dither (FP8) & 400 / 0 & 7.42 & 1.000 & 0.0031 & 2.209 (15.66$\times$) & $-$0.7 & +0.005 \\
\rowcolor{unfoldtint}Unfolded fp32 Bank ($r{=}256$ on $W_0^{\mathrm{fp8}}$) & 37--40 / 37--40 & 0.00 & 1.000 & 0.0010 & 0.141 (1.00$\times$) & $-$0.2 & +0.000 \\
\rowcolor{headergray} \multicolumn{8}{@{}l}{\textbf{Qwen3.5-9B} \quad (probe metric: $D_{\mathrm{raw}}$)} \\
Per-step RTN (FP8) & 0 / 0 & 0.02 & 0.020 & 0.0011 & 0.012 (0.10$\times$) & +0.0 & +0.011 \\
Per-step SR (FP8) & 0 / 0 & 84.1 & 1.000 & 0.0149 & 14.42 (121.1$\times$) & $-$0.1 & +0.142 \\
PM-RTN (FP8) & 400 / 0 & 0.17 & 0.200 & 0.0011 & 0.052 (0.44$\times$) & +0.0 & $-$0.009 \\
PM-SR (FP8) & 400 / 0 & 7.89 & 1.000 & 0.0046 & 1.477 (12.41$\times$) & +0.2 & +0.005 \\
PM-EF (\citealp{gao2026faircast}) & 800 / 0 & 8.91 & 0.999 & 0.0024 & 1.428 (12.00$\times$) & +0.0 & +0.047 \\
PM-Dither (FP8) & 400 / 0 & 8.03 & 1.000 & 0.0031 & 1.755 (14.75$\times$) & +0.1 & +0.104 \\
\rowcolor{unfoldtint}Unfolded fp32 Bank ($r{=}256$ on $W_0^{\mathrm{fp8}}$) & 37--40 / 37--40 & 0.00 & 1.000 & 0.0012 & 0.119 (1.00$\times$) & +0.0 & $-$0.004 \\
\bottomrule
\end{tabular}
\end{table}

Panel~B translates the Act-FP32 KL values from the 100-step FP8 test into RMS logit spread under $P_{\mathrm{base}}$ via the second-order softmax relation $\sigma_{\delta z} = \sqrt{2\,\KL^{\mathrm{voc}}}$ (Section~\ref{sec:isolation_margins}).
On Qwen2.5-7B, moving from an unfolded fp32 bank ($\KL^{\mathrm{voc}}{=}0.478{\times}10^{-3}$, $\sigma_{\delta z}{=}0.031$) to persistent-master PM-SR ($4.655{\times}10^{-3}$, $9.73\times$, $\sigma_{\delta z}{=}0.096$), PM-EF ($5.240{\times}10^{-3}$, $10.95\times$, $\sigma_{\delta z}{=}0.102$), or PM-Dither ($5.525{\times}10^{-3}$, $11.55\times$, $\sigma_{\delta z}{=}0.105$) more than triples RMS logit spread while flipping only $4\text{--}6$ of $1{,}000$ MMLU items ($-0.4$ to $-0.6$\,pp) because top-1 multiple-choice margins absorb logit shifts of size $\sigma_{\delta z} \approx 0.1$.
Only when compounding Per-step FP8 SR widens spread to $\sigma_{\delta z}{=}0.170\text{--}0.271$ ($77.0\text{--}121.1\times$ KL) do accuracy and perplexity shift visibly (e.g., $-1.2$\,pp Act-FP32 MMLU and $+0.090$ WikiText-2 PPL on Llama-3.1-8B, and $+0.142$ WikiText-2 PPL on Qwen3.5-9B).

\begin{table}[!htbp]
\centering
\setlength{\aboverulesep}{0pt}
\setlength{\belowrulesep}{0pt}
\renewcommand{\arraystretch}{1.06}
\caption{\textbf{Evaluating with fp32 activations (\textsc{Act-FP32}) isolates bf16 activation noise and links FP8 export KL drift to a $>3\times$ wider logit spread ($\sigma_{\delta z} = \sqrt{2\,\KL^{\mathrm{voc}}}$ under $P_{\mathrm{base}}$).} Panel~A quantifies the \textsc{Act-BF16} activation-rounding floor on frozen bf16 weights and its masking effect at $K{=}10$ and $K{=}100$. Panel~B maps \textsc{Act-FP32} KL values from the 100-step FP8 test to RMS logit spread under $P_{\mathrm{base}}$ alongside actual MMLU (\textsc{Act-FP32}) and WikiText-2 (\textsc{Act-BF16}) shifts; softmax margin buffering keeps top-1 accuracy intact (Section~\ref{sec:isolation_margins}).}
\label{tab:actfp32_diagnostic}
\footnotesize
\setlength{\tabcolsep}{4.0pt}
\begin{tabular}{@{}lrrrrrr@{}}
\toprule
\multicolumn{7}{@{}l}{\textit{Panel A: Pure {\normalfont\textsc{Act-BF16}} Activation Floor on Base bf16 Weights and bf16 SR/Unfolded Isolation ($K{=}10, 100$)}} \\
\midrule
\textbf{Model} & \textbf{Base $\KL^{\mathrm{voc}}$} & \textbf{4-Way} & \textbf{Base MMLU} & \textbf{WikiText-2} & \textbf{$K{=}10$ SR/Unfolded} & \textbf{$K{=}100$ SR/Unfolded} \\
 & \textbf{Mean (Med.)} & \textbf{Skew} & \textbf{\textsc{FP32}$\to$\textsc{BF16}} & \textbf{$\Delta\text{PPL}$} & \textbf{\textsc{BF16}$\to$\textsc{FP32}} & \textbf{\textsc{BF16}$\to$\textsc{FP32}} \\
\midrule
Qwen2.5-7B & 0.3858 (0.0187) & 200.1$\times$ & 719$\to$714/1000 & +0.915 & 3.85$\to$\textbf{9.79$\times$} & 7.74$\to$\textbf{4.42$\times$} \\
Llama-3.1-8B & 0.0005 (0.0002) & 2.16$\times$ & 692$\to$692/1000 & +0.002 & 1.06$\to$\textbf{7.20$\times$} & 1.78$\to$\textbf{7.32$\times$} \\
Qwen3.5-9B & 0.0006 (0.0005) & 2.89$\times$ & 790$\to$790/1000 & $-$0.001 & 1.21$\to$\textbf{7.78$\times$} & 1.58$\to$\textbf{7.11$\times$} \\
\bottomrule
\end{tabular}
\par\vspace{2.2mm}
\setlength{\tabcolsep}{3.4pt}
\begin{tabular}{@{}lrrrrrr@{}}
\toprule
\multicolumn{7}{@{}l}{\textit{Panel B: {\normalfont\textsc{Act-FP32}} KL, RMS Logit Spread $\sigma_{\delta z} = \sqrt{2\,\KL^{\mathrm{voc}}}$ under $P_{\mathrm{base}}$, and Downstream Shifts under Simulated W8A16 ($K{=}100$, FP8)}} \\
\midrule
\textbf{Model / Export Rule} & \textbf{\textsc{Act-FP32} $\KL^{\mathrm{voc}}$} & \textbf{Ratio} & \textbf{\textsc{Act-FP32} $\KL^{4\text{w}}$} & \textbf{Implied $\sigma_{\delta z}$} & \textbf{MMLU $\Delta\text{Acc}$} & \textbf{WikiText-2 $\Delta\text{PPL}$} \\
 & \textbf{($10^{-3}$ nats)} & \textbf{($\times$ bank)} & \textbf{($10^{-3}$ nats)} & \textbf{($\sqrt{2\,\KL^{\mathrm{voc}}}$)} & \textbf{(\textsc{Act-FP32}, pp)} & \textbf{(\textsc{Act-BF16})} \\
\midrule
\rowcolor{headergray} \multicolumn{7}{@{}l}{\textbf{Qwen2.5-7B}} \\
\rowcolor{unfoldtint}Unfolded fp32 Bank ($r{=}256$) & 0.478 & 1.00$\times$ & 0.387 & 0.031 & $-$0.2 & +0.005 \\
PM-RTN (stalled) & 0.110 & 0.23$\times$ & 0.095 & 0.015 & $-$0.2 & +0.004 \\
PM-SR & 4.655 & 9.73$\times$ & 4.155 & 0.096 & $-$0.6 & $-$0.100 \\
PM-EF & 5.240 & 10.95$\times$ & 4.216 & 0.102 & $-$0.4 & $-$0.043 \\
PM-Dither & 5.525 & 11.55$\times$ & 4.546 & 0.105 & $-$0.5 & $-$0.007 \\
Per-step SR (FP8, compounding) & 36.85 & 77.0$\times$ & 30.77 & 0.271 & $-$0.1 & $-$0.017 \\
\rowcolor{headergray} \multicolumn{7}{@{}l}{\textbf{Llama-3.1-8B}} \\
\rowcolor{unfoldtint}Unfolded fp32 Bank ($r{=}256$) & 0.141 & 1.00$\times$ & 0.136 & 0.017 & $-$0.1 & +0.000 \\
PM-RTN (stalled) & 0.053 & 0.37$\times$ & 0.050 & 0.010 & $-$0.2 & $-$0.001 \\
PM-SR & 1.565 & 11.09$\times$ & 1.505 & 0.056 & $-$0.1 & +0.008 \\
PM-EF & 1.527 & 10.82$\times$ & 1.424 & 0.055 & +0.4 & +0.009 \\
PM-Dither & 2.209 & 15.66$\times$ & 2.144 & 0.066 & $-$0.2 & +0.005 \\
Per-step SR (FP8, compounding) & 15.16 & 107.5$\times$ & 14.12 & 0.174 & $-$1.2 & +0.090 \\
\rowcolor{headergray} \multicolumn{7}{@{}l}{\textbf{Qwen3.5-9B}} \\
\rowcolor{unfoldtint}Unfolded fp32 Bank ($r{=}256$) & 0.119 & 1.00$\times$ & 0.068 & 0.015 & +0.0 & $-$0.004 \\
PM-RTN (stalled) & 0.052 & 0.44$\times$ & 0.024 & 0.010 & +0.0 & $-$0.009 \\
PM-SR & 1.477 & 12.41$\times$ & 1.023 & 0.054 & $-$0.2 & +0.005 \\
PM-EF & 1.428 & 12.00$\times$ & 0.898 & 0.053 & $-$0.2 & +0.047 \\
PM-Dither & 1.755 & 14.75$\times$ & 0.910 & 0.059 & +0.0 & +0.104 \\
Per-step SR (FP8, compounding) & 14.42 & 121.1$\times$ & 7.645 & 0.170 & $-$0.3 & +0.142 \\
\bottomrule
\end{tabular}
\end{table}

\FloatBarrier

% ============================================================================
\section{Continual Learning, Per-Task Breakdown, Systems Cost, and Deployment Guide}
\label{app:pertask}
\label{app:continual_tables}
\label{app:continual_details}

\subsection{Eight-Task Dolly-15k, Three-Seed CL4, and Per-Task Breakdown}
\label{app:cl4_tables}

\begin{figure}[!htbp]
  \centering
  \includegraphics[width=0.88\textwidth]{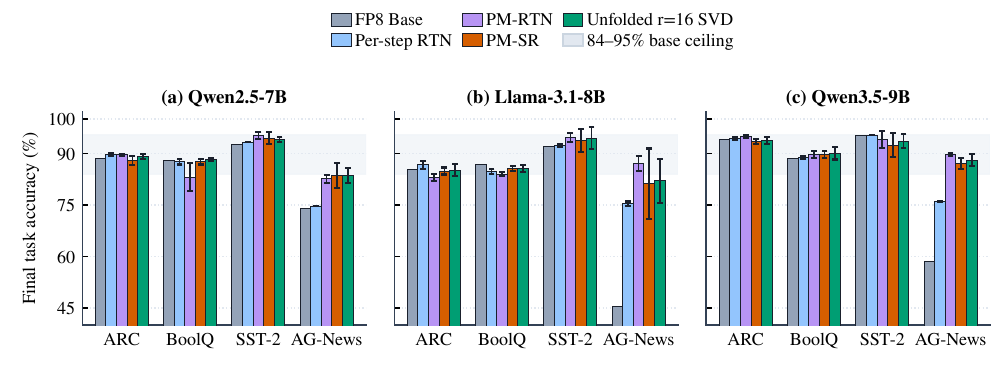}
  \caption{\textbf{Across all three models on FP8 CL4, Tasks~1--3 start near zero-shot ceilings (84.0--95.3\%, shaded band) while AG-News drives adaptation gains.} Panels (a)--(c) compare 3-seed mean$\pm$std final accuracy across ARC-Challenge, BoolQ, SST-2, and AG-News for the FP8 base, Per-step RTN, PM-RTN, PM-SR (Fair Cast), and Unfolded $r{=}16$ SVD (complete bf16 and FP8 values in Table~\ref{tab:cl4_pertask}).}
  \label{fig:app_cl4_pertask}
\end{figure}

Tables~\ref{tab:dolly_full}--\ref{tab:cl4_fp8} report full plasticity and retention metrics on 8-task Dolly-15k alongside 3-seed CL4 classification totals across bf16 and simulated W8A16 FP8-E4M3.
Figure~\ref{fig:app_cl4_pertask} and Table~\ref{tab:cl4_pertask} decompose the 3-seed 4-task averages into per-task final accuracy across ARC-Challenge, BoolQ, SST-2, and AG-News, together with cumulative $U_0$ leakage and step erasure fractions.

\begin{table}[!htbp]
\centering
\setlength{\aboverulesep}{0pt}
\setlength{\belowrulesep}{0pt}
\renewcommand{\arraystretch}{0.96}
\caption{\textbf{Fixed-rank ($r{=}16$) unfolded fp32 banks retain 96.0--98.4\% of uncompressed Dolly-15k NLL gain with ${\sim}10^{-15}$ $U_0$ leakage.} Across eight sequential tasks ($T{=}8/8$, bf16), columns report extra memory (\% of adapted linear weights, Trainer / Serving), $\Delta\mathrm{NLL}$, share of $r{=}128$ NLL gain, $U_0$ leakage, and MMLU $\KL$ and accuracy. $^\ddagger$Requires an offline 657.5--691.8\,MiB K-FAC cache.}
\label{tab:dolly_full}
\footnotesize
\setlength{\tabcolsep}{4.2pt}
\begin{tabular}{@{}lrrrrrrr@{}}
\toprule
\textbf{Regime} & \textbf{VRAM (T / S)} & \textbf{$\Delta\mathrm{NLL}$} & \textbf{\% Gain} & \textbf{$U_0$ Leak} & \textbf{$\KL^{4\text{w}}$} & \textbf{$\KL^{\mathrm{voc}}$} & \textbf{MMLU (\%)} \\
\midrule
\rowcolor{headergray} \multicolumn{8}{@{}l}{\textbf{Qwen2.5-7B} \quad (Base MMLU: 71.4\%)} \\
Per-step RTN & 0 / 0\% & $-$0.554 & 82.7\% & $5.5{\times}10^{-2}$ & 0.0207 & 0.051 & 71.1 \\
Per-step SR & 0 / 0\% & $-$0.669 & 99.8\% & $4.9{\times}10^{-1}$ & 0.0346 & 0.088 & 71.3 \\
Task-boundary RTN & 0 / 0\% & $-$0.668 & 99.7\% & $6.1{\times}10^{-2}$ & 0.0316 & 0.063 & 70.2 \\
Task-boundary SR & 0 / 0\% & $-$0.667 & 99.6\% & $1.5{\times}10^{-1}$ & 0.0535 & 0.084 & 70.7 \\
PM-SR (Fair Cast) & 200 / 0\% & $-$0.668 & 99.7\% & $2.2{\times}10^{-2}$ & 0.0489 & 0.075 & 70.0 \\
\rowcolor{unfoldtint}Unfolded Full ($r{=}128$, $O(T)$) & 9.3--9.9 / 9.3--9.9\% & $-$0.670 & 100.0\% & $4.2{\times}10^{-14}$ & 0.0229 & 0.062 & 70.8 \\
\rowcolor{unfoldtint}Unfolded $r{=}16$ SVD & 1.2 / 1.2\% & $-$0.659 & 98.4\% & $2.9{\times}10^{-15}$ & 0.0176 & 0.055 & 70.3 \\
\rowcolor{unfoldtint}Unfolded $r{=}16$ K-FAC$^\ddagger$ & 1.2 / 1.2\%$^\ddagger$ & $-$0.658 & 98.2\% & $2.8{\times}10^{-15}$ & 0.0185 & 0.049 & 70.5 \\
\rowcolor{headergray} \multicolumn{8}{@{}l}{\textbf{Llama-3.1-8B} \quad (Base MMLU: 69.2\%)} \\
Per-step RTN & 0 / 0\% & $-$0.236 & 85.2\% & $1.3{\times}10^{-2}$ & 0.0090 & 0.011 & 69.1 \\
Per-step SR & 0 / 0\% & $-$0.273 & 98.8\% & $2.5{\times}10^{-1}$ & 0.0183 & 0.023 & 68.8 \\
Task-boundary RTN & 0 / 0\% & $-$0.275 & 99.2\% & $2.8{\times}10^{-2}$ & 0.0170 & 0.021 & 68.3 \\
Task-boundary SR & 0 / 0\% & $-$0.273 & 98.8\% & $9.1{\times}10^{-2}$ & 0.0175 & 0.023 & 68.1 \\
PM-SR (Fair Cast) & 200 / 0\% & $-$0.273 & 98.6\% & $1.7{\times}10^{-2}$ & 0.0192 & 0.025 & 67.8 \\
\rowcolor{unfoldtint}Unfolded Full ($r{=}128$, $O(T)$) & 9.3--9.9 / 9.3--9.9\% & $-$0.277 & 100.0\% & $1.6{\times}10^{-14}$ & 0.0163 & 0.020 & 68.5 \\
\rowcolor{unfoldtint}Unfolded $r{=}16$ SVD & 1.2 / 1.2\% & $-$0.269 & 97.4\% & $8.9{\times}10^{-16}$ & 0.0155 & 0.019 & 68.8 \\
\rowcolor{unfoldtint}Unfolded $r{=}16$ K-FAC$^\ddagger$ & 1.2 / 1.2\%$^\ddagger$ & $-$0.268 & 96.9\% & $8.5{\times}10^{-16}$ & 0.0147 & 0.018 & 69.0 \\
\rowcolor{headergray} \multicolumn{8}{@{}l}{\textbf{Qwen3.5-9B} \quad (Base MMLU: 79.0--79.1\%)} \\
Per-step RTN & 0 / 0\% & $-$0.181 & 69.7\% & $4.2{\times}10^{-2}$ & 0.0018 & 0.109 & 79.2 \\
Per-step SR & 0 / 0\% & $-$0.259 & 99.9\% & $2.9{\times}10^{-1}$ & 0.0042 & 0.221 & 79.1 \\
Task-boundary RTN & 0 / 0\% & $-$0.256 & 98.8\% & $3.4{\times}10^{-2}$ & 0.0038 & 0.248 & 78.8 \\
Task-boundary SR & 0 / 0\% & $-$0.257 & 99.2\% & $7.9{\times}10^{-2}$ & 0.0045 & 0.252 & 78.9 \\
PM-SR (Fair Cast) & 200 / 0\% & $-$0.257 & 99.2\% & $1.2{\times}10^{-2}$ & 0.0039 & 0.235 & 79.0 \\
\rowcolor{unfoldtint}Unfolded Full ($r{=}128$, $O(T)$) & 9.3--9.9 / 9.3--9.9\% & $-$0.259 & 100.0\% & $3.3{\times}10^{-14}$ & 0.0040 & 0.245 & 79.1 \\
\rowcolor{unfoldtint}Unfolded $r{=}16$ SVD & 1.2 / 1.2\% & $-$0.250 & 96.5\% & $1.8{\times}10^{-15}$ & 0.0027 & 0.198 & 79.6 \\
\rowcolor{unfoldtint}Unfolded $r{=}16$ K-FAC$^\ddagger$ & 1.2 / 1.2\%$^\ddagger$ & $-$0.249 & 96.0\% & $1.8{\times}10^{-15}$ & 0.0027 & 0.200 & 79.4 \\
\bottomrule
\end{tabular}
\end{table}

\begin{table}[!htbp]
\centering
\setlength{\aboverulesep}{0pt}
\setlength{\belowrulesep}{0pt}
\renewcommand{\arraystretch}{0.96}
\caption{\textbf{In bf16 CL4, Task-boundary RTN avoids the 93--95\% coordinate erasure of Per-step RTN, while Unfolded $r{=}16$ SVD keeps $U_0$ leakage near $10^{-15}$.} Results report 3-seed mean$\pm$std (unbiased sample std) on 4-task continual classification in bf16 across final accuracy (ACC), backward transfer (BWT), MMLU accuracy, and WikiText-2 $\Delta\text{PPL}$ (per-task breakdown in Table~\ref{tab:cl4_pertask}). $^\ddagger$Requires an offline K-FAC calibration cache.}
\label{tab:cl4_bf16}
\footnotesize
\setlength{\tabcolsep}{6.0pt}
\begin{tabular}{@{}lrrrrr@{}}
\toprule
\textbf{Regime} & \textbf{VRAM (T / S)} & \textbf{ACC $\pm$ std (\%)} & \textbf{BWT (pp)} & \textbf{MMLU (\%)} & \textbf{$\Delta\text{PPL}$} \\
\midrule
\rowcolor{headergray} \multicolumn{6}{@{}l}{\textbf{Qwen2.5-7B} \quad (Zero-shot 4-task base ACC: 85.00\%)} \\
Per-step RTN (93--95\% erased) & 0 / 0\% & 87.44$\pm$0.10 & $-$0.07 & 71.33 & $-$0.048 \\
Per-step SR & 0 / 0\% & 88.67$\pm$0.33 & $-$0.15 & 70.30 & $-$0.105 \\
Task-boundary RTN & 0 / 0\% & 87.22$\pm$0.25 & +0.44 & 69.70 & $-$0.099 \\
Task-boundary SR & 0 / 0\% & 87.61$\pm$0.25 & +0.37 & 69.77 & $-$0.048 \\
PM-SR (Fair Cast) & 200 / 0\% & 88.50$\pm$0.60 & $-$0.07 & 70.57 & $-$0.115 \\
\rowcolor{unfoldtint}Unfolded Full ($r{=}64$) & 4.6--5.0 / 4.6--5.0\% & 87.83$\pm$0.33 & +0.00 & 70.00 & $-$0.111 \\
\rowcolor{unfoldtint}Unfolded $r{=}16$ SVD & 1.2 / 1.2\% & 88.17$\pm$0.67 & +0.15 & 70.37 & $-$0.104 \\
\rowcolor{unfoldtint}Unfolded $r{=}16$ K-FAC$^\ddagger$ & 1.2 / 1.2\%$^\ddagger$ & 88.11$\pm$0.42 & +0.07 & 70.40 & $-$0.103 \\
\rowcolor{headergray} \multicolumn{6}{@{}l}{\textbf{Llama-3.1-8B} \quad (Zero-shot 4-task base ACC: 77.83\%)} \\
Per-step RTN (93--95\% erased) & 0 / 0\% & 87.33$\pm$0.33 & +0.15 & 70.17 & $-$0.011 \\
Per-step SR & 0 / 0\% & 86.06$\pm$2.51 & +0.52 & 69.80 & +0.007 \\
Task-boundary RTN & 0 / 0\% & 85.72$\pm$3.08 & +0.67 & 69.30 & +0.000 \\
Task-boundary SR & 0 / 0\% & 85.72$\pm$3.10 & +0.67 & 69.33 & +0.004 \\
PM-SR (Fair Cast) & 200 / 0\% & 86.72$\pm$2.68 & +0.30 & 69.70 & +0.002 \\
\rowcolor{unfoldtint}Unfolded Full ($r{=}64$) & 4.6--5.0 / 4.6--5.0\% & 86.17$\pm$2.32 & +0.74 & 69.43 & $-$0.002 \\
\rowcolor{unfoldtint}Unfolded $r{=}16$ SVD & 1.2 / 1.2\% & 86.44$\pm$2.55 & +0.74 & 70.10 & +0.000 \\
\rowcolor{unfoldtint}Unfolded $r{=}16$ K-FAC$^\ddagger$ & 1.2 / 1.2\%$^\ddagger$ & 86.61$\pm$1.84 & +1.04 & 70.10 & $-$0.003 \\
\rowcolor{headergray} \multicolumn{6}{@{}l}{\textbf{Qwen3.5-9B} \quad (Zero-shot 4-task base ACC: 84.17\%)} \\
Per-step RTN (93--95\% erased) & 0 / 0\% & 90.83$\pm$0.29 & +0.00 & 79.57 & +0.065 \\
Per-step SR & 0 / 0\% & 89.28$\pm$3.62 & $-$0.15 & 80.70 & +0.122 \\
Task-boundary RTN & 0 / 0\% & 91.06$\pm$0.67 & +0.15 & 80.23 & +0.144 \\
Task-boundary SR & 0 / 0\% & 90.44$\pm$1.40 & $-$0.22 & 80.37 & +0.113 \\
PM-SR (Fair Cast) & 200 / 0\% & 90.61$\pm$1.17 & $-$0.22 & 80.60 & +0.112 \\
\rowcolor{unfoldtint}Unfolded Full ($r{=}64$) & 4.6--5.0 / 4.6--5.0\% & 90.33$\pm$1.69 & $-$0.37 & 80.27 & +0.131 \\
\rowcolor{unfoldtint}Unfolded $r{=}16$ SVD & 1.2 / 1.2\% & 91.17$\pm$0.44 & +0.52 & 80.30 & +0.117 \\
\rowcolor{unfoldtint}Unfolded $r{=}16$ K-FAC$^\ddagger$ & 1.2 / 1.2\%$^\ddagger$ & 91.06$\pm$0.25 & +0.00 & 80.17 & +0.114 \\
\bottomrule
\end{tabular}
\end{table}

\begin{table}[!htbp]
\centering
\setlength{\aboverulesep}{0pt}
\setlength{\belowrulesep}{0pt}
\renewcommand{\arraystretch}{0.96}
\caption{\textbf{In simulated W8A16 FP8 CL4, Unfolded $r{=}16$ SVD eliminates the 99.4--99.6\% coordinate erasure suffered by Per-step RTN.} Results report 3-seed mean$\pm$std (unbiased sample std) on 4-task continual classification on FP8-E4M3 across final accuracy (ACC), backward transfer (BWT), MMLU accuracy, and WikiText-2 $\Delta\text{PPL}$ (per-task breakdown in Table~\ref{tab:cl4_pertask}). $^\ddagger$Requires an offline K-FAC calibration cache.}
\label{tab:cl4_fp8}
\footnotesize
\setlength{\tabcolsep}{6.0pt}
\begin{tabular}{@{}lrrrrr@{}}
\toprule
\textbf{Regime} & \textbf{VRAM (T / S)} & \textbf{ACC $\pm$ std (\%)} & \textbf{BWT (pp)} & \textbf{MMLU (\%)} & \textbf{$\Delta\text{PPL}$} \\
\midrule
\rowcolor{headergray} \multicolumn{6}{@{}l}{\textbf{Qwen2.5-7B} \quad (Zero-shot 4-task base ACC: 85.83\%)} \\
Per-step RTN (99.4--99.6\% erased) & 0 / 0\% & 86.33$\pm$0.17 & $-$0.07 & 70.87 & $-$0.009 \\
Per-step SR & 0 / 0\% & 88.28$\pm$1.18 & $-$0.37 & 71.00 & $-$0.004 \\
Task-boundary RTN (91--92\% erased) & 0 / 0\% & 86.89$\pm$0.10 & +0.22 & 71.10 & $-$0.065 \\
Task-boundary SR & 0 / 0\% & 87.56$\pm$1.11 & +0.30 & 70.10 & $-$0.166 \\
PM-RTN (85--87\% erased) & 400 / 0\% & 87.61$\pm$1.08 & $-$1.19 & 70.83 & $-$0.102 \\
PM-SR (Fair Cast) & 400 / 0\% & 88.39$\pm$0.84 & $-$0.30 & 70.53 & $-$0.182 \\
\rowcolor{unfoldtint}Unfolded $r{=}16$ SVD & 2.3--2.5 / 2.3--2.5\% & 88.72$\pm$0.58 & $-$0.15 & 71.03 & $-$0.111 \\
\rowcolor{unfoldtint}Unfolded $r{=}16$ K-FAC$^\ddagger$ & 2.3--2.5 / 2.3--2.5\%$^\ddagger$ & 89.28$\pm$0.10 & +0.44 & 71.47 & $-$0.110 \\
\rowcolor{headergray} \multicolumn{6}{@{}l}{\textbf{Llama-3.1-8B} \quad (Zero-shot 4-task base ACC: 77.33\%)} \\
Per-step RTN (99.4--99.6\% erased) & 0 / 0\% & 84.72$\pm$0.59 & +0.74 & 69.13 & $-$0.010 \\
Per-step SR & 0 / 0\% & 86.61$\pm$3.58 & +0.59 & 69.20 & +0.073 \\
Task-boundary RTN (91--92\% erased) & 0 / 0\% & 86.17$\pm$0.67 & +0.00 & 70.20 & $-$0.002 \\
Task-boundary SR & 0 / 0\% & 84.89$\pm$3.23 & +0.81 & 69.33 & +0.032 \\
PM-RTN (85--87\% erased) & 400 / 0\% & 87.22$\pm$0.51 & $-$0.52 & 68.03 & $-$0.008 \\
PM-SR (Fair Cast) & 400 / 0\% & 86.33$\pm$2.31 & +0.59 & 69.57 & +0.015 \\
\rowcolor{unfoldtint}Unfolded $r{=}16$ SVD & 2.3--2.5 / 2.3--2.5\% & 86.78$\pm$1.29 & +0.96 & 69.80 & +0.000 \\
\rowcolor{unfoldtint}Unfolded $r{=}16$ K-FAC$^\ddagger$ & 2.3--2.5 / 2.3--2.5\%$^\ddagger$ & 86.78$\pm$0.85 & +0.74 & 69.67 & $-$0.001 \\
\rowcolor{headergray} \multicolumn{6}{@{}l}{\textbf{Qwen3.5-9B} \quad (Zero-shot 4-task base ACC: 84.17\%)} \\
Per-step RTN (99.4--99.6\% erased) & 0 / 0\% & 88.67$\pm$0.17 & +0.15 & 78.63 & +0.016 \\
Per-step SR & 0 / 0\% & 91.89$\pm$0.86 & +0.07 & 79.30 & +0.165 \\
Task-boundary RTN (91--92\% erased) & 0 / 0\% & 88.94$\pm$0.48 & +0.07 & 79.17 & +0.057 \\
Task-boundary SR & 0 / 0\% & 91.22$\pm$1.07 & +0.59 & 79.60 & +0.166 \\
PM-RTN (85--87\% erased) & 400 / 0\% & 92.11$\pm$0.54 & +0.30 & 79.67 & +0.083 \\
PM-SR (Fair Cast) & 400 / 0\% & 90.67$\pm$1.26 & $-$0.30 & 79.80 & +0.113 \\
\rowcolor{unfoldtint}Unfolded $r{=}16$ SVD & 2.3--2.5 / 2.3--2.5\% & 91.33$\pm$0.60 & +0.59 & 79.80 & +0.145 \\
\rowcolor{unfoldtint}Unfolded $r{=}16$ K-FAC$^\ddagger$ & 2.3--2.5 / 2.3--2.5\%$^\ddagger$ & 91.11$\pm$0.48 & +0.15 & 79.63 & +0.123 \\
\bottomrule
\end{tabular}
\end{table}

\paragraph{Per-task dynamics on CL4.}
Figure~\ref{fig:app_cl4_pertask} and Table~\ref{tab:cl4_pertask} explain why aggregate backward transfer ($\mathrm{BWT}$) remains small in magnitude across CL4 ($-0.37\text{ to }+1.04\text{ pp}$ in bf16 and $-1.19\text{ to }+0.96\text{ pp}$ in simulated W8A16 FP8-E4M3, predominantly near zero or positive with small negative drops such as FP8 PM-RTN on Qwen2.5-7B at $-1.19\text{ pp}$): Tasks~1--3 (ARC-Challenge, BoolQ, and SST-2) already begin near zero-shot ceilings ($84.0\text{--}95.3\%$), whereas Task~4 (AG-News) supplies the largest accuracy lift ($+0.7\text{ to }+41.8\text{ pp}$ across all reported regimes, from Qwen2.5-7B FP8 Per-step RTN to Llama-3.1-8B FP8 PM-RTN, and $+9.6\text{ to }+37.3\text{ pp}$ under unfolded $r{=}16$ banks).
On Qwen3.5-9B, full-vocabulary $\KL^{\mathrm{voc}}$ reaches $8.26\text{--}9.04$ nats across all active methods while answer-choice $\KL^{4\text{w}}$ stays at $0.148\text{--}0.155$ under unfolded $r{=}16$ banks; this gap reflects next-token formatting concentration on \texttt{A/B/C/D} (Section~\ref{sec:continual_cl4}).

\begin{table}[!htbp]
\centering
\setlength{\aboverulesep}{0pt}
\setlength{\belowrulesep}{0pt}
\renewcommand{\arraystretch}{0.93}
\caption{\textbf{Per-task CL4 accuracy gains concentrate on AG-News ($+0.7$ to $+41.8$\,pp) while fixed-rank ($r{=}16$) unfolded fp32 banks hold $U_0$ leakage near $10^{-15}$.} Columns list 3-seed final task accuracies, MMLU $\KL$ vs.\ the corresponding base model, cumulative $U_0$ leakage, and per-step erased coordinate fraction (Section~\ref{sec:continual_cl4}).}
\label{tab:cl4_pertask}
\footnotesize
\setlength{\tabcolsep}{2.4pt}
\begin{tabular}{@{}llrrrrrrrrr@{}}
\toprule
\textbf{Model} & \textbf{Regime} & \multicolumn{4}{c}{\textbf{Final Per-Task Acc (\%)}} & \textbf{Mean} & \textbf{Std} & \textbf{$\KL^{4\text{w}}/\KL^{\mathrm{voc}}$} & \textbf{$U_0$ Leak} & \textbf{Zero} \\
\cmidrule(lr){3-6}
 & & ARC & BoolQ & SST-2 & AG-N. & ACC & & (MMLU) & & \textbf{Frac} \\
\midrule
\multirow{12}{*}{Qwen2.5-7B} & Zero-shot FP8 base & 88.7 & 88.0 & 92.7 & 74.0 & 85.83 & --- & 0/0 & 0 & --- \\
 & Per-step RTN (FP8) & 89.8 & 87.6 & 93.3 & 74.7 & 86.33 & 0.17 & 0.017/0.041 & 0.019 & 99.6\% \\
 & Per-step SR (FP8) & 88.4 & 85.8 & 93.6 & 85.3 & 88.28 & 1.18 & 0.146/1.18 & 5.749 & 98.9\% \\
 & PM-RTN (FP8, 400\%) & 89.6 & 83.1 & 95.1 & 82.7 & 87.61 & 1.08 & 0.074/0.620 & 0.207 & 85.4\% \\
 & PM-SR (FP8, 400\%) & 88.0 & 87.6 & 94.4 & 83.6 & 88.39 & 0.84 & 0.132/0.679 & 1.552 & --- \\
 & \cellcolor{unfoldtint}Unfolded $r{=}16$ SVD (FP8) & \cellcolor{unfoldtint}89.1 & \cellcolor{unfoldtint}88.2 & \cellcolor{unfoldtint}94.0 & \cellcolor{unfoldtint}83.6 & \cellcolor{unfoldtint}88.72 & \cellcolor{unfoldtint}0.58 & \cellcolor{unfoldtint}0.103/0.921 & \cellcolor{unfoldtint}$5.4{\times}10^{-15}$ & \cellcolor{unfoldtint}0.0\% \\
 & \cellcolor{unfoldtint}Unfolded $r{=}16$ K-FAC (FP8) & \cellcolor{unfoldtint}89.3 & \cellcolor{unfoldtint}89.1 & \cellcolor{unfoldtint}94.9 & \cellcolor{unfoldtint}83.8 & \cellcolor{unfoldtint}89.28 & \cellcolor{unfoldtint}0.10 & \cellcolor{unfoldtint}0.101/0.927 & \cellcolor{unfoldtint}$5.5{\times}10^{-15}$ & \cellcolor{unfoldtint}0.0\% \\
 & Zero-shot bf16 base & 88.7 & 84.0 & 93.3 & 74.0 & 85.00 & --- & 0/0 & 0 & --- \\
 & Per-step RTN (bf16) & 89.3 & 84.4 & 94.7 & 81.3 & 87.44 & 0.10 & 0.045/0.324 & 0.134 & 92.8\% \\
 & Per-step SR (bf16) & 87.6 & 88.0 & 93.8 & 85.3 & 88.67 & 0.33 & 0.115/0.762 & 0.343 & 90.0\% \\
 & \cellcolor{unfoldtint}Unfolded $r{=}16$ SVD (bf16) & \cellcolor{unfoldtint}88.2 & \cellcolor{unfoldtint}86.2 & \cellcolor{unfoldtint}93.3 & \cellcolor{unfoldtint}84.9 & \cellcolor{unfoldtint}88.17 & \cellcolor{unfoldtint}0.67 & \cellcolor{unfoldtint}0.086/0.693 & \cellcolor{unfoldtint}$5.2{\times}10^{-15}$ & \cellcolor{unfoldtint}0.0\% \\
 & \cellcolor{unfoldtint}Unfolded $r{=}16$ K-FAC (bf16) & \cellcolor{unfoldtint}88.2 & \cellcolor{unfoldtint}86.4 & \cellcolor{unfoldtint}93.3 & \cellcolor{unfoldtint}84.4 & \cellcolor{unfoldtint}88.11 & \cellcolor{unfoldtint}0.42 & \cellcolor{unfoldtint}0.088/0.713 & \cellcolor{unfoldtint}$5.2{\times}10^{-15}$ & \cellcolor{unfoldtint}0.0\% \\
\midrule
\multirow{12}{*}{Llama-3.1-8B} & Zero-shot FP8 base & 85.3 & 86.7 & 92.0 & 45.3 & 77.33 & --- & 0/0 & 0 & --- \\
 & Per-step RTN (FP8) & 86.7 & 84.7 & 92.2 & 75.3 & 84.72 & 0.59 & 0.006/0.006 & 0.005 & 99.4\% \\
 & Per-step SR (FP8) & 84.9 & 85.3 & 95.1 & 81.1 & 86.61 & 3.58 & 0.106/0.129 & 2.653 & 98.8\% \\
 & PM-RTN (FP8, 400\%) & 83.1 & 84.0 & 94.7 & 87.1 & 87.22 & 0.51 & 0.060/0.073 & 0.042 & 86.9\% \\
 & PM-SR (FP8, 400\%) & 84.9 & 85.6 & 93.8 & 81.1 & 86.33 & 2.31 & 0.109/0.131 & 0.718 & --- \\
 & \cellcolor{unfoldtint}Unfolded $r{=}16$ SVD (FP8) & \cellcolor{unfoldtint}85.1 & \cellcolor{unfoldtint}85.6 & \cellcolor{unfoldtint}94.4 & \cellcolor{unfoldtint}82.0 & \cellcolor{unfoldtint}86.78 & \cellcolor{unfoldtint}1.29 & \cellcolor{unfoldtint}0.085/0.105 & \cellcolor{unfoldtint}$1.3{\times}10^{-15}$ & \cellcolor{unfoldtint}0.0\% \\
 & \cellcolor{unfoldtint}Unfolded $r{=}16$ K-FAC (FP8) & \cellcolor{unfoldtint}84.9 & \cellcolor{unfoldtint}85.1 & \cellcolor{unfoldtint}94.4 & \cellcolor{unfoldtint}82.7 & \cellcolor{unfoldtint}86.78 & \cellcolor{unfoldtint}0.85 & \cellcolor{unfoldtint}0.084/0.105 & \cellcolor{unfoldtint}$1.3{\times}10^{-15}$ & \cellcolor{unfoldtint}0.0\% \\
 & Zero-shot bf16 base & 85.3 & 86.0 & 92.7 & 47.3 & 77.83 & --- & 0/0 & 0 & --- \\
 & Per-step RTN (bf16) & 85.3 & 84.2 & 94.4 & 85.3 & 87.33 & 0.33 & 0.024/0.034 & 0.015 & 94.1\% \\
 & Per-step SR (bf16) & 85.6 & 86.0 & 93.1 & 79.6 & 86.06 & 2.51 & 0.116/0.140 & 0.160 & 90.2\% \\
 & \cellcolor{unfoldtint}Unfolded $r{=}16$ SVD (bf16) & \cellcolor{unfoldtint}86.2 & \cellcolor{unfoldtint}85.6 & \cellcolor{unfoldtint}93.8 & \cellcolor{unfoldtint}80.2 & \cellcolor{unfoldtint}86.44 & \cellcolor{unfoldtint}2.55 & \cellcolor{unfoldtint}0.091/0.114 & \cellcolor{unfoldtint}$1.4{\times}10^{-15}$ & \cellcolor{unfoldtint}0.0\% \\
 & \cellcolor{unfoldtint}Unfolded $r{=}16$ K-FAC (bf16) & \cellcolor{unfoldtint}86.0 & \cellcolor{unfoldtint}85.6 & \cellcolor{unfoldtint}94.9 & \cellcolor{unfoldtint}80.0 & \cellcolor{unfoldtint}86.61 & \cellcolor{unfoldtint}1.84 & \cellcolor{unfoldtint}0.091/0.113 & \cellcolor{unfoldtint}$1.3{\times}10^{-15}$ & \cellcolor{unfoldtint}0.0\% \\
\midrule
\multirow{12}{*}{Qwen3.5-9B} & Zero-shot FP8 base & 94.0 & 88.7 & 95.3 & 58.7 & 84.17 & --- & 0/0 & 0 & --- \\
 & Per-step RTN (FP8) & 94.4 & 88.9 & 95.3 & 76.0 & 88.67 & 0.17 & 0.001/0.018 & 0.021 & 99.6\% \\
 & Per-step SR (FP8) & 94.9 & 90.4 & 93.3 & 88.9 & 91.89 & 0.86 & 0.193/8.99 & 3.139 & 99.0\% \\
 & PM-RTN (FP8, 400\%) & 94.9 & 89.8 & 94.0 & 89.8 & 92.11 & 0.54 & 0.126/8.26 & 0.113 & 85.1\% \\
 & PM-SR (FP8, 400\%) & 93.6 & 89.6 & 92.4 & 87.1 & 90.67 & 1.26 & 0.188/8.88 & 0.837 & --- \\
 & \cellcolor{unfoldtint}Unfolded $r{=}16$ SVD (FP8) & \cellcolor{unfoldtint}93.8 & \cellcolor{unfoldtint}90.0 & \cellcolor{unfoldtint}93.6 & \cellcolor{unfoldtint}88.0 & \cellcolor{unfoldtint}91.33 & \cellcolor{unfoldtint}0.60 & \cellcolor{unfoldtint}0.150/8.82 & \cellcolor{unfoldtint}$2.7{\times}10^{-15}$ & \cellcolor{unfoldtint}0.0\% \\
 & \cellcolor{unfoldtint}Unfolded $r{=}16$ K-FAC (FP8) & \cellcolor{unfoldtint}93.3 & \cellcolor{unfoldtint}88.7 & \cellcolor{unfoldtint}93.6 & \cellcolor{unfoldtint}88.9 & \cellcolor{unfoldtint}91.11 & \cellcolor{unfoldtint}0.48 & \cellcolor{unfoldtint}0.155/8.86 & \cellcolor{unfoldtint}$2.7{\times}10^{-15}$ & \cellcolor{unfoldtint}0.0\% \\
 & Zero-shot bf16 base & 94.0 & 89.3 & 95.3 & 58.0 & 84.17 & --- & 0/0 & 0 & --- \\
 & Per-step RTN (bf16) & 94.7 & 87.3 & 94.9 & 86.4 & 90.83 & 0.29 & 0.033/2.67 & 0.047 & 94.5\% \\
 & Per-step SR (bf16) & 94.7 & 88.9 & 91.1 & 82.4 & 89.28 & 3.62 & 0.176/9.04 & 0.188 & 90.7\% \\
 & \cellcolor{unfoldtint}Unfolded $r{=}16$ SVD (bf16) & \cellcolor{unfoldtint}94.4 & \cellcolor{unfoldtint}89.6 & \cellcolor{unfoldtint}92.9 & \cellcolor{unfoldtint}87.8 & \cellcolor{unfoldtint}91.17 & \cellcolor{unfoldtint}0.44 & \cellcolor{unfoldtint}0.153/9.00 & \cellcolor{unfoldtint}$2.7{\times}10^{-15}$ & \cellcolor{unfoldtint}0.0\% \\
 & \cellcolor{unfoldtint}Unfolded $r{=}16$ K-FAC (bf16) & \cellcolor{unfoldtint}94.4 & \cellcolor{unfoldtint}88.9 & \cellcolor{unfoldtint}92.9 & \cellcolor{unfoldtint}88.0 & \cellcolor{unfoldtint}91.06 & \cellcolor{unfoldtint}0.25 & \cellcolor{unfoldtint}0.148/8.90 & \cellcolor{unfoldtint}$2.7{\times}10^{-15}$ & \cellcolor{unfoldtint}0.0\% \\
\bottomrule
\end{tabular}
\end{table}

\subsection{Serving Memory and Compiled A100 Latency Breakdown}
\label{app:systems_breakdown}

\begin{figure}[!htbp]
  \centering
  \includegraphics[width=6.5in]{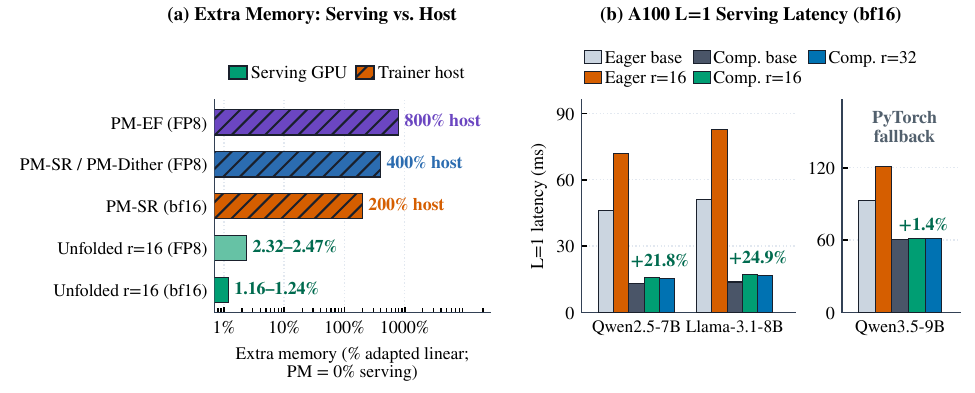}
  \caption{\textbf{A fixed-rank ($r{=}16$) unfolded fp32 bank trades $1.16\text{--}1.24\%$ extra bf16 serving VRAM and $+21.8\text{--}24.9\%$ compiled single-token latency for ${\sim}10^{-15}$ protected-subspace leakage.} (a) Extra memory on the trainer host and serving GPU is shown relative to adapted linear base weights. (b) Compiled $L{=}1$ backbone latency on NVIDIA A100-40GB (\texttt{torch.compile}, without KV cache or output head) is compared across ranks alongside Qwen3.5-9B's reference causal-convolution fallback (exact timings in Table~\ref{tab:systems_latency}).}
  \label{fig:app_systems_vram_latency}
\end{figure}

Figure~\ref{fig:app_systems_vram_latency} and Table~\ref{tab:systems_latency} report the NVIDIA A100-40GB memory and latency breakdown for bf16 backbones wrapped with a static unfolded fp32 bank (without native FP8 kernels) and express memory against both total parameters and adapted linear weights.
Compiled single-token ($L{=}1$) timings compare matched \texttt{torch.compile} (\texttt{reduce-overhead}) passes without KV caching or the output head, whereas 64-token \texttt{generate} and $L{=}1024$ prefill run uncompiled.
On Qwen2.5-7B and Llama-3.1-8B, CUDA-graph compilation cuts single-token overhead from $+55.7\text{--}61.9\%$ (eager) to $+21.8\text{--}24.9\%$ at $r{=}16$ ($15.90\text{ ms}$ and $17.20\text{ ms}$), while uncompiled $L{=}1024$ prefill stays at $+34.9\text{--}38.9\%$ ($137.8\text{--}155.7\text{ ms}$).
On Qwen3.5-9B, the absence of an optional fused CUDA kernel for causal convolution forces PyTorch's reference implementation and raises base compiled $L{=}1$ latency to $60.12\text{ ms}$ ($+1.4\%$ at $r{=}16$, $+1.9\%$ at $r{=}32$).

\begin{table}[!htbp]
\centering
\setlength{\aboverulesep}{0pt}
\setlength{\belowrulesep}{0pt}
\renewcommand{\arraystretch}{1.08}
\caption{\textbf{A fixed-rank ($r{=}16$) unfolded fp32 bank uses 153--160\,MiB ($1.16\text{--}1.24\%$ of adapted bf16 linear weights) and adds $+21.8\text{--}24.9\%$ compiled $L{=}1$ (1-token forward) latency on Qwen2.5-7B and Llama-3.1-8B.} Timings measure A100-40GB bf16 backbones without KV caching or the output head; the $+21.8\text{--}24.9\%$ headline range excludes Qwen3.5-9B's unfused reference causal-convolution fallback (Section~\ref{sec:continual_systems}).}
\label{tab:systems_latency}
\footnotesize
\setlength{\tabcolsep}{2.8pt}
\begin{tabular}{@{}llrrrrr@{}}
\toprule
\textbf{Model} & \textbf{Serving Config} & \textbf{Serving VRAM} & \textbf{Eager $L{=}1$} & \textbf{Compiled $L{=}1$} & \textbf{64-tok Gen.} & \textbf{Prefill 1024} \\
 & & MiB (\% tot./adap.) & ms ($\Delta\%$) & ms ($\Delta\%$) & ms/tok ($\Delta\%$) & ms ($\Delta\%$) \\
\midrule
\multirow{3}{*}{Qwen2.5-7B} & Base bf16 & 0 (0.00/0.00\%) & 46.04 (---) & 13.05 (---) & 45.39 (---) & 99.2 (---) \\
 & \cellcolor{unfoldtint}Unfolded fp32 ($r{=}16$) & \cellcolor{unfoldtint}154 (1.06/1.24\%) & \cellcolor{unfoldtint}71.69 ($+$55.7\%) & \cellcolor{unfoldtint}15.90 ($+$21.8\%) & \cellcolor{unfoldtint}70.23 ($+$54.7\%) & \cellcolor{unfoldtint}137.8 ($+$38.9\%) \\
 & \cellcolor{unfoldtint}Unfolded fp32 ($r{=}32$) & \cellcolor{unfoldtint}308 (2.12/2.47\%) & \cellcolor{unfoldtint}72.81 ($+$58.1\%) & \cellcolor{unfoldtint}15.42 ($+$18.1\%) & \cellcolor{unfoldtint}71.19 ($+$56.8\%) & \cellcolor{unfoldtint}141.1 ($+$42.2\%) \\
\midrule
\multirow{3}{*}{Llama-3.1-8B} & Base bf16 & 0 (0.00/0.00\%) & 51.00 (---) & 13.77 (---) & 49.98 (---) & 115.4 (---) \\
 & \cellcolor{unfoldtint}Unfolded fp32 ($r{=}16$) & \cellcolor{unfoldtint}160 (1.04/1.20\%) & \cellcolor{unfoldtint}82.57 ($+$61.9\%) & \cellcolor{unfoldtint}17.20 ($+$24.9\%) & \cellcolor{unfoldtint}79.59 ($+$59.2\%) & \cellcolor{unfoldtint}155.7 ($+$35.0\%) \\
 & \cellcolor{unfoldtint}Unfolded fp32 ($r{=}32$) & \cellcolor{unfoldtint}320 (2.09/2.40\%) & \cellcolor{unfoldtint}81.10 ($+$59.0\%) & \cellcolor{unfoldtint}16.81 ($+$22.1\%) & \cellcolor{unfoldtint}79.63 ($+$59.3\%) & \cellcolor{unfoldtint}158.7 ($+$37.6\%) \\
\midrule
\multirow{3}{*}{Qwen3.5-9B} & Base bf16 & 0 (0.00/0.00\%) & 92.74 (---) & 60.12 (---) & 70.76 (---) & 110.4 (---) \\
 & \cellcolor{unfoldtint}Unfolded fp32 ($r{=}16$) & \cellcolor{unfoldtint}153 (0.85/1.16\%) & \cellcolor{unfoldtint}121.28 ($+$30.8\%) & \cellcolor{unfoldtint}60.98 ($+$1.4\%) & \cellcolor{unfoldtint}98.81 ($+$39.6\%) & \cellcolor{unfoldtint}149.0 ($+$34.9\%) \\
 & \cellcolor{unfoldtint}Unfolded fp32 ($r{=}32$) & \cellcolor{unfoldtint}306 (1.71/2.32\%) & \cellcolor{unfoldtint}123.06 ($+$32.7\%) & \cellcolor{unfoldtint}61.28 ($+$1.9\%) & \cellcolor{unfoldtint}98.10 ($+$38.6\%) & \cellcolor{unfoldtint}151.6 ($+$37.3\%) \\
\bottomrule
\end{tabular}
\end{table}

\subsection{Practical Deployment Guide}
\label{app:deployment_guide}

Building on the seven-paradigm taxonomy in Table~\ref{tab:paradigm_taxonomy} (Section~\ref{sec:theory}), Table~\ref{tab:deployment_guide} synthesizes the precision, retention, and systems tradeoffs from Sections~\ref{sec:isolation}--\ref{sec:continual} and Table~\ref{tab:systems_latency} into deployment defaults across bf16 and simulated W8A16 FP8 workloads.
Across continual settings with small updates or coarse weight grids, a constant-memory unfolded fp32 bank ($r_{\mathrm{cap}}{=}16$) consolidated via parameter-free Euclidean PM-LoRA SVD eliminates grid erasure and keeps protected-subspace leakage near $10^{-15}$ without maintaining a trainer-side master copy.

\begin{table}[!htbp]
\centering
\setlength{\aboverulesep}{0pt}
\setlength{\belowrulesep}{0pt}
\renewcommand{\arraystretch}{1.12}
\caption{\textbf{A constant-memory unfolded fp32 bank with Euclidean PM-LoRA SVD eliminates grid erasure and protected-subspace leakage across bf16 and FP8 workloads.} Shaded rows mark unfolded defaults; VRAM shares are measured relative to adapted linear base weights, and bf16 latency overheads cover Qwen2.5-7B and Llama-3.1-8B (Table~\ref{tab:systems_latency}).}
\label{tab:deployment_guide}
\footnotesize
\setlength{\tabcolsep}{3.0pt}
\begin{tabular}{@{} >{\raggedright\arraybackslash}p{3.05cm} >{\raggedright\arraybackslash}p{3.25cm} >{\raggedright\arraybackslash}p{5.05cm} >{\raggedright\arraybackslash}p{4.95cm} @{}}
\toprule
\textbf{Deployment Scenario} & \textbf{Recommended Architecture} & \textbf{Mechanism / Why} & \textbf{VRAM / Latency / Retention} \\
\midrule
bf16 episodic merge (large task deltas, few tasks) & Task-boundary RTN (bf16; fp32 per-task sum, single fold) & Full-task sums cross $\frac{1}{2}\ulp_{\mathrm{bf16}}$ and retain 98.8--99.7\% of Dolly NLL gain. & It adds 0\% serving VRAM, yet incurs $0.028\text{--}0.061$ $U_0$ leakage and $-0.2$ to $-1.2$\,pp MMLU shift. \\
\rowcolor{unfoldtint}Multi-step bf16 adaptation or small steps ($\tau_7 \gg 1$) & Unfolded $r{=}16$ SVD bank (PM-LoRA, fp32) & This bank avoids Per-step RTN erasure (14.8--30.3\% NLL loss) and Per-step SR drift ($D_{\mathrm{raw}}{=}4.33\text{--}4.82$). & It uses 153--160\,MiB (1.16--1.24\%) serving VRAM and adds $+21.8\text{--}24.9\%$ compiled $L{=}1$ latency at ${\sim}10^{-15}$ $U_0$ leakage. \\
\rowcolor{unfoldtint}Simulated W8A16 FP8 adaptation (any horizon) & Unfolded $r{=}16$ SVD bank (PM-LoRA, fp32) on $W_0^{\mathrm{fp8}}$ & FP8 grid rules either stall (RTN 91--99.6\%, PM-RTN 76--80\% erased) or inject $9.7\text{--}121\times$ $\KL^{\mathrm{voc}}$. & It uses 2.3--2.5\% FP8 serving VRAM with 0\% erasure, holds $U_0$ leakage near $10^{-15}$, and beats PM-SR on CL4. \\
Zero serving adapter budget (trainer host allowed) & PM-SR (Fair Cast; PM-RTN only if task offsets cross $\frac{1}{2}\ulp$) & It prevents Per-step SR growth and PM-EF exponent-boundary oscillation (11.0--11.6\% lower weight-probe $D_{\mathrm{raw}}$). & It uses 200\% (bf16) or 400\% (FP8) host VRAM and 0\% serving VRAM, but inflates FP8 $\KL^{\mathrm{voc}}$ to $9.7\text{--}12.4\times$ baseline. \\
\rowcolor{unfoldtint}Capacity-constrained banks ($T \le r_{\mathrm{cap}}$ vs.\ $T \gg r_{\mathrm{cap}}$) & Unfolded fp32 bank ($r_{\mathrm{cap}}{=}16$; widen $r_{\mathrm{cap}}$ for $T \gg r_{\mathrm{cap}}$) & The bank retains 96.5--98.4\% of $r{=}128$ Dolly NLL gain at $T{=}8$ (no $T$-independent bound holds without spectral decay). & It keeps $O(1)$ serving VRAM (1.2\% in bf16, 2.4\% in FP8) versus $O(T{\cdot}r)$ growth (9.3--9.9\% at $T{=}8$). \\
\rowcolor{unfoldtint}Consolidation operator (PM-LoRA SVD vs.\ K-FAC) & Default: parameter-free Euclidean PM-LoRA SVD & K-FAC differs by $+0.06$\,pp mean ACC across 6 CL4 model--precision pairs (96.0--98.2\% on Dolly) via $m_C{=}k_0$ collapse. & It requires zero cache or extra calibration pass and avoids the 657.5--691.8\,MiB offline K-FAC cache. \\
\bottomrule
\end{tabular}
\end{table}

\FloatBarrier

\end{document}